\documentclass[11pt,letterpaper,oneside]{article}
\usepackage[margin=1in]{geometry}
\usepackage[T1]{fontenc}
\usepackage{lmodern}
\usepackage{amsmath,amssymb,amsthm}
\usepackage{graphicx,booktabs,array}
\usepackage{subcaption,longtable}
\usepackage{float}
\usepackage{pgfplots}
\usepgfplotslibrary{statistics}
\pgfplotsset{compat=1.17}
\newcommand{\sd}[1]{\relax\ifmmode{\,\scriptstyle\pm#1}\else{\,\scriptsize$\pm$#1}\fi}
\floatstyle{ruled}
\newfloat{algorithm}{tbp}{loa}
\floatname{algorithm}{Algorithm}
\usepackage[round,authoryear]{natbib}
\usepackage{microtype,xurl}
\usepackage[hidelinks]{hyperref}
\makeatletter
\AtBeginDocument{\renewcommand\@biblabel[1]{[#1]}\let\@bibsetup\NAT@bibsetnum}
\makeatother
\newcommand{\R}{\mathbb R}
\newcommand{\E}{\mathbb E}
\newcommand{\Prob}{\mathbb P}
\newcommand{\one}{\mathbf 1}
\newcommand{\bbox}{\operatorname{bbox}}
\newcommand{\aff}{\operatorname{aff}}
\newtheorem{theorem}{Theorem}
\newtheorem{definition}{Definition}
\newtheorem{proposition}{Proposition}
\newtheorem{corollary}{Corollary}

\theoremstyle{remark}

\theoremstyle{plain}
\newtheorem{example}{Example}
\title{EnergyCast: Forecasting with Random Cut Forests}
\author{Sudipto Guha\thanks{Email:\tt{contactsudiptoguha@gmail.com}}}
\date{}
\begin{document}
\maketitle

\begin{abstract}
A forecast on a fast stream must arrive at the lead a decision needs,
come with a reason to trust it, and improve from its own errors. In
classical pipelines these needs form a circle: cleaning needs a model,
fitting a model needs clean data, and finding a period is no easier than
forecasting. We observe that a forecasting stream labels itself. A
history is available the moment it ends, and the value it should have
predicted arrives $h$ steps later. EnergyCast uses the two in that order
and never in reverse. A random cut forest maintained over shingles of the
stream localizes retained histories without a model of the dynamics.
Masked completion repairs a flagged query and issues an anchor forecast.
Laplace weights on matched histories read their observed continuations,
and the partition mass of those weights certifies the forecast error at
the query from quantities available at issuance. A Corrector then
combines the reading with the anchor using only errors whose targets
have matured, and an absolute-loss correction bounds the influence of
contaminated continuations. A decomposition of forecast risk into new
disturbance, unrecovered state and excess assigns each stage its term.
For a finite alphabet with order-$k$ dependence every term is exact, and
the state term vanishes once the history reaches length $k$. In
streaming replays of taxi demand, seasonal series and the Lorenz systems,
autoregressive and seasonal models remain best for the next value, while
local Laplace readings are most accurate a day ahead on taxi demand and
forest readings improve on the unrepaired kernel forecast under
recurring spikes.
\end{abstract}

\section{Introduction}
In this paper we develop streaming forecasting algorithms based on Laplace energies
and nonlinear error correction. Forecasting has been a celebrated example 
in learning as a testbed of new ideas, both rewarding methods that exploit the 
particulars of a signal as well as broad frameworks such as kernel analog forecasting.
When the signal evolves slowly, its current value can predict the next
observation accurately. When the signal has a known cycle, today's noon
traffic can predict tomorrow's noon traffic. Autoregression can reduce
the error further by combining observations. Algorithmic forecasting will continue to remain 
valuable in regimes of large and fast data and continue to be an inspiration behind development 
of new methods.

Yet, the challenges of forecasting have endured. First, measurements contain noise. 
Sometimes  noise is added as a deliberate obfuscation using a mechanism such as Laplace noise to release 
aggregate data. High speed data collection often employs techniques which introduce noise 
via data drops to simply collect data. Many of the classical methods developed for forecasting assume 
that the data issues are solved; thereby setting up a recursive circular dependency while the core
method is not often proven to be variationally stable.
Elsewhere such as the number of days in a month, follow a pattern that has no physical significance other than being made up due to circumstantial reasons such as  $31$, 
$28$, $31\ldots$ (forgetting leap years). But we recognize that pattern of days in a month; recognizing periodicity in unknown high speed data stream is yet another circular dependency and periodicity detection is not necessarily easier than forecasting. Signals that are easily predicted when clean can be predicted poorly under noise and variations. A single corrupted observation enters each classical forecaster through a different operation: the initial lags of an autoregressive rollout, the fitted coefficients of a seasonal Fourier regression, or the readout of a kernel forecast whose query leaves the clean support. Appendix~\ref{app:impulsecalculations} computes each effect in closed form.
Second, forecasts are valuable when they leave time to prepare, foreknowledge is not particularly useful in absence of action; yet preparation of distant future is also not useful. The issue comes to head in the context of high speed data streams -- where there is sufficient data and a need for action at an intermediate scale.
 As a high speed stream changes faster,
preparation may require a forecast several observations ahead, even
when persistence or autoregression is accurate for the next observation. Repeatedly
refitting a model, as required by broader frameworks, typically consumes time and limited resources needed for a
streaming decision and the preparation or decision making step itself. Moreover the high resource consumption often limits the evaluation of a larger lead time and methods (such as autoregression) behave surprisingly differently as lead time changes. 
 As a result, forecasting steps explainable at the level of a single step, often become opaque and uninterpretable from 
end-to-end journey from collection to a decision. 

Thus the partitioning of the problem, be it in form of data cleaning and predicting, or as a data forwarding
problem and a machine learning problem, has been detrimental to both aspects of the partitioning in most of these cases.
This situation has been mirrored in other learning settings. Energy-based learning provides a common framework for improving predictions across different settings \citep{lecun2006tutorial,dai2026energy}; yet classical decision trees provide multiple avenues of targeted improvement based on particular signals and are considered interpretable. Both of these sets of techniques remain orthogonal to the algorithmic necessity of dynamic data streams. Random Cut Forests (RCF) \citep{guha2016rrcf} were proposed as a mechanism for connecting decision trees with dynamic data streams, and RCF based forecasters \citep{opensearchforecast,guha2019rcfblog,li2025missing},
use tree regression to complete a history one observation at a time similar to the autoregressive methods.

In a recent development \citep{companion2026anisotropic} show that random cuts in RCF localize
low-affine-dimensional data in $\ell_1$ without rotating the inputs. This is surprising because this property is not true for many classes of axis aligned trees that are typically used in learning tasks, \citep{dasgupta2008random,verma2009spatial}. Rotations and transformations create many of the issues of variational stability, and many non-axis aligned operations are not aligned with interpretability; and interpretability is often necessary to define, recognize and mitigate noise.
The companion paper also shows that the averaged tree energy lies between direct $\ell_1$ Laplace energies at two scales, so the ensemble of tree Laplacians tracks diffusion on the original data up to a change of scale \citep{companion2026anisotropic}. This opens up an obvious question if these new connections can be used to develop forecasting algorithms that retain the better parts of energy based frameworks, simplicity and end to end interpretability, and of course, streaming data. 

We show that the answer is likely positive. A persistent affine recurrence of order $r$
generates shingles $s_t=(x_{t-S+1},\ldots,x_t)$ of length $S$ (vectors used in autoregressions) whose affine dimension remains $r$ in appropriate limits.  For bounded affine signals, we bound continuation
error by the average discrepancy per observed lag, uniformly in the
forecast lead $h$. Redundancy therefore offsets the growth of a bounded
noise budget, $S\sigma$ for observation errors of size at most $\sigma$,
with shingle length. We also analyze nonlinear responses
that affine autoregression cannot express and state when random cuts can
localize a nonlinear shingle cloud. These results explain when the
retained geometry can support energy-based forecasts. The same
construction applies to scalar and multivariate streams. Its gains
depend on the lead, the dynamics, and how the observations are
corrupted under spikes and obfuscating observation noise. The evaluation also
examines sustained spikes and multivariate dynamics. 
The stream determines when that evidence becomes available. At time
$t$, the history $s_t$ ending at $t$ is available as a query $q$. A historical
context $s_i$ ending at $i$ supplies its lead-$h$ target $x_{i+h}$ once $i+h\leq t$.
The full $H$-step block $(x_{i+1},\ldots,x_{i+H})$ becomes observable at $i+H$. At time $t$, a
recent history can already tell us something about lead $8$ even though
its lead-$16$ outcome is still unknown.
A tree can route a query to a close historical context before that
context has a complete response.

\paragraph{Information flow.}
A stream supplies two kinds of information on different clocks. The
geometry of histories is available at once: at time $t$ the query and
every retained context can be compared. Outcomes arrive late: the
lead-$h$ response of $s_i$ exists only from time $i+h$. The forecaster
uses the two in that order and never in reverse. A geometric stage
reads the retained contexts and their observed continuations, repairs
the query where needed, and requires only a bound on the observation
error, not a model of it. A statistical stage then learns from the
errors of issued forecasts as their targets arrive. Its estimates
never re-enter the forest, which continues to receive the actual
observations. This one-way flow removes the circular dependency
described above: cleaning does not wait for a fitted model, and the
fitted correction does not alter the geometry it corrects.

The flow has a precise form. Write $q^*$ for the clean history
underlying the observed query $q$ and $\mathcal O_t$ for the
observations from which the forecast is computed, including the
independent randomness of the forest. Suppose that $q^*$ determines the
conditional mean $f_h(q^*)$ of the clean target, which is the
continuation itself when the dynamics are deterministic, and that the
observations add nothing beyond it: $Y=x_{t+h}=f_h(q^*)+\epsilon$ with
$\E[\epsilon\mid\mathcal O_t,q^*]=0$ and $\E\epsilon^2=v$. For any
forecast $\widehat y_h$ computed from $\mathcal O_t$,
\begin{equation}
 \E(\widehat y_h-Y)^2
 =\underbrace{v}_{\text{new disturbance}}
 +\underbrace{\E\operatorname{Var}\bigl(f_h(q^*)\mid\mathcal O_t\bigr)}_{\text{state not recovered from }\mathcal O_t}
 +\underbrace{\E\bigl(\widehat y_h-\E[f_h(q^*)\mid\mathcal O_t]\bigr)^2}_{\text{excess}} .
 \label{eq:handoff}
\end{equation}
The first two terms form the Bayes risk given $\mathcal O_t$, and the
third is the excess over it. The last two terms sum to
$\E(\widehat y_h-f_h(q^*))^2$. A certificate
$|\widehat y_h-f_h(q^*)|\le C(q)$, computed at the query, therefore
bounds both by $\E\,C(q)^2$: the geometric stage controls everything
except $v$. The statistical stage can reduce only the excess, by
learning from matured errors, and can describe $v$ only through
calibration. For a stream over a finite alphabet whose next character
depends on the last $k$, the decomposition is exact
(Theorem~\ref{thm:categoricalthreshold}). The state term is maximal
for every history shorter than $k$ and zero from $k$ on. The excess
vanishes once the continuation law at the recovered word is estimated,
and $v$ is what remains. The rest of the paper realizes this
finite-category picture for real-valued streams, replacing exact
recovery of the word by a bound on matching distance.

Computing $C(q)$ on a stream requires three ingredients together.
Proximity of histories must imply proximity of continuations at every
lead, with a constant that does not grow with the history length. For
shingles of bounded affine signals, normalizing by the observed lags
supplies this (Theorem~\ref{thm:shinglecontinuation}). A maintained
structure must localize such shingle clouds without rotating them;
random cuts do so in $\ell_1$ \citep{companion2026anisotropic}. The
reading must also report, from quantities available at the query, how
much matching distance it pays. \citet{companion2026anisotropic}
maintain ensembled tree Laplacians on a stream of points. On a stream
of shingles their partition mass becomes such a report, the term
$\eta\log(M/Z)$ of Theorem~\ref{thm:readingcertificate}. Neither the
shingle geometry nor the streaming Laplacians alone yields the
certificate; their combination is what places a geometric stage
in front of a statistical one.

The results in this paper underscore two new interdependent applications --- first, the need for repair, where recording/measurement errors are systematically controlled to determine the correct context that corresponds to underlying unknown but likely small affine dimension of the input.
Second, many forecasters can be made significantly better using an Extrapolator--Corrector paradigm which uses the trees to 
mimic a proximal method \citep{parikh2014proximal}. The correction balances the
cost of departing from the proposal against an energy defined by the
available evidence. The interface allows us to vary the extrapolator
or the correction energy independently.\footnote{The predictor--corrector
of \texttt{ThresholdedRandomCutForest} in the AWS and Streaming
Algorithms implementations provides a precedent
\citep{awsrcfcode,rcfcode}. An anomaly score proposes a candidate anomaly.
Reconstruction of the expected observation and rescoring of a temporary
shingle assess whether the evidence supports the proposal. For
forecasting, we separate the proposal from its evaluation against the
retained geometry and learn from issued errors as their targets arrive.}
These operations extend the distinction between query intents in
\citet{companion2026anisotropic}. A passive reading holds the historical
model fixed and estimates the future from the observed context.
A transductive reading lets the query and its candidate completions
participate in the inference. The algorithms specifies which quantities the forecaster holds fixed
and which evidence it uses.

\paragraph{Measuring forecast error.}
Harmonic semisupervision propagates a few labels through a similarity graph \citep{zhu2003semisupervised}. Kron reduction computes it exactly on fewer vertices: temporal label propagation eliminates old points to maintain the solution on a stream \citep{wagner2018temporal}, and the ensemble of random cut trees \citep{guha2016rrcf} admits an exact sparse realization that eliminates each tree's internal vertices \citep{companion2026anisotropic}. In both, the labels are supplied externally. A forecasting stream labels itself: the lead-$h$ response of every context arrives $h$ steps later. Matured continuations form the labeled boundary, and the immature recent contexts, including the query, are the unlabeled points. Analog forecasting uses such self-supplied successors from a fixed catalog \citep{lorenz1969atmospheric,platzer2021analog}, graph stitching composes them across trajectories \citep{baek2025stitching}, and total-variation propagation on networks gives flow conditions for accuracy \citep{jung2019network}; none of these models the delay with which the labels arrive.
Measurement of error and evidence in a self-labeling data stream remains a central question,
and standard definitions of energy are not simple estimators such as distinct elements or norms and
correspond to a renewal process in electrical networks over shingled observations\footnote{It is poignant that
in his lecture on electrical units, William Thomson remarked that
``when you can measure what you are speaking about, and express it
in numbers, you know something about it'' in \emph{Electrical Units of Measurement, Popular Lectures and
Addresses}, vol.~I (Macmillan, 1889), p.~73. We believe the ability to measure the lead time over longer streams and longer lead times has been instrumental in uncovering the core stability and error issue in forecasting.}.
We measure errors in a finer granularity based on forecast origin and lead.
Persistence and autoregression provide next-step benchmarks.
Seasonal naive provides a benchmark at the seasonal lead.
Within each run, all methods use the same scored origins. We compare
their errors under spikes, persistent observation noise, and
corruption of stored continuations.

Each section supplies one part of \eqref{eq:handoff}.
Section~\ref{sec:historygeometry} fixes the target $f_h$ and its
continuation constant, sizes the state term under observation error,
and gives the finite-alphabet case in which every term is exact.
Section~\ref{sec:rcfcast} shows that random cuts localize the shingle
cloud, bounds the matching radius of masked completion, and uses repair
to reduce the error that a corrupted query contributes to the
certificate. Section~\ref{sec:energycast} turns the partition mass of
the retained continuations into the certificate $C(q)$, extends it to
partially observed continuations, and charges an explicit term when
the history does not determine a single continuation.
Section~\ref{sec:larger} is the statistical stage: it combines
forecasts using matured errors, bounds the effect of contaminated
continuations on the risk, and calibrates from issued errors.
Section~\ref{sec:readings} evaluates the methods on taxi demand,
seasonal streams, and the Lorenz systems under a common streaming
protocol. It scores every method against the clean target, so that
$v$ contains only the innovations of the stream. The appendices contain
supporting proofs, additional reconstruction models, multivariate
predictability results, and detailed experimental tables.

\subsection{Prediction Methods and Related Work}
\label{sec:commonprediction}

The benchmarks use different observations and representations to estimate
the continuation.

\emph{Seasonal naive.} For a known period $P$, the forecast of
$x_{t+1}$ is $x_{t+1-P}$. Longer forecasts repeat the most recent
cycle. This is the seasonal random-walk forecast and the limiting
seasonal smoothing rule that uses the latest value at each phase
\citep{hyndman2008forecasting,box2015time}.

\emph{Autoregression (AR).} An affine AR predictor uses $m$ observed
lags through $c+\sum_{j=1}^m a_j x_{t+1-j}$. An autoregression can
iterate its one-step fit or fit a separate predictor for each lead
\citep{marcellino2006comparison,chevillon2007direct}.
The number of lags specifies the inputs to a forecast. The length of
the fitting sample specifies how much data the method uses to estimate
the coefficients \citep{brockwell1991time}.

\emph{Exponential smoothing and seasonal ARIMA.} Additive Holt--Winters
updates the level, trend, and seasonal state from the latest observation
and its phase \citep{winters1960forecasting,hyndman2008forecasting}.
The airline model, SARIMA$(0,1,1)(0,1,1)_P$, models short- and
seasonal-lag residuals after ordinary and seasonal differencing
\citep{box2015time}. Both methods carry information through recursive
states or residuals.

\emph{Prophet.} The basic model uses a calendar-time trend, seasonal
Fourier components, and specified events \citep{taylor2018forecasting}.
Past observations determine the fitted coefficients. The
calendar-time representation is useful when event timing is known.

\emph{Analog and kernel forecasting.} Analog forecasting estimates
future observations from recorded continuations of similar historical
states \citep{lorenz1969atmospheric,zhao2016analog}. A normalized analog
average uses affinities $k(q,q_i)\ge0$ and predicts
$\sum_i k(q,q_i)y_i/\sum_i k(q,q_i)$ when the denominator is positive.
\citet{berry2015nonparametric} represent evolution in a diffusion-map
basis. \citet{giannakis2023streaming} develop streaming kernel analog
forecasts using random Fourier features and randomized Nystr\"om
compression, with lead-specific readouts $\widehat z_h=W_h\varphi(q)$.
Their Lorenz experiments use instantaneous observed coordinates.
Delay coordinates allow KAF and the tree forecast to receive the same
history. Gaussian-process regression conditions on observed responses
using a kernel covariance \citep{rasmussen2006gaussian}.

\emph{Learned reconstruction and diffusion.}
\citet{bao2017deep} use stacked autoencoders to extract features for
an LSTM forecaster. Under suitable regularization and limiting
assumptions, reconstruction displacement estimates the gradient of
log density \citep{alain2014regularized}. DCRNN combines random walks
on a spatial graph with a temporal encoder--decoder
\citep{li2018diffusion}. TimeGrad learns conditional distributions for
forecasting, and CSDI uses conditional denoising diffusion for
imputation \citep{rasul2021timegrad,tashiro2021csdi}.

\section{Geometry of Shingled History}
\label{sec:historygeometry}

The forecaster needs two facts about its histories. The first is whether
they identify the target at lead $h$. The second is how far that target
can change across nearby histories. When clean continuations satisfy
\[
 \|F_H(s)-F_H(q)\|\le L_H\|s-q\|_1 ,
\]
Sections~\ref{sec:rcfcast} and~\ref{sec:energycast} can turn a matching
distance into an error bound. This section gives conditions for that
inequality and uses a finite alphabet to show what happens when the
history is too short to identify the continuation.

\subsection{Shingles, Real Affine Signals and Nonlinearity}
\label{sec:shingles}

\begin{definition}[Shingle]
\label{def:shingle}
For a stream $(x_t)$ with $x_t\in\R^d$, the shingle of length $S$ at
origin $t$ is $s_t=(x_{t-S+1},\ldots,x_t)\in(\R^d)^S$.
\end{definition}

\begin{definition}[Continuation and observed prefix]
\label{def:continuation}
The lead-$h$ response of $s_i$ is $x_{i+h}$. Its length-$H$
continuation is $(x_{i+1},\ldots,x_{i+H})$.
At time $t\ge i$, the first $\min\{H,t-i\}$ responses form its
observed prefix. The continuation is mature at time $t$ if
$i+H\le t$.
\end{definition}

The shingle cloud is the collection of history points. Its affine
dimension is the dimension of its affine hull. For instance, triples
satisfying $w=2v+u$ have affine dimension two if they span that plane.
Advancing the window gives
\begin{equation}
 s_{t+1}=\bigl((s_t)_2,\ldots,(s_t)_S,x_{t+1}\bigr).
 \label{eq:shift}
\end{equation}
A completion chooses the last block on this slice of shingle space.
The free part is a line for scalar observations and has dimension $d$
for vector observations.

\paragraph{Affine recurrences.}
\label{sec:affine}

\begin{definition}
\label{def:affinerecurrence}
A sequence $(x_t)$ obeys an affine recurrence using $r$ lags if there
are $c,a_1,\ldots,a_r\in\R$ with
$x_{t+1}=c+\sum_{i=1}^ra_ix_{t+1-i}$ for all admissible $t$.
The coefficients may be zero. The sequence is persistent at this
lag length if the $r$-shingles $(x_{t-r+1},\ldots,x_t)$ affinely
span $\R^r$.
\end{definition}

Subtracting successive recurrence equations eliminates the fixed offset:
\begin{equation}
 x_{t+1}=x_t+\sum_{i=1}^{r}a_i(x_{t+1-i}-x_{t-i}).
 \label{eq:offsetfree}
\end{equation}
Persistence sets the increment to zero. With $r=1$ and $a_1=1$,
\eqref{eq:offsetfree} extrapolates the last observed slope.
Using the increment from the previous cycle of length $P$ gives
$x_t+x_{t+1-P}-x_{t-P}$, a seasonal forecast adjusted by the level
difference $x_t-x_{t-P}$. The offset-free recurrence uses $r+1$
observations and fits in a completion shingle with $S\ge r+2$.

\begin{theorem}[Affine geometry of scalar shingles]
\label{thm:shinglegeometry}
\label{prop:affinedim}
\label{prop:determinacy}
Let $C_S$ be the clean $S$-shingles of a scalar sequence satisfying an
affine recurrence of order $r$. If the $r$-shingles affinely span
$\R^r$, then $\dim\aff C_S=\min(S,r)$. For $S\ge r$, the affine
hull is the graph of the recurrence iterated from its first $r$
coordinates. The last coordinate is an affine function of the first
$S-1$ on $C_S$ exactly when $S\ge r+1$.
\end{theorem}
\begin{proof}
For $S\ge r$, iterating the recurrence maps each initial block
$u\in\R^r$ to a shingle $(u,Au+b)$ for some matrix $A$ and vector $b$.
The map is an affine injection. The initial blocks affinely span
$\R^r$, so their images span this graph. For $S<r$, projecting the
$r$-shingles onto the first $S$ coordinates gives $C_S$ and has full
affine span in $\R^S$. When $S\ge r+1$, the preceding $r$ values in
the shingle determine the last value by the recurrence. For $S\le r$,
any affine rule for the last coordinate would put $C_S$ in a proper
affine hyperplane, contradicting its full span.
\end{proof}

\paragraph{Continuation bounds.}
Each block of $r$ consecutive observations determines the continuation.
Comparing the blocks separately makes explicit how shingle length
enters the error bound. Write the recurrence of
Definition~\ref{def:affinerecurrence} in companion form, with state
$v_t=(x_t,x_{t-1},\ldots,x_{t-r+1})^\top$ and $a=(a_1,\ldots,a_r)^\top$:
\[
 v_{t+1}=Av_t+c\,e_1,\qquad x_{t+1}=a^\top v_t+c,
\]
where $A$ is the companion matrix of the coefficients. For one
sequence, let $V$ be the linear span of the differences $v_t-v_s$
of its states, and put
\[
 L_k=\sup_{u\in V,\ u\neq0}\frac{|a^\top A^ku|}{\|u\|_1},
\]
with $L_k=0$ when $V=\{0\}$. Thus $L_k$ is the largest change of the
next value per unit $\ell_1$ change of the state $k$ steps earlier,
along the directions the sequence actually takes.

\begin{theorem}[Continuation from a long shingle]
\label{thm:shinglecontinuation}
Let $(x_t)$ obey an affine recurrence using $r$ lags, let $S\geq r$
and $m=\lfloor S/r\rfloor$. For two $S$-shingles $p$ and $q$ of the
sequence, ending at origins $t$ and $t'$, write
$\Delta_h=|x_{t+h}-x_{t'+h}|$ for the difference of their values $h$
steps ahead, and $d_j=\|p^{(j)}-q^{(j)}\|_1$ for the distance between
their $j$th blocks of $r$ coordinates, counted from the most recent,
$j=0,\ldots,m-1$.
\begin{enumerate}
\item[(i)] For every block $j$ and every lead $h\geq1$,
\begin{equation}
 \Delta_h\leq L_{jr+h-1}\,d_j .
 \label{eq:blocklead}
\end{equation}
Hence $\Delta_h\le\min_jL_{jr+h-1}d_j$, and, with $1/0$ read as
$+\infty$,
\begin{equation}
 \Delta_h\leq\frac{\|p-q\|_1}{\sum_{j=0}^{m-1}L_{jr+h-1}^{-1}}.
 \label{eq:blockcontinuation}
\end{equation}
\item[(ii)] If the sequence continues indefinitely and is bounded,
$L=\sup_kL_k$ is finite, and
\begin{equation}
 \sup_{h\geq1}\Delta_h\leq\frac{L}{m}\|p-q\|_1\leq\frac{2rL}{S}\|p-q\|_1.
 \label{eq:averagelag}
\end{equation}
\item[(iii)] Suppose further that each observed value differs from the
clean one by at most $\sigma$. If two observed $S$-shingles lie within
$\ell_1$ distance $\Delta$, their clean values $h$ steps ahead differ,
for every $h$, by at most
\begin{equation}
 2rL\left(\frac{\Delta}{S}+2\sigma\right).
 \label{eq:noisycontinuation}
\end{equation}
At $\Delta=16S\sigma$, the scale above which Corollary~1 of
\citet{companion2026anisotropic} guarantees localization, this is
$36rL\sigma$, whatever the shingle length.
\end{enumerate}
\end{theorem}
The proof is in Appendix~\ref{app:continuationproof}.

Dividing the total discrepancy by the number of disjoint blocks
offsets the growth of the noise budget $2S\sigma$. A strict majority
of blocks with controlled errors also suffices
(Appendix~\ref{cor:grosserror}). Boundedness supplies the uniform
constant: for $x_{t+1}=2x_t$, $L_k=2^{k+1}$ and older blocks give
weaker bounds.

\paragraph{Nonlinear continuations.}
A nonlinear dynamical system has a continuation bound wherever its
delay map has a Lipschitz inverse and the lead map is Lipschitz on
the corresponding states. If the inverse constant is $1/b$ and the
lead map has constant $A_H$, take $L_H=A_H/b$. Lead dependence matters:
for $F(x)=2x^2-1$, $F^h(\cos\phi)=\cos(2^h\phi)$
(Example~\ref{ex:chebyshevblocks}).

A short-lead predictor can be accurate even with an ill-conditioned
delay map. If $|x'''|\le M_3$ on $[t-2\delta,t+\delta]$, the interpolation
remainder gives
\begin{equation}
 \left|x(t+\delta)-
   \bigl(3x(t)-3x(t-\delta)+x(t-2\delta)\bigr)\right|
 \le M_3\delta^3.
 \label{eq:shortleadquadratic}
\end{equation}
This predicts the clean Lorenz~'63 $x$ coordinate locally without
recovering the other state variables (Appendix~\ref{sec:granger}).

\subsection{Bayes Risk and Continuation}
\label{sec:bayeslags}

At a fixed lead, let $Y$ be the square-integrable target and let
$X_m=(x_{t-m+1},\ldots,x_t)$ denote the observed history. Write
$\eta_m=\E[Y\mid X_m]$. For a class $\mathcal F_m$ of square-integrable
predictors, conditional-mean orthogonality gives
\begin{equation}
 \inf_{f\in\mathcal F_m}\E[(Y-f(X_m))^2]
 =\underbrace{\E[\operatorname{Var}(Y\mid X_m)]}_{\text{Bayes risk}}
 +\underbrace{\inf_{f\in\mathcal F_m}
                 \E[(\eta_m-f(X_m))^2]}_{\text{representation error}}.
 \label{eq:lagriskdecomposition}
\end{equation}
This identity concerns the history $X_m$. With the forecaster's full
information $\mathcal O_t$ as in \eqref{eq:handoff}, any change to an
algorithm computed from that information affects its excess risk.
Changing the observations available for conditioning can change the
Bayes risk itself. For nested histories and
$B_m=\E[\operatorname{Var}(Y\mid X_m)]$, conditional-mean orthogonality
gives
\begin{equation}
 B_m-B_{m+1}=\E[(\eta_{m+1}-\eta_m)^2].
 \label{eq:lagbayesgain}
\end{equation}
The deterministic bounds below control the error of individual
forecasts, given a continuation constant and error bounds. The risk
results describe expected loss under stated signal, noise or
contamination models.

\paragraph{Finite-alphabet continuations.}
\label{sec:categorical}
\label{sec:chains}
Consider a stream that copies the character from two steps back with
probability $0.8$ and otherwise draws a fresh fair binary character.
In stationarity, two observations give $90\%$ next-character accuracy
and one gives $50\%$. The following family gives the threshold for
an alphabet of size $K_{\rm alph}$ and a history of length $k\ge1$. Let
$\mathcal A=\{0,\ldots,K_{\rm alph}-1\}$, $K_{\rm alph}\ge2$, and
$W_t=(x_{t-k+1},\ldots,x_t)$. Choose a deterministic map
$F:\mathcal A^k\to\mathcal A$. Require that for each fixed tail $u$
of length $k-1$, the values $F(a,u)$ run through all $K_{\rm alph}$ characters as
$a$ runs through the alphabet. Copying the oldest character satisfies
this requirement, as does $F(a,b,c)=a+bc\pmod 3$ on three characters.
At each step choose $F(W_t)$ with probability $\alpha$, or draw a
uniform character with probability $1-\alpha$, independently of earlier
choices. Thus
\begin{equation}
 \Prob(x_{t+1}=b\mid W_t=w)
 =\frac{1-\alpha}{K_{\rm alph}}+\alpha\,\one_{\{b=F(w)\}},
 \qquad 0<\alpha<1.
 \label{eq:categoricalchain}
\end{equation}
Given the word $w$, the character $F(w)$ has probability
$p_\star=(1-\alpha)/K_{\rm alph}+\alpha=1/K_{\rm alph}+\varepsilon$, where
$\varepsilon=\alpha(1-1/K_{\rm alph})$, and every other character has probability
$p_0=(1-\alpha)/K_{\rm alph}$.

\begin{theorem}[Finite-alphabet threshold]
\label{thm:categoricalthreshold}
The window chain in \eqref{eq:categoricalchain} has a unique uniform
stationary distribution on $\mathcal A^k$. In stationarity, every
$\mathcal A$-valued predictor using only the last $m<k$ values has accuracy exactly
$1/K_{\rm alph}$. Given the last $k$ values, $F(W_t)$ is the unique conditional
mode, with accuracy $1/K_{\rm alph}+\varepsilon$. No predictor using the entire
past has greater accuracy. The optimal log loss
$\mathcal H_m=H(x_{t+1}\mid X_m)$ is
\[
 \mathcal H_m=\begin{cases}
 \log K_{\rm alph}, & m<k,\\
 -p_\star\log p_\star-(K_{\rm alph}-1)p_0\log p_0, & m\ge k.
 \end{cases}
\]
Under squared loss on one-hot encodings the optimal risk is $1-1/K_{\rm alph}$
for $m<k$ and $(1-1/K_{\rm alph})(1-\alpha^2)$ for $m\ge k$. Thus the $k$th lag
strictly lowers both optimal losses, and every subsequent lag has zero
conditional-information gain.
\end{theorem}
The proof is in Appendix~\ref{sec:forecastresolution}.
In the terms of \eqref{eq:handoff} with the last $m$ values as the
observations, the new disturbance is $v=(1-1/K_{\rm alph})(1-\alpha^2)$, and the
state term is $\alpha^2(1-1/K_{\rm alph})$ for every $m<k$ and zero for $m\ge k$.

A one-step masked forecast exposes $S-1$ known characters. Its
information threshold in this example is therefore $S=k+1$. At that
length a sufficiently accurate estimate of the continuation law can
attain the rule's accuracy $1/K_{\rm alph}+\varepsilon$.

\paragraph{Recovering a finite-category continuation.}
\label{sec:categoricalcompletion}
A strict majority of trees can recover the clean word when the
observation error is less than half the alphabet gap and the matched
leaves satisfy Appendix~\ref{cor:imcsymbol}. To recover the continuation
law, retain class masses. A coordinatewise median of one-hot
responses can return the zero vector: in the ternary model with
$0<\varepsilon<1/6$, even the largest class probability is below
$1/2$. For responses $b_i$ with nonnegative weights $v_i$ and
$V=\sum_i v_i>0$, use
\begin{equation}
 \widehat p=V^{-1}\sum_i v_i e_{b_i}.
 \label{eq:categoricalenergy}
\end{equation}
This minimizes weighted squared loss on the indicator responses
\citep{brier1950verification,gneiting2007strictly}. Its excess squared
risk is $\E\|\widehat p-p\|_2^2$. Estimating every class probability
within $\alpha/2$ recovers the mode because its margin is $\alpha$.
This condition still requires enough representative responses at
the matched histories.

\label{sec:nonlinearexample}
For a fixed history, the three-state example isolates representation
error. Start in the uniform stationary law on $\{-1,0,1\}$ with
transition probabilities
\begin{equation}
 P_\theta(s,u)=\frac13+\frac\theta2(s^2-2/3)u,\qquad 0<\theta<1.
 \label{eq:quadraticchain}
\end{equation}
The conditional mean is
$\theta(s^2-2/3)$, so a three-leaf tree attains risk $2/3-2\theta^2/9$.
Every fixed-coefficient affine predictor on finitely many lags has
risk $2/3$ (Appendix~\ref{prop:nonlinearforecast}).
Theorem~\ref{thm:nonlinearpassive} bounds the additional error from
finite retained samples and imperfect matching.

\subsection{Observation Error}
\label{sec:reconstructions}

With bounded errors $|y_t-x_t|\le\sigma$, each observed increment
has error at most $2\sigma$. The one-step error of the fixed rule
\eqref{eq:offsetfree} is therefore at most
$\sigma+2\sigma\sum_i|a_i|$. In a stochastic AR model, differencing
also induces correlation between the new random disturbances
\citep{brockwell1991time}.

Under a noise law, redundant lags can help beyond the clean
reconstruction threshold. The next proposition gives a case in
which averaging estimates from disjoint blocks makes this precise.

\begin{proposition}[A noisy recurrence at an arbitrary level]
\label{prop:noisyrecurrence}
Let
\[
 x_t=\mu+\sum_{j=1}^J A_j\cos(\omega_jt+\Phi_j),
\]
where $\mu\in\R$, $A_j>0$, the frequencies $\omega_j\in(0,\pi)$
are distinct, and the phases are independent and uniform. The clean
cloud has affine dimension $r=2J$ for $S\ge r$. Observe
$y_t=x_t+n_t$ with mean-zero white noise of variance $s^2>0$,
independent of the signal. Let $v_m$ be the minimum mean squared error
of an affine predictor of $y_{t+1}$ from its last $m$ observations.
Then $v_m>s^2$ for every finite $m$ and $v_m-s^2=O(1/m)$.
For fixed frequencies, averaging reconstructions from disjoint blocks
of $r+1$ observations achieves the stated rate with coefficients
independent of $\mu$.
\end{proposition}
The rate follows from uniformly bounded reconstruction coefficients
for the disjoint blocks: the extended recurrence has distinct roots
of unit modulus. Appendix~\ref{app:signalcalculations} gives the proof.

\paragraph{Observation-error gain.}
\label{sec:onevalue}
For a fixed affine forecast $\widehat y_h=c_h+\sum_j w_{h,j}y_j$,
observation perturbations $e_j$ change the forecast by
$\sum_j w_{h,j}e_j$. Independent centered errors of variance $s^2$
add variance $s^2\sum_j w_{h,j}^2$. With noise-free inputs, persistence
and linear extrapolation at lead one have biases
$x_t-x_{t+1}$ and $2x_t-x_{t-1}-x_{t+1}$, respectively. With independent
observation errors their variance terms are $s^2$ and $5s^2$.
Extrapolation gains when its squared-bias reduction exceeds $4s^2$.

Large gains can occur even for a stable AR fit. A spike can also
change the fit itself or displace the query from the support of a
kernel estimate. Appendix~\ref{app:impulsecalculations} treats
these effects and gives the fixed seasonal identities.

\section{Tree Geometry, Masked Completion and Repair}
\label{sec:rcfcast}

Random cut trees organize retained shingles by their coordinate ranges.
This section analyzes the effect of that geometry on masked
completion and on the repair of corrupted observations.

\subsection{Random Cut Forests and Localization}
\label{sec:rcfgeometry}
\label{sec:localgeometry}

\begin{definition}[Random cut tree and its boxes]
\label{def:randomcuttree}
For a nonempty finite collection of points at vertex $v$, let
$B_v$ be their axis-parallel bounding box, with coordinate widths
$w_j(v)$ and total range $R(B_v)=\sum_j w_j(v)$.
If $R(B_v)>0$, choose coordinate $j$ with probability
$w_j(v)/R(B_v)$ and cut uniformly across its interval. Recurse
on each resulting subset until all records in a leaf coincide.
The forest comprises random cut trees on retained samples; a
leaf may represent multiple records at the same location.
\end{definition}

This is the construction of \citet{guha2016rrcf}, who also give
insertion and deletion operations preserving the tree distribution
as the sample changes. The streaming sampling policy determines
which observations are represented. The following geometric
results concern the retained sample, not an assumed uniform reservoir.
For two points $x,y\in B_v$, the probability that this cut separates
them is $\|x-y\|_1/R(B_v)$: the coordinate-selection probability
times the separating fraction of its interval is
$|x_j-y_j|/R(B_v)$, and we sum over coordinates.

For a persistent affine recurrence, the retained points lie in
the span from Theorem~\ref{thm:shinglegeometry}. The sample has
the full dimension $r$ as soon as it contains $r+1$ affinely independent
shingles. The cut law works in the observed coordinates.

\begin{corollary}[Localization of recurrence shingles]
\label{cor:affineforecast}
For a persistent affine recurrence using $r$ lags and $S\geq r+1$,
the forecast line through a clean history meets the full clean
affine span at its unique true continuation. On a finite retained
sample of clean shingles, for any fixed failure probability,
after $O(r^2\log(1+r))$ levels every remaining cell has $\ell_1$
data diameter at most half that of the sample, independently of $S$.
\end{corollary}
\begin{proof}
The recurrence fixes the last coordinate on the line. The affine
dimension of the retained sample is at most $r$. Apply the affine
localization theorem of \citet{companion2026anisotropic} to this
sample; a singleton has diameter zero.
\end{proof}

With bounded scalar observation errors, the companion localization
result applies above diameter $16S\sigma$. By
Theorem~\ref{thm:shinglecontinuation}(iii), a cell at that scale
has clean continuation diameter at most $36rL\sigma$. For nonlinear
delays the corresponding geometric parameters come from the inverse
delay map and the summed coordinate ranges.

\begin{theorem}[Localization of observable nonlinear shingles]
\label{thm:nonlinearlocalization}
Let the retained shingles be the image of a finite subset of
$U\subseteq\R^d$ under a delay map $\Psi$ with $m$ observed
coordinates. Suppose for $u,v\in U$ that
\[
 b\|u-v\|_1\leq \|\Psi(u)-\Psi(v)\|_1,\qquad
 |\Psi_j(u)-\Psi_j(v)|\leq L_j\|u-v\|_1,\quad b>0.
\]
Put $C=(\sum_{j=1}^m L_j)/b$. If the sample has positive data
diameter $\Delta$, then after
\[
 \left\lceil 4C\left[2d\log(1+32C)+\log(1/\delta)\right]\right\rceil
\]
levels every surviving cell has data diameter at most $\Delta/2$,
with probability at least $1-\delta$, for $0<\delta<1$.
\end{theorem}

Appendix~\ref{app:nonlinearlocalization} adapts the affine proof of
\citet{companion2026anisotropic}. The state coordinates serve to
bound the covering number and the coordinate ranges. The tree
continues to cut the observed delays.

For fully observed flows at a fixed elapsed history, the ratio $C$
can be bounded independently of the number of delay observations.
Partial observations require a quantitative observability bound.
Examples~\ref{ex:lorenzlocalization} and~\ref{ex:doublingcounterexample}
and Appendix~\ref{prop:affinedescriptors} give the detailed
conditions, a limitation of metric dimension alone, and the effect
of appending affine descriptors.

\subsection{Masked Completion and Repair}
\label{sec:caster}

Masked completion uses a tree to select a plausible historical value
for a missing observation. In a forecast it appends that value to a
temporary shingle, so the quality of each match matters again at the
next lead.

\begin{definition}[Iterative masked completion (IMC)]
\label{def:imc}
RCFCaster \citep{awsrcfcode,rcfcode} shifts the query shingle and masks its last
coordinate. Each tree follows known-coordinate cuts and explores both
children at cuts on the missing coordinate. Its conditional visitor
selects a reached leaf and returns that leaf's missing-coordinate
value. RCFCaster takes the median of the values returned by the trees,
appends it to the temporary shingle, and repeats to reach the requested
horizon. This is iterative masked completion (IMC). A rollout reads the
same retained forest at every step.
\end{definition}

The intent differs from ordinary passive routing: the query is
incomplete, and the score of each candidate completion is computed
with that completion participating in the scoring calculation.
The forest remains fixed across these hypothetical reads.

For selected values $\tilde y_T(q)$ from $N$ trees, the scalar median
satisfies
\begin{equation}
 \hat z_{\rm caster}(q)\in\operatorname*{arg\,min}_{z\in\R}
             \sum_{T=1}^N|z-\tilde y_T(q)|.
 \label{eq:castermedianenergy}
\end{equation}
At centrality one the masked visitor selects a minimum-score
completion among its reached leaves (Appendix~\ref{app:repairproof}).

At a fixed snapshot, each imputed coordinate is a median of retained
values and therefore stays within their observed range even when a
known query coordinate becomes arbitrarily large. This bound applies
in the coordinates used for completion. A corrupted query can still
lead to an inappropriate leaf, and inversion of preprocessing can
introduce other dependence on the original observations. Repair and
the next theorem address the matching error.

\paragraph{Repairing a flagged observation.}
An anomaly record stores an expected value for an observation flagged
at time $a$. At origin $t$, that observation occupies position
$S-(t-a)$ while it remains in the shingle. An aligned repair replaces
that coordinate on a copy of the query, in the coordinates used by the
forest. The replacement moves one position left at each subsequent
origin. The inspected RCFCaster wrapper copies an offset slice of the
saved context after the flagged step and can leave the spike in the
query. EnergyCast uses the aligned replacement. The forest continues
to receive actual observations.

\paragraph{From localization to a masked match.}
Suppose the clean one-step continuation $f$ has coordinate
sensitivities $\lambda_i$, as specified below. For selected leaf
inputs $v_{T,i}$ and supplied inputs $q_i$, define the matching
radius $R(q)$ as the smallest radius containing strictly more than
half the trees in the distance $\sum_i\lambda_i|v_{T,i}-q_i|$.
A retained witness provides a way to bound this radius before any
response values are used.

At node $v$, let $\Pi_v$ clip coordinatewise to the retained box and
let $R_v$ be its summed range. For a set of known coordinates $K$, put
\[
 d_K(v;q,a)=\|(\Pi_v q-\Pi_v a)_K\|_1,\qquad
 W_{K^c}(v)=\sum_{j\notin K}w_j(v).
\]
On a cut in coordinate $j$, clipping has no effect on the side taken
for a cut strictly inside its interval, as holds almost surely
under the cut law.
In particular, a query that exceeds the root maximum in one coordinate
takes the same sides as a query at that maximum. This applies to the
candidate leaves of a masked traversal as well as to ordinary descent.

\begin{theorem}[Clipped cut probabilities and masked locality]
\label{thm:descent}
Condition on a fixed retained sample. Take queries $q,a$ fixed
independently of the random cuts conditional on that sample. At a
shared internal node $v$, the conditional probability of a cut on a
known coordinate separating $q$ from $a$ is $d_K(v;q,a)/R_v$.
\begin{enumerate}
\item For ordinary descent, with $K$ all coordinates, write $d=d_K$.
Then
\[
 \Prob(\text{the descents separate})
 =\E\sum_{v\ {\rm internal}}\one\{q,a\text{ reach }v\}
                     \frac{d(v;q,a)}{R_v}
 \leq\E\sum_{v\in{\rm path}(a)\ {\rm internal}}\frac{d(v;q,a)}{R_v}.
\]
\item For masked completion, let $a$ be a retained witness. Follow
its path for at most $k$ cuts, stopping earlier at a leaf. Write
$V_k(a)$ for its resulting cell and let $\mathcal P_k(a)$ be the
internal nodes at which those cuts are made. The probability that
some candidate leaf has known-coordinate distance from $q$ greater
than $D+\|(q-a)_K\|_1$ is at most
\begin{equation}
 \Prob\bigl(\operatorname{diam}_K V_k(a)>D\bigr)
 +\E\sum_{v\in\mathcal P_k(a)}
          \frac{W_{K^c}(v)+d_K(v;q,a)}{R_v},
 \label{eq:maskedlocality}
\end{equation}
where $\operatorname{diam}_K$ is the $\ell_1$ diameter of the retained
data projected onto $K$.
\end{enumerate}
\end{theorem}

The proof is in Appendix~\ref{sec:maskedrouting}. The first term
of \eqref{eq:maskedlocality} can use the affine or nonlinear
localization result. If a strict majority of trees meet the
candidate-distance bound, their selected leaves give
$R(q)\le (\max_i\lambda_i)(D+\|(q-a)_K\|_1)$
when the relevant input lags lie in $K$ and share this witness
distance bound. The routing probability assumes the query is fixed
independently of the evaluated cuts conditional on the retained
sample. The displaced and aligned repair calculations in
Appendix~\ref{sec:maskedrouting} explain when held-out cuts can
supply that independence.

\begin{theorem}[Reconstruction and repair for Lipschitz continuations]
\label{thm:imcrepair}
Let $p$ be the number of input lags and $S\geq p+1$. Write
$u_i=x_{t+1-i}$ for clean input lag $i=1,\ldots,p$. Suppose
$x_{t+1}=f(u)$, with sensitivity on clean histories bounded by
\[
 |f(v)-f(u)|\leq\sum_{i=1}^p \lambda_i |v_i-u_i|,
 \qquad \lambda_i\geq0 .
\]
For the affine recurrence using $r$ lags, take $p=r$ and
$\lambda_i=|a_i|$. For \eqref{eq:offsetfree}, take $p=r+1$ and use
the absolute coefficients of its expanded linear form.
Suppose the retained input and response values differ from their clean
counterparts by at most $\sigma$ in the coordinates used for completion.

Let $q_i$ be the $i$th most recent input supplied to IMC, including
any repair, and compute $R(q)$ on these lags. Then
\begin{equation}
 \bigl|\hat z_{\rm caster}(q)-x_{t+1}\bigr|
 \leq R(q)+\sigma\Bigl(1+\sum_{i=1}^p\lambda_i\Bigr)
               +\sum_{i=1}^p\lambda_i|q_i-u_i|.
 \label{eq:imcrepairbound}
\end{equation}
In particular, a repair of lag $j$ with residual error $\rho$
contributes $\lambda_j\rho$ to the last sum. A repair older than
the last $p$ inputs can affect the bound only through leaf selection,
as measured by $R(q)$.

The same bound applies to repairing a missing coordinate of a clean
shingle on an $r$-dimensional affine span, using the median of the
selected values at that coordinate, whenever deleting the coordinate
leaves the projected span of dimension $r$. In this case use the
remaining coordinates as inputs and the absolute coefficients of an
affine reconstruction for the $\lambda_i$. If the dimension drops,
the remaining coordinates alone cannot determine the missing value
on the whole span.
\end{theorem}
The proof is in Appendix~\ref{app:mainproofs}.

An aligned repair that reduces error in lag $j$ by $d$ improves
\eqref{eq:imcrepairbound} if the matching radius grows by less than
$\lambda_j d$. A causal repair uses only the observations already
available when it is made.

\paragraph{Rollout.}
\label{cor:imcrollout}
At lead $h$, write $R_h$ for the radius at the temporary query and
$e_{h-i}$ for the error in lag $i$, whether supplied initially or
generated. Applying \eqref{eq:imcrepairbound} at that query gives
\begin{equation}
 e_h\le R_h+\sigma\Bigl(1+\sum_{i=1}^p\lambda_i\Bigr)
            +\sum_{i=1}^p\lambda_i e_{h-i}.
 \label{eq:imcrollout}
\end{equation}
The bound compounds those lag contributions when the same errors
re-enter the query. Appendix~\ref{cor:imcsymbol} gives the
conditions for rounding to the correct symbol.
Algorithm~\ref{alg:rcfcaster} specifies the processing order.

\begin{algorithm}[tbp]
\caption{RCFCaster: the inspected forecasting control loop}
\label{alg:rcfcaster}
\small
\textbf{State.} retained forest, causal preprocessor, recent anomaly
descriptor, outstanding forecasts, and horizon-specific error handler.
\begin{enumerate}\setlength{\itemsep}{2pt}
\item On an actual input $x_t$, preprocess and score it, run the
predictor--corrector logic, and update the retained forest and
preprocessor with the actual input.
\item If the forest or preprocessor is not ready, return the current
descriptor without a forecast. Otherwise compare $x_t$ with the
previously stored forecasts due now and update the error handler.
\item Copy the current transformed shingle. If requested, use the
recorded expected context to repair a recent anomaly in this copy.
\item For $j=1,\ldots,H$, shift the temporary shingle by one input
block and mark its last block missing. Invoke the existing
conditional visitor with the chosen centrality. For each missing
coordinate, record the selected leaf values' median and lower and
upper quantiles; append the median block to the temporary shingle.
\item Invert the forecast transformations. Calibrate the ranges with
the error handler, store this forecast for later comparison with
actuals, and return it with the descriptor.
\end{enumerate}
\end{algorithm}

\section{EnergyCast and Continuation Flow}
\label{sec:energycast}

EnergyCast reads recorded continuations from similar histories
\citep{lorenz1969atmospheric,yakowitz1987nearest,zhao2016analog,alexander2020operator}.
At time $t$, the lead-$h$ response of context $i$ is available if
$i+h\le t$ and its records are still accessible. In a half-hourly
demand stream, a context from one hour ago can already support leads
1 and 2 of a day-ahead forecast. A forecast issued for resource
provisioning must use the evidence available at issuance.

\subsection{Local Laplace and Available Responses}
\label{sec:passiveprobe}

\begin{definition}[Eligibility of a retained continuation]
\label{def:maturecontinuation}
At time $t$, let $P_t^T$ be the indices of contexts retained by tree
$T$, and let $\mathcal B_t$ be the observation indices available
in the buffer. A context is eligible for a length-$H$ reading if
it is retained and its mature response is still accessible:
\[
 P^T=\{i\in P_t^T:i+H\le t,\ \{i+1,\ldots,i+H\}\subseteq\mathcal B_t\}.
\]
For $i\in P^T$, the continuation of Definition~\ref{def:continuation}
is the response mark $\mathbf y_i=(x_{i+1},\ldots,x_{i+H})$ of
$s_i$.
\end{definition}

Trees cut the context coordinates. Repeated contexts can have distinct
response marks, and older eligible duplicates remain usable.

\label{sec:scoreenergy}
\begin{definition}[Continuation score energy]
\label{def:scoreenergy}
Let $r_k$ be the normalized RCF arrival score of the shingle ending
at time $k$. The implemented block weight uses
\[
 U_i=\sum_{\ell=1}^{H-1}(r_{i+\ell}-1)_+,\qquad r_i^{\rm mark}=e^{-U_i}.
\]
\end{definition}

The score factor discounts the whole block and is fixed at
eligibility. The current update order excludes the last mark's score,
so a delayed flag contributes only when it arrives before that score.
A genuine change in regime may also be discounted. The marks
themselves stay fixed \citep[cf.][]{kim2012robust}.

\begin{definition}[Pooled continuation evidence]
\label{def:pooledevidence}
Let $k_T^{\rm pass}(q,i)$ be the chosen affinity. Choose ensemble weights $\alpha_T\ge0$ summing to one. Pool all
appearances of each sequence index before normalizing:
\begin{equation}
 c_i(q)=\sum_{T:i\in P^T}\alpha_T k_T^{\rm pass}(q,i)e^{-U_i},\quad
 Z_U=\sum_i c_i(q),\quad
 Z_0=\sum_T\alpha_T\sum_{i\in P^T}k_T^{\rm pass}(q,i).
 \label{eq:eligiblemass}
\end{equation}
With $Z=Z_U>0$, let $w_i=c_i/Z$ and
$n_{\rm eff}=1/\sum_i w_i^2$. The identity-aware effective count
$n_{\rm eff}$ is computed after combining copies of a record. The partition
$Z$ measures usable affinity mass; $Z_U/Z_0$, when defined, measures
the discount due to scores. With no eligible evidence, the
continuation reading is unavailable.
\end{definition}

\label{sec:maturityshadow}
If the reached leaf carries no eligible record, a shadow search can
bypass its ineligible records and keep eligible duplicates. Mass
and passage boxes can guide that search (Appendix~\ref{sec:treekernels}).

\paragraph{Affinity and response loss.}
\label{sec:localreadings}
For a query $q$, ordinary descent selects a leaf in each tree. Let
$\mathcal L(q)$ be the resulting reference copies. Define
\begin{equation}
 \eta(q)=\frac12\sqrt{\operatorname{med}_{x\in\mathcal L(q)}
                                      \|q-x\|_2^2}.
 \label{eq:localbandwidth}
\end{equation}
With a positive floor on this bandwidth, the reading evaluates every
eligible retained copy. For $d_i=q-s_i$ the two point affinities are
\begin{equation}
 k^{\rm Lap}(q,i)=e^{-\|d_i\|_1/\eta(q)},\qquad
 k^{\rm Gauss}(q,i)=e^{-\|d_i\|_2^2/\eta(q)^2}.
 \label{eq:pointreadings}
\end{equation}
Both use the same reference scale. The forest supplies that scale and
the retained records; the point-distance calculation uses those
records directly \citep[cf.][]{terrell1992variable,zelnikmanor2004self}.

Independent Laplace and Gaussian context errors give absolute and
scaled squared residuals, respectively, in the negative log
likelihood for comparison with a fixed context. The choice of
response loss is separate. The local Laplace and local Gaussian
means both return $\sum_iw_i\mathbf y_i$. The local Laplace median
uses the same Laplace weights and minimizes absolute response error:
\begin{equation}
 \widehat y^{\rm med}_{h,j}\in\operatorname*{arg\,min}_{z}
          \sum_iw_i|z-y_{i,h,j}|.
 \label{eq:localmedian}
\end{equation}
The harness calls this median GMD1 when there is no finite
correction budget. Section~\ref{sec:gmddefinitions} gives the
budgeted rule. Averaging a vector block or taking its
coordinatewise medians can return a path outside the clean manifold.

\begin{table}[tbp]
\centering\small
\begin{tabular}{@{}lp{0.65\linewidth}@{}}
\toprule
Reported reading & Computation at a forecast origin\\
\midrule
IMC & Shift the shingle, complete the masked block, and repeat.\\
GM & Average eligible responses using passive box affinities.\\
Local Laplace & Average eligible responses using $k^{\rm Lap}$.\\
Local Gaussian & Average eligible responses using $k^{\rm Gauss}$.\\
GMD1 & Take coordinatewise weighted medians using $k^{\rm Lap}$.\\
IMC + GM & Blend the issued IMC and GM forecasts using matured errors.\\
IMC + local Laplace & Blend IMC and the local Laplace average in the same way.\\
\bottomrule
\end{tabular}
\caption{The principal forest readings in the evaluation. The Corrector
learns separate blend weights by lead and coordinate as described in
Section~\ref{sec:correctorlearning}.}
\label{tab:algorithmreadings}
\end{table}

The implementation uses IMC if the continuation reading has zero
support and records the fallback.

\subsection{Reading the Available Prefix}
\label{sec:horizonsection}
\label{sec:horizons}
\label{sec:adaptiveblocks}
A mature reading uses the same full-block eligibility rule for
every lead. The Java prefix rule \texttt{LAPLACE\_PREFIX} uses
only the first $h$ responses for donor eligibility at lead $h$.
It estimates a Laplace bandwidth at each lead from eligible
local histories. If the reached leaves provide none, it uses
the second-nearest eligible history, or the nearest when only
one is available. It averages eligible responses with Laplace
weights and optionally discounts a donor by arrival scores of
earlier responses.

\label{sec:oneorigin}
The rule accepts the longest initial run of leads that meet the
effective count threshold, two by default, counting each donor
after pooling its copies. At the first unsupported lead it
appends the accepted predictions and uses IMC for the suffix.
The mature control uses the same procedure with full-block
eligibility. This prefix rule reads each lead from the original
query; it uses a generated shingle only for the IMC suffix.
Section~\ref{sec:continuationflow} studies a further extension
that matches the endpoint of a recorded prefix to another history.

\subsection{Locality Certificates and Forecast Error}
\label{sec:maincertificate}
For retained occurrences $j$, let $b_j>0$ include the tree weight,
let $U_j\ge0$ be the response score energy, and let $\phi_j\ge0$
be the query energy. Write
$M=\sum_jb_j$, $Z=\sum_jb_je^{-\phi_j-U_j}>0$, and
$\pi_j=b_je^{-\phi_j-U_j}/Z$.

For a box row, each occurrence $j$ includes the realized placement
and the eligible record. The base weight includes the placement
probability. If the placement uses height $\rho_u$, define the
cap deficit $g_j=A_u-\rho_u$ and set it to zero for uncapped rows.
Write
\begin{equation}
 D(q)=\sum_j\pi_j\|s_j-q\|_1,\qquad G(q)=\sum_j\pi_jg_j .
 \label{def:localitycertificate}
\end{equation}

\begin{theorem}[Locality and continuation certificates]
\label{thm:readingcertificate}
\label{thm:energycastlocal}
The normalized weights satisfy
$\sum_j\pi_j\phi_j\le \log(M/Z)$. The Laplace point row thus gives
$D(q)\le\eta(q)\log(M/Z)$. The box row gives
\begin{equation}
 D(q)\le 2\eta\log(M/Z)+G(q).
 \label{eq:energycastlocality}
\end{equation}
For a box row take $\phi_j=D_{Ti}(q)/\eta$ as defined in
\eqref{eq:energycastrow}. Let $F_H$ denote the clean $H$-lead
continuation of a state. The same statement applies to a
conditional-mean continuation, with $\epsilon_j$ then including
the reference's realized disturbance.
For each reference on the query branch, suppose
$\|F_H(u_j)-F_H(u_0)\|\le L_H\|s_j^*-q^*\|_1$, where $q^*,s_j^*$
are the clean histories. Write $I$ for those references and let
$\mathbf y_j=F_H(u_j)+\epsilon_j$. The weighted mean obeys
\begin{equation}
 \begin{aligned}
 \left\|\sum_j\pi_j\mathbf y_j-F_H(u_0)\right\|
 &\le L_H\!\left[D(q)+\|q-q^*\|_1+\sum_j\pi_j\|s_j-s_j^*\|_1\right]\\
 &\quad+\sum_j\pi_j\|\epsilon_j\|
       +\sum_{j\notin I}\pi_j\|F_H(u_j)-F_H(u_0)\|.
 \end{aligned}
 \label{eq:energycastreconstruction}
\end{equation}
A single-valued Lipschitz continuation on all the matched histories
makes the last sum zero. If every off-branch discrepancy is
bounded by $B_H$, its contribution is at most $B_H$ times the
off-branch weight.
\end{theorem}
\begin{proof}
Writing $\pi_j=b_je^{-\phi_j-U_j}/Z$ gives
$\log(M/Z)=\sum_j\pi_j(\phi_j+U_j)+
\sum_j\pi_j\log(\pi_jM/b_j)$.
Both the average score energy and the relative entropy are
nonnegative. For a box row, every reference is within
$2D_{Ti}(q)+g_j$ in $\ell_1$ by the enclosing boxes
(Appendix~\ref{sec:accuracyenergycast}). For the forecast bound,
subtract the clean continuation from the mean. Charge response
error on every term and apply the Lipschitz bound only on $I$.
The triangle inequality through the observed contexts gives
\eqref{eq:energycastreconstruction}.
\end{proof}

\paragraph{Gaussian, median and affine readings.}
For Gaussian point weights, Jensen's inequality and
$\|v\|_1\le\sqrt{dS}\|v\|_2$ give
$D(q)\le\eta(q)\sqrt{dS\log(M/Z)}$, so the same forecast bound
applies. For a Laplace point median, suppose the weight of references
on the wrong branch or outside the stated context and mark error
bounds is at most $\beta<1/2$. Put $C=\eta(q)\log(M/Z)$.
For $R>C/(1/2-\beta)$, the weight at distance greater than $R$
is at most $C/R$. Thus a strict majority lies within $R$ and
satisfies the error bounds. If paired context errors total at most
$\sigma_c$ in $\ell_1$ and mark errors at most $\sigma_y$ in maximum
norm, the coordinatewise median has maximum-norm error at most
$L_H(R+\sigma_c)+\sigma_y$ with the Lipschitz constant in that norm.
When $C=0$ all positive-weight contexts coincide with the query and
one may use $R=0$.

For a bounded scalar affine recurrence, take $m=\lfloor S/r\rfloor$
and $L_H=L/m$ in maximum norm by Theorem~\ref{thm:shinglecontinuation}.
With scalar observation errors at most $\sigma$ and mark errors
at most $\sigma_y$, the local Laplace mean satisfies
\begin{equation}
 \|\widehat{\mathbf y}-F_H(q^*)\|_\infty
 \le \frac{L}{m}\,[\eta(q)\log(M/Z)+2S\sigma]+\sigma_y.
 \label{eq:mainpointcertificate}
\end{equation}

\paragraph{Direct reading and rollout.}
Both bounds start with a match in shingle space. IMC pays the
one-step radius $R_h$ at a generated query and propagates previous
errors through $\sum_i\lambda_i e_{h-i}$ in \eqref{eq:imcrollout}.
The direct reading matches the original query and pays the
continuation constant for the requested lead. This comparison
is between the bounds; the winner depends on evidence,
observation errors and the dynamics. The affine theorem supplies
a lead-uniform constant. Even then the direct reading needs
enough eligible mass to control the partition ratio. Masking
several entries at once also shortens the known part of the
shingle and can cross the finite-alphabet information threshold.

At issuance the forest supplies the partition ratio and box
deficit. The error certificate further requires bounds on
continuation sensitivity, noise and off-branch mass. With fixed
weights and independent centered response errors of variance
$\sigma^2$, the variance of a mean is $\sigma^2/n_{\rm eff}$.
Appendix~\ref{sec:accuracyenergycast} gives the conditions for this
calculation when responses overlap or scores affect selection.

\subsection{Box Affinity and Cached Forecasts}
\label{sec:neighborenergy}

\label{sec:energycastconstruction}
\label{def:passiveaffinity}
For a realized query placement at $u$, set
$A_u=R(\bbox(B_u\cup\{q\}))$. Let
$\rho_u=\min\{A_u,R(B_{p(u)})\}$ for a nonroot placement, where
$p(u)$ is its parent, and $\rho_u=A_u$ at the root. For bandwidth $\eta>0$, the box row
takes the range at which record $i$ parts from the query:
\begin{equation}
 D_{Ti}(q)=
 \begin{cases}
 \rho_u,&i\text{ is below }u,\\
 R(B_{w_i}),&i\text{ parts at a strict ancestor }w_i,
 \end{cases}
 \qquad k_T^{\rm pass}(q,i)=e^{-D_{Ti}(q)/\eta}.
 \label{eq:energycastrow}
\end{equation}
The uncapped row uses $A_u$ below $u$ and
$\max\{A_u,R(B_{w_i})\}$ elsewhere. Virtual insertion averages rows
over placements, and ordinary routing can take its reached leaf
as $u$. A coincident placement at a singleton leaf has height zero.
If a deterministic rule assigns height zero to a noncoincident
query there, the cap deficit must use that assigned height.
This is the passive range construction of
\citet{companion2026anisotropic}. For two retained records, the
corresponding range is that of their lowest common ancestor.
Appendix~\ref{sec:treekernels} distinguishes the kernel on retained
records from the query row specified here.

\begin{definition}[Quadratic and absolute agreement]
\label{def:agreement}
For $Z>0$ the evidence defines two energies on a proposed block:
\begin{equation}
 \mathcal E_p(\mathbf z;q)=\frac1p\sum_i c_i(q)
                     \|\mathbf z-\mathbf y_i\|_p^p,\qquad p=1,2.
 \label{eq:neighborstarenergy}
\end{equation}
The quadratic minimum is the pooled mean; the absolute minimum is
a coordinatewise weighted median. The box-affinity mean is GM
(called GML2 and paired with an absolute-loss reading, GML1, in
Appendix~\ref{app:correctorcalculations}). The query star has edges
of conductance $c_i(q)$ to the clamped responses.
\end{definition}

Assume $Z>0$. For a scalar lead $h$ let $y_i=y_{i,h}$.
Write the tree moments as
\begin{equation}
 a_T=\sum_{i\in P^T}k_T^{\rm pass}(q,i)e^{-U_i},\quad
 b_T=\sum_{i\in P^T}k_T^{\rm pass}(q,i)e^{-U_i}y_i,\quad
 v_T=\sum_{i\in P^T}k_T^{\rm pass}(q,i)e^{-U_i}y_i^2.
 \label{eq:energycastmoments}
\end{equation}
\begin{proposition}[Pooled Gibbs mean and its energy response]
\label{prop:energycast}
The quadratic mean and its energy satisfy
\begin{align}
 \mu(q)&=\frac{\sum_T\alpha_T b_T}{Z}
        =\sum_{T:a_T>0}\frac{\alpha_Ta_T}{Z}\mu_T,\qquad
        \mu_T=b_T/a_T, \label{eq:energycastpool}\\
 \mathcal E_2(z;q)-\mathcal E_2(\mu(q);q)&=\frac Z2(z-\mu(q))^2.
 \label{eq:energycastaudit}
\end{align}
Thus pooling cancels the per-tree normalizers. For a positive
temperature $\vartheta$, normalizing the density proportional to
$\exp(-\mathcal E_2(z;q)/\vartheta)$ gives the scalar Gibbs field
$\mathcal N(\mu(q),\vartheta/Z)$. Here $\vartheta/Z$ describes
the energy curvature at the chosen temperature. The sampling
variance of the weighted mean requires a model for the marks,
as in Section~\ref{sec:accuracyenergycast}.
\end{proposition}
\begin{proof}
Expand the squared disagreements and complete the square.
\end{proof}

The same weights apply across the block. The mean lies in the convex
hull of the responses. Asymmetric absolute loss similarly gives
weighted quantiles \citep{koenker1978regression,gneiting2007strictly}.
Exact quantiles require order information. The quadratic reading
also has an exact sparse realization with internal tree vertices
\citep{companion2026anisotropic}.

\paragraph{Cached block computation.}
\label{sec:sharedqueries}
Each subtree caches count, vector sum and coordinatewise squared sum
of eligible continuations; a second copy includes their score weights.
The query walk multiplies each summary by its shared affinity
and pools the moments. The block mean and spread then require
no scan of individual marks. The updates look up marks by
sequence index as eligibility, eviction and expiration change.

\begin{proposition}[Cost of cached continuation moments]
\label{prop:cachedcost}
For vector observations of dimension $d$, one summary has
$\ell=1+2Hd$ entries. Merging two child summaries takes $O(\ell)$
operations when each child is read once. If an update changes $K$
node summaries, maintaining these moments costs $O(K\ell)$ in
addition to geometric insertion, deletion, and record bookkeeping.
A cached query that visits $V$ summary groups costs $O(V\ell)$.
The forest uses $O(Tn\ell)$ summary storage for $T$ trees with
at most $n$ leaves per tree, plus the contexts and response buffer.
These costs depend on the number of changed nodes and visited groups;
no logarithmic-depth bound is assumed.
\end{proposition}
\begin{proof}
A summary contains one count and two vectors of $Hd$ entries.
Reading each child summary once and adding corresponding entries
costs $O(\ell)$ per changed node. Summing over the $K$ changed
summaries or the $V$ queried groups gives the stated bounds.
Each tree with $n$ leaves has $O(n)$ nodes.
\end{proof}

The all-copy point readings have a different query cost. With $N$
retained copies, computing affinities and averaging blocks costs
$O(N(Sd+Hd))$. Sorting separately for the median at each lead and
coordinate gives the upper bound $O(NSd+HdN\log N)$. Thus cached
GM and the local point readings have separate computational accounts.
Theorem~\ref{thm:sharedqueries} gives the additional saving when many
queries share a routed path.

\subsection{Finite-Sample Forecast Risk}
\label{sec:nonlinearpassive}

The three-state example gives a finite-sample separation from affine
prediction with the sampling and duplicate handling made explicit.

\begin{theorem}[Finite passive-RCF advantage over linear prediction]
\label{thm:nonlinearpassive}
For the process in \eqref{eq:quadraticchain}, retain the $n$ pairs
$(X_{3j},X_{3j+1})$, $0\le j<n$. Build context-only random cut trees
until distinct states occupy distinct leaves. Retain historical
duplicates and use ordinary passive routing, zero score energies,
a fixed bandwidth $\eta>0$, and a convex average of the passive
box rows with tree weights chosen from the contexts and independent
construction randomness. The pooled forecast
of $X_{3n+1}$ at $X_{3n}$ has squared-error risk
\begin{equation}
 R(\widehat m_\eta)\le\frac23-\frac{2\theta^2}{9}
                +25\theta^2e^{-2/\eta}+\frac4n+12e^{-n/24}.
 \label{eq:nonlinearpassiverisk}
\end{equation}
Thus $\eta\le1/4$ and $n\ge144/\theta^2$ give risk at most
$2/3-\theta^2/9$, below the best fixed-coefficient affine risk $2/3$.
\end{theorem}
The proof is in Appendix~\ref{app:finiteenergycast}. Whole-leaf
holdout destroys this advantage at state zero by removing its
historical responses. Record-level holdout preserves older eligible
duplicates. Proposition~\ref{prop:leaf-ar} gives a complementary bound
on approximation and estimation errors when leaf regression targets
an affine forecast.

\subsection{Extension to Continuation Flow}
\label{sec:continuationflow}

The prefix rule uses the observations available for each lead from
the original query. Continuation flow can go further by matching the
historical endpoint of a recorded fragment to a different donor.

At issuance time $t$, a vertex $(p,h)$ contains a shingle and a
remaining lead. From it, match a retained shingle $q$ ending at
time $u$ and follow a recorded fragment of length
$1\le\ell\le\min(h,t-u)$ to its endpoint $q'$. This gives an edge
to $(q',h-\ell)$ with cost $d_e=\|p-q\|_1$. All fragments are in
the issuance snapshot. Each edge decreases $h$, so the graph is
acyclic. At $h=0$ the terminal readout is the last value of the
shingle.

Assign outgoing edges masses $a_e\ge0$ summing to at most one.
Alternative lengths and repeated copies of a donor share its
mass. A terminal path $P$ has matching cost $D(P)=\sum_{e\in P}d_e$,
reference mass $a(P)=\prod_{e\in P}a_e$, and Gibbs mass
$a(P)e^{-D(P)/\eta}$. A forward pass adds incoming masses and
multiplies by the corresponding edge factors. The forecast is
a weighted median of the recorded terminal values. An IMC
suffix can serve as a fallback or be evaluated as a separate
forecast from an intermediate shingle.

\begin{theorem}[Lead-uniform error from Laplace path mass]
\label{thm:continuationflow}
Under the bounded affine recurrence of
Theorem~\ref{thm:shinglecontinuation}, suppose the total
unnormalized mass $Z=\sum_P a(P)e^{-D(P)/\eta}$ of recorded
terminals is positive. Then the Laplace-weighted median
$\widehat y_H$ satisfies
\begin{equation}
 |\widehat y_H-x_{t+H}|
 \leq \frac{L}{m}\,\eta\log\frac{2}{Z}
 \leq \frac{L}{m}\left(B+\eta\log\frac{2}{\alpha}\right),
 \label{eq:continuationflow}
\end{equation}
where the second inequality holds if paths of total reference
mass at least $\alpha>0$ have $D(P)\leq B$.
More generally, a majority of terminal Gibbs mass on paths
with $D(P)\leq C$ certifies error at most $(L/m)C$.
\end{theorem}
\begin{proof}
\label{prop:stitchedlead}
Let $F_h(p)$ be the clean value $h$ steps after $p$. With $h$ steps
left, matching $p$ to $q$ changes the target by at most
$(L/m)\|p-q\|_1$. Following $\ell$ recorded steps to $q'$ leaves the
target unchanged since $F_h(q)=F_{h-\ell}(q')$. Summing over matches
bounds the clean terminal error by $(L/m)D(P)$.

Reference mass is conserved or lost at each vertex, so
$\sum_P a(P)\leq1$. For $C=\eta\log(2/Z)$, paths of cost
greater than $C$ have unnormalized mass strictly less than
$\exp(-C/\eta)=Z/2$ if there are any with positive mass.
The matching bound therefore places more
than half of the predictive mass within $(L/m)C$ of the target.
The second inequality follows from
$Z\geq\alpha\exp(-B/\eta)$.
\end{proof}

The bound is uniform while $B$ remains bounded and $\alpha$ stays
away from zero at fixed $\eta$. The forward pass computes $Z$
without enumerating paths. A longer fragment can advance the lead
without increasing the number of matches. For lead-dependent
continuation constants, the same proof charges $L_h d_e$ at the
remaining lead on each edge. For bounded observation errors
$\sigma$, adding $2S\sigma$ to each observed matching cost upper
bounds its clean cost; add $\sigma$ for the terminal readout.
If an intermediate path ends with IMC, add its remaining-lead
error to the path's matching bound.

\paragraph{Mass under a fixed memory budget.}
A $q$-dimensional affine shingle cloud in an $\ell_1$ ball of
radius $R$ admits a cover by at most $(1+4R/\rho)^q$ sets of
diameter $\rho$. Nearby histories in this cover can be advanced
to yield recent donors (Appendix~\ref{lem:recentreturns}).

\begin{theorem}[Terminal mass from unfinished records]
\label{thm:recentmass}
Assume the bounded affine recurrence of
Theorem~\ref{thm:shinglecontinuation}. Cover the $H$ most recent clean
shingles, including the query, by $K$ sets of $\ell_1$-diameter at
most $\rho$. Fix $1\le a<H$, and set
$g=\max\{0,\lceil H/K\rceil-a\}$,
$d=(1+SL/m)\rho$, and $m=\lfloor S/r\rfloor$.
Retain a uniform sample of
$1\le M\le H-1$ distinct origins from the preceding $H-1$ origins,
independently of the observation errors. Give each donor mass $1/M$.
At remaining lead $h$, follow a selected donor of age $\tau$ for
$\min(h,\tau)$ steps. Use the same sample throughout the forecast.
Let $G$ count retained donors of age in $[a,H-1]$ whose clean
shingles are within $d$ of the query, and put $J=\lceil H/a\rceil$. Then
\[
 \Pr(G=0)\le (1-g/(H-1))^M.
\]
Suppose the scalar observation errors are independent
$\operatorname{Laplace}(0,b)$. For $0<\delta<1$ set
$u=2b[S\log 2+\log((M+1)/\delta)]$.
Conditionally on the sample, with probability at least $1-\delta$
the total unnormalized terminal mass of paths using only those $G$
donors, with affinities computed from the observed shingles, satisfies
\[
 Z_{\rm good}\ \ge \left[\frac{G}{M}\exp\!\left(-\frac{d+2u}{\eta}\right)\right]^J .
\]
For each such path the clean terminal value differs from the clean
target by at most $(L/m)Jd$.
\end{theorem}
The proof is in Appendix~\ref{app:recentmass}. If $H\ge2K$,
$a=\lfloor H/(2K)\rfloor$ gives a miss probability at most
$e^{-M/(2K)}$ and $J\le4K$. The theorem bounds the mass of good
paths in a uniform sample. Forecast accuracy additionally
depends on how much mass reaches other terminals; a tree search
that omits some donors also needs a coverage bound.

\begin{example}[Exact stitching with a missing mature match]
\label{ex:continuationflow}
Let $x_s=\cos(\pi s/2)+2\sin(\pi s/2)$, with values
$1,2,-1,-2$ repeated. Use shingles of length two, origin $t=8$,
and lead $H=5$. Suppose the retained origins are $4$ and $2$.
The query $( -2,1)$ matches origin $4$ exactly, but that record
has only four successors. Follow its first two steps to origin
$6$, where the shingle is $(2,-1)$. Switch at zero cost to the
same shingle at origin $2$, then read its third successor,
$x_5=2$. This equals the target $x_{13}=2$. The only mature
direct donor is origin $2$, whose fifth successor is $x_7=-2$.
A zero-cost path exists because two recorded fragments cover the
lead together. A rule permitting only longest fragments would
follow the first match back to the current phase and miss this
particular two-donor path.
\end{example}

This construction uses the local matches of analog forecasting,
whose amplification under chaotic dynamics is studied by
\citet{platzer2021analog}. Graph-based trajectory stitching also
appears in offline reinforcement learning
\citep{baek2025stitching}, and graph variation and flow give
conditions for accurate semisupervised regression
\citep{jung2019network}. Here the graph propagates mass through
recorded response fragments of different lengths under a forecast
clock, and the explicit cost of each match certifies terminal
prediction error.

Section~\ref{sec:readings} evaluates readings with mature responses.
The prefix rule and the path distribution specify two distinct
ways to act on partial evidence.

\section{Forecast Correction}
\label{sec:larger}
\label{sec:forecastuncertainty}

An extrapolator proposes a forecast. Its correction depends on
which continuations support the proposal and how reliable they
have been at the requested lead. The same interface can take IMC
or a separately issued autoregressive or seasonal forecast as
the anchor. Each lead's feedback becomes available on its own
schedule.

\begin{definition}[Extrapolator--Corrector interface]
\label{def:extrapolatorcorrector}
At time $t$, let $\mathbf a$ be the proposed block and $q$ the
observed or repaired query. A variational corrector assigns a
departure cost $\mathcal A(\mathbf z,\mathbf a)$ and an evidence cost
$\mathcal E(\mathbf z;q)$ to each candidate $\mathbf z$, and solves
\begin{equation}
 \min_{\mathbf z}\{\mathcal A(\mathbf z,\mathbf a)+\mathcal E(\mathbf z;q)\}.
 \label{eq:genericcorrector}
\end{equation}
Both costs use the issuance-time snapshot and aligned values in
common units. The forecasting interface stores the issued forecasts
and uses their errors only after the corresponding targets arrive.
\end{definition}

\subsection{Combining Forecasts Using Matured Errors}
\label{sec:combining}
\label{sec:agreementcorrector}

The evaluated Corrector uses a convex blend of the anchor $a$
and the evidence forecast $\mu_P$ separately at each lead and
coordinate. It learns $w$ from the matured errors of the two
component forecasts and combines them after inverse transformation.
Equivalently, for $\lambda,\kappa_P\ge0$ with positive sum, the
quadratic cost $\lambda(z-a)^2/2+\kappa_P(z-\mu_P)^2/2$ has minimizer
\begin{equation}
 z_c=wa+(1-w)\mu_P,\qquad w=\frac{\lambda}{\lambda+\kappa_P}.
 \label{eq:energycorrector}
\end{equation}
The energy ratio represents the learned weight. The partition
mass $Z$ measures support, while matured forecast errors
determine how much weight to put on each component.

\label{sec:correctorlearning}
\begin{definition}[Matured component errors]
\label{def:maturederrors}
At a given lead and coordinate, let $e_A=a-Y$, $e_P=\mu_P-Y$
for the actual target $Y$. Define the raw second moments
$M_{AA}=\E e_A^2$, $M_{PP}=\E e_P^2$, $M_{AP}=\E(e_Ae_P)$.
Their streaming estimates use the component forecasts stored at
issuance and only their subsequently matured errors. Lead $h$
matures at $t+h$; the complete block matures at $t+H$.
\end{definition}

\begin{proposition}[Improvement by optimally weighted agreement]
\label{prop:optimalcorrector}
For finite second moments and a positive denominator, the
minimum squared-risk weight on the anchor among convex
combinations is
\begin{equation}
 w^*=\operatorname{clip}_{[0,1]}
       \frac{M_{PP}-M_{AP}}{M_{AA}+M_{PP}-2M_{AP}},
 \qquad
 \frac{\lambda}{\kappa_P}=\frac{w^*}{1-w^*}
       \quad(0\le w^*<1,\ \kappa_P>0).
 \label{eq:correctorweight}
\end{equation}
If the denominator vanishes, the two component forecasts agree.
The risk at an optimal weight is at most $\min(M_{AA},M_{PP})$, with
strict improvement over both when $M_{AP}<\min(M_{AA},M_{PP})$.
\end{proposition}
\begin{proof}
Expand $\E(we_A+(1-w)e_P)^2$ and minimize its convex quadratic on
$[0,1]$. The endpoints give the component risks; the strict
inequalities give an interior minimum. If the denominator is
zero, the forecasts agree almost surely and every weight suffices.
\end{proof}

This is the population forecast-combination calculation of
\citet{bates1969combination}. The raw moments include bias.
In the implementation, the moments are discounted separately
by lead and coordinate. The anchor is returned until enough
feedback has arrived. Flagged targets may be skipped when
estimating weights; the evaluation scores every issued forecast.
Estimating the moments from a changing stream can give a
weight whose realized error exceeds that of a component.

\paragraph{Lead-specific correction in the experiments.}
On the recurring-spike Lorenz~'63 stream with scalar input, spacing
$0.01$, and elapsed lead $0.20$, the mean weight on IMC rises from
about $5\%$ on the original observations to $69\%$. The combination
has RMSE $1.948$, compared with $3.513$ for local Laplace and
$2.121$ for IMC alone (Table~\ref{tab:jointlorenz}). The weights
use forecast errors whose targets have arrived. Section~\ref{sec:marks}
holds histories and queries fixed and corrupts the stored responses.
The implementation can also use a separately issued forecast as its
anchor and update the blend as targets mature.

\paragraph{Support.}
\label{sec:pairedresponses}
\label{sec:supportgate}
Zero support keeps the anchor. The partition masses $Z_0,Z_U$,
effective count, spread and box deficit can also inform a gate.
A nearby passage box can still carry few mature continuations.
Energy-based forecast acceptance is also studied by
\citet{brusokas2025timeenergy}.

\subsection{Bounded-Force Correction}
\label{sec:gmddefinitions}

At a forecast origin, hold the evidence, weights, and scales fixed.
For a scalar lead initialize $z^0=a$ and repeat
\begin{equation}
 z_p^{k+1}=\operatorname*{arg\,min}_z
 \left\{\frac{(z-z_p^k)^2}{2\Delta\tau}
              +\frac1p\sum_i c_i|z-y_i|^p\right\},\quad p=1,2.
 \label{eq:starproximal}
\end{equation}
The absolute step has bounded movement and tends to a weighted median.
The quadratic step tends to the weighted mean. The total budget is
$\tau=K\Delta\tau$; it is an inference parameter at the forecast
origin. Proposition~\ref{prop:gmdsteps} shows that each step is well
defined and decreases the energy, and that the iterates converge to
these limits.

With unit scales, GMD2 gives
\begin{equation}
 \mathbf z_2^K=r^K\mathbf a+(1-r^K)\boldsymbol\mu_P,\qquad
 r=(1+\Delta\tau Z)^{-1}.
 \label{eq:gmd2star}
\end{equation}
For a deterministic diffusion clock on the star, replace $r^K$ by
$e^{-Z\tau}$ (Appendix~\ref{app:gmdsteps}).
At each absolute step, the aggregate subgradient has magnitude
at most $Z$. Thus
\begin{equation}
 |z_1^{k+1}-z_1^k|\le\Delta\tau Z .
 \label{eq:absoluteinferencecorrection}
\end{equation}
A constrained quadratic correction instead projects its minimizer onto
a declared interval around the anchor.

\begin{theorem}[Residual impact of recurrent mark contamination]
\label{thm:spikecorrection}
At one lead, condition on the clean history, clean marks, anchor
and fixed inference design. Write the clean future as
$X=m+\epsilon$, with conditional mean $m$ and new disturbance
$\epsilon$ of conditional mean zero and variance $v$.
Start at the anchor $a$ and take $K\geq1$ steps
\eqref{eq:starproximal} of size $\Delta\tau$ with unit lead scales.
For each distinct response timestamp $i$, add $A B_i\xi_i$, where
$B_i$ are independent Bernoulli$(\pi)$ variables and $\xi_i$ are
independent symmetric signs, all independent of one another and
of the clean design and future disturbance. Every copy of a
timestamp receives the same perturbation. Put $\tau=K\Delta\tau$ and
$C=|a-m|+\tau Z$. Then the conditional clean-target risks obey
\begin{align}
 R_1(A)&\leq v+C^2,\label{eq:spikel1bound}\\
 R_2(A)&=v+(\bar z_2-m)^2+
                 \pi A^2\sum_i\beta_i^2.
 \label{eq:spikel2risk}
\end{align}
Here $\bar z_2$ is the clean GMD2 answer, $\beta_i=(1-r^K)w_i$, and
$w_i$ is the total normalized weight $c/Z$ of the copies of timestamp
$i$; the $\beta_i$ sum to $g=1-r^K$. In particular, $\pi A^2\sum_i\beta_i^2>C^2$ suffices for
$R_1(A)<R_2(A)$. For positive spikes instead, the exact second line is
\begin{equation}
 R_2^+(A)=v+(\bar z_2-m+\pi A g)^2
               +\pi(1-\pi)A^2\sum_i\beta_i^2.
 \label{eq:positivespikerisk}
\end{equation}
Thus for either sign policy and any fixed $\pi>0$, GMD1 has smaller
clean-target risk for all sufficiently large $A$.
\end{theorem}
The proof is in Appendix~\ref{app:spikerisk}.

The force bound applies to the response values at fixed geometry.
Spikes in the query or anchor can still change the forecast, and
the exact risk identities require weights independent of the
injections. Score downweighting can only reduce $Z$. Explicit clipping
also bounds a quadratic correction's movement.

When clean marks and the anchor agree on a star with $n$ equally
weighted timestamps, the $\ell_2$ contamination risk has order
$\pi$ at small spike rate. The $\ell_1$ correction needs more than
half the marks to be spiked and has order
$\pi^{\lfloor n/2\rfloor+1}$ at fixed amplitude and budget
(Example~\ref{ex:arspikerate}). If the marks are right and the
anchor is wrong by $A$, the situation reverses: the absolute
step leaves residual $(A-K\Delta\tau Z)_+$, while the quadratic
step leaves $r^KA$. The same movement bound that protects a
good anchor slows correction of a bad one.

\paragraph{Contaminated continuations.}
\label{sec:marks}
Table~\ref{tab:marks} holds histories and queries fixed on a periodic
stream and adds positive spikes of size $40$ to the stored responses at
rates $1/200$, $1/50$, and $1/20$. Every copy of a response timestamp
receives the same perturbation; the classical forecasts and IMC are
those of the clean run. The unbudgeted GMD1 and GMD2 rows are the
weighted median and mean on the local Laplace star. Budgeted rows start
at IMC and use eight implicit steps with $\Delta\tau=1/Z$, so each
absolute step moves at most one unit and each quadratic step halves the
remaining distance to the mean.

\begin{table}[tbp]
\centering
\scriptsize
\begin{tabular}{@{}lrrrrr@{}}
\toprule
 & & \multicolumn{3}{c}{spikes in the marks} & with a budget\\
\cmidrule(lr){3-5}\cmidrule(l){6-6}
reading & clean & $1/200$ & $1/50$ & $1/20$ & $1/50$\\
\midrule
IMC, repaired query & 1.064\sd{.014} & 1.064\sd{.014} & 1.064\sd{.014} & 1.064\sd{.014} & --\\
GM & \textbf{1.045\sd{.013}}& 1.089\sd{.013} & 1.347\sd{.012} & 2.188\sd{.030} & --\\
Corrector (IMC + GM) & \textbf{1.042\sd{.013}}& \textbf{1.052\sd{.014}}& 1.060\sd{.014} & 1.063\sd{.015} & --\\
Laplace, local (the limit of GMD2) & \textbf{1.029\sd{.012}}& 1.088\sd{.015} & 1.391\sd{.017} & 2.264\sd{.037} & --\\
GMD2 & \textbf{1.029\sd{.012}}& 1.088\sd{.015} & 1.391\sd{.017} & 2.264\sd{.037} & 1.388\sd{.017}\\
GMD1 & \textbf{1.032\sd{.012}}& \textbf{1.032\sd{.012}}& \textbf{1.032\sd{.012}}& \textbf{1.035\sd{.012}}& \textbf{1.032\sd{.012}}\\
IMC + Laplace, local & \textbf{1.030\sd{.012}}& \textbf{1.049\sd{.014}}& 1.059\sd{.014} & 1.062\sd{.015} & --\\
IMC + GMD1 & \textbf{1.032\sd{.012}}& \textbf{1.032\sd{.012}}& \textbf{1.032\sd{.012}}& \textbf{1.033\sd{.013}}& --\\
\bottomrule
\end{tabular}
\caption{Spikes in the stored continuations alone, on the periodic
stream: RMSE over horizons $1$ to $24$ against the clean future, mean and
standard deviation over 10 seeds. ``IMC + Laplace, local'' and ``IMC +
GMD1'': IMC on the repaired query corrected by that reading.}
\label{tab:marks}
\end{table}

\subsection{Calibration from Issued Errors}
\label{sec:maincalibration}
Store the forecast and its descriptors at issuance, and update
its residual at $t+h$ for lead $h$. A block loss requires waiting
until $t+H$. Shared response timestamps can make a mean noisy
even when its trees agree; Appendix~\ref{sec:forecastcalibration}
gives the corresponding overlap calculation. Intervals can use
matured residuals, with their descriptors and scale fixed at
issuance. Coverage requires the assumptions of the chosen
calibration method \citep{gibbs2021adaptive,xu2023sequential}.

\section{Evaluation}
\label{sec:readings}

We evaluate the readings defined in Table~\ref{tab:algorithmreadings}
as observations arrive. Local Laplace and local Gaussian average
stored responses with different context affinities. GMD1 changes
response aggregation to a weighted median. The Corrector blends an
issued anchor with a reading using only matured forecast errors.
The comparisons cover short and longer leads, changes in the
forecast caused by spikes, and accuracy under persistent observation
noise. The same replay protocol covers NYC taxi demand, a sine with
innovations, fixed-period and calendar-month seasonality, and the
Lorenz systems.

\subsection{Protocol and targets}
\label{sec:jointreadings}

At an origin $t$, each method has seen the observations through $t$.
A response at lead $h$ becomes available at $t+h$. The Corrector uses
observed responses only after they arrive. We score each prediction
against the original target before adding any measurement error.
The original seasonal streams retain their own innovations. Every
method uses the same scored origins within a run. All entries in the
main tables are means of ten run-level RMSEs. For vector targets,
squared error is averaged over the scored coordinates before taking
the square root.

Each run includes the original observations and four perturbations.
Isolated spikes alternate sign and have magnitude five warm-up
standard deviations. Recurring spikes are positive, have magnitude
ten warm-up standard deviations, and occur once in each block of
200 base steps per measured coordinate. Independent Laplace and
Gaussian errors both have variance $5\%$ of the warm-up variance
of each coordinate. This holds the additive noise variance fixed
when comparing the two distributions. The forest uses 50 trees
with up to 256 records per tree and untransformed inputs. The
supplementary file \texttt{additional.pdf} gives the full table at
every scored lead, and the accompanying CSV gives the seed dispersion
at each tabulated lead.

For the half-hourly taxi counts we score 8,271 origins after 2,001
observations. The sine, period-24, and calendar-month series each
start with 1,501 observations and contribute 4,493, 4,475, and 4,468
origins, respectively. The calendar-month signal cycles through
months of 28 to 31 days. The sine baseline receives its 60-step
period. For taxi the classical seasonal baselines receive the
48-step daily period, and the Prophet form also uses the weekly
cycle. The targets at lead 1 and lead 48 therefore measure two
different decisions on the same taxi stream.

\subsection{Taxi demand and seasonal streams}
\label{sec:jointtaxi}

{\scriptsize
\setlength{\tabcolsep}{3.3pt}
\begin{longtable}{@{}lrrrrrr@{}}
\caption{Mean RMSE on four scalar streams. Taxi values are counts.
Bold entries have mean $\mu_i$ within $2s_b$ of the
lowest mean $\mu_b$ in the same stream and column, where $s$ is the
standard deviation of run-level RMSE over ten seeds. This descriptive
rule uses standard deviations across seeds. Spike columns score all
origins. Figure~\ref{fig:jointinfluence} measures forecast changes after
a spike. The diagnostic quadratic extrapolator is included in the CSV.}
\label{tab:jointscalar}\\
\toprule
& \multicolumn{2}{c}{Original} & \multicolumn{4}{c}{Perturbed at lead $H$}\\
\cmidrule(lr){2-3}\cmidrule(l){4-7}
Forecaster & $h=1$ & $h=H$ & Isolated & Recurring & Laplace & Gaussian\\
\midrule
\endfirsthead
\multicolumn{7}{@{}l}{Table~\thetable\ continued}\\
\toprule
& \multicolumn{2}{c}{Original} & \multicolumn{4}{c}{Perturbed at lead $H$}\\
\cmidrule(lr){2-3}\cmidrule(l){4-7}
Forecaster & $h=1$ & $h=H$ & Isolated & Recurring & Laplace & Gaussian\\
\midrule
\endhead
\bottomrule
\endfoot
\multicolumn{7}{@{}l}{\emph{NYC taxi, $H=48$}}\\*
Persistence & 1,685 & 4,470 & 4,772 & 6,456 & 4,713 & 4,711\\
AR & 1,058 & 4,461 & 4,689 & 4,868 & 4,627 & 4,625\\
Seasonal naive & 4,445 & 4,470 & 4,772 & 6,456 & 4,713 & 4,711\\
Holt--Winters & 1,727 & 4,760 & 4,941 & 5,548 & 4,954 & 4,953\\
Airline SARIMA & \textbf{1,027} & 5,309 & 5,492 & 6,291 & 5,277 & 5,278\\
Prophet form & 3,914 & 4,213 & 4,291 & 4,283 & 4,214 & 4,203\\
Streaming Inference KAF & 1,578 & 4,007 & 5,656 & 7,624 & 4,037 & 4,013\\
Sketch-Recompute KAF & 1,185 & 3,017 & 3,971 & 5,791 & 3,436 & 3,413\\
Naive-Recompute KAF & 3,579 & 8,057 & 8,823 & 14,162 & 7,515 & 7,509\\
RCFCaster & 1,924 & 4,352 & 4,348 & 4,392 & 4,445 & 4,443\\
IMC & 1,897 & 4,372 & 4,355 & 4,394 & 4,468 & 4,465\\
GM & 2,296 & 3,211 & 3,410 & 3,851 & 3,565 & 3,564\\
IMC + GM & 1,896 & 3,215 & 3,420 & 3,919 & 3,570 & 3,567\\
Local Laplace & 1,735 & \textbf{2,462} & \textbf{2,667} & \textbf{3,443} & \textbf{2,780} & \textbf{2,773}\\
Local Gaussian & 1,850 & 2,676 & 2,811 & \textbf{3,284} & 3,167 & 3,151\\
GMD1 & 1,797 & 2,583 & 2,788 & \textbf{3,478} & \textbf{2,788} & \textbf{2,770}\\
IMC + local Laplace & 1,581 & \textbf{2,473} & \textbf{2,690} & \textbf{3,337} & \textbf{2,786} & \textbf{2,777}\\
\addlinespace[4pt]
\multicolumn{7}{@{}l}{\emph{Sine, $H=6$}}\\*
Persistence & 1.595 & 4.588 & 4.888 & 6.806 & 4.861 & 4.851\\
AR & 1.114 & 1.195 & 1.615 & 3.305 & 1.587 & 1.580\\
Seasonal naive & 1.411 & 1.411 & 2.195 & 5.217 & 2.133 & 2.124\\
Holt--Winters & 1.085 & 1.085 & 1.190 & 2.200 & 1.280 & 1.281\\
Airline SARIMA & 1.103 & 1.102 & 1.243 & 2.273 & 1.329 & 1.333\\
Prophet form & \textbf{1.008} & \textbf{1.008} & \textbf{1.043} & 1.242 & \textbf{1.036} & \textbf{1.035}\\
Streaming Inference KAF & 1.099 & 1.115 & 2.394 & 5.384 & 1.454 & 1.437\\
Sketch-Recompute KAF & 1.070 & 1.085 & 1.934 & 2.286 & 1.337 & 1.326\\
Naive-Recompute KAF & 1.655 & 1.681 & 3.760 & 7.722 & 2.861 & 2.738\\
RCFCaster & 1.089 & 1.133 & 1.137 & 1.164 & 1.429 & 1.457\\
IMC & 1.086 & 1.129 & 1.131 & 1.133 & 1.426 & 1.454\\
GM & 1.077 & 1.100 & 1.151 & 1.574 & 1.284 & 1.296\\
IMC + GM & 1.069 & 1.089 & 1.109 & 1.154 & 1.280 & 1.290\\
Local Laplace & 1.048 & 1.060 & 1.075 & 1.330 & 1.197 & 1.217\\
Local Gaussian & 1.048 & 1.058 & 1.073 & 1.335 & 1.201 & 1.205\\
GMD1 & 1.057 & 1.069 & 1.069 & \textbf{1.071} & 1.196 & 1.225\\
IMC + local Laplace & 1.049 & 1.060 & 1.072 & 1.140 & 1.200 & 1.219\\
\addlinespace[4pt]
\multicolumn{7}{@{}l}{\emph{Fixed period, $H=24$}}\\*
Persistence & 1.844 & 1.426 & 1.702 & 3.127 & 1.672 & 1.676\\
AR & 1.154 & 1.128 & 1.254 & 2.124 & 1.211 & 1.210\\
Seasonal naive & 1.426 & 1.426 & 1.702 & 3.127 & 1.672 & 1.676\\
Holt--Winters & 1.101 & 1.109 & 1.192 & 1.681 & 1.182 & 1.180\\
Airline SARIMA & 1.125 & 1.146 & 1.260 & 1.924 & 1.242 & 1.239\\
Prophet form & \textbf{1.030} & \textbf{1.034} & 1.060 & 1.238 & \textbf{1.054} & \textbf{1.051}\\
Streaming Inference KAF & 1.113 & 1.106 & 1.508 & 2.566 & 1.195 & 1.188\\
Sketch-Recompute KAF & 1.071 & 1.067 & 1.309 & 1.768 & 1.123 & 1.122\\
Naive-Recompute KAF & 1.709 & 1.715 & 2.550 & 5.365 & 1.983 & 1.962\\
RCFCaster & 1.082 & 1.065 & 1.066 & 1.075 & 1.120 & 1.129\\
IMC & 1.065 & 1.056 & \textbf{1.057} & 1.060 & 1.109 & 1.118\\
GM & \textbf{1.046} & \textbf{1.045} & \textbf{1.054} & 1.132 & \textbf{1.077} & 1.080\\
IMC + GM & \textbf{1.044} & \textbf{1.041} & \textbf{1.045} & 1.065 & \textbf{1.074} & 1.077\\
Local Laplace & \textbf{1.030} & \textbf{1.030} & \textbf{1.035} & 1.109 & \textbf{1.052} & \textbf{1.056}\\
Local Gaussian & \textbf{1.028} & \textbf{1.028} & \textbf{1.033} & 1.101 & \textbf{1.052} & \textbf{1.053}\\
GMD1 & \textbf{1.032} & \textbf{1.033} & \textbf{1.033} & \textbf{1.036} & \textbf{1.056} & \textbf{1.063}\\
IMC + local Laplace & \textbf{1.030} & \textbf{1.030} & \textbf{1.034} & \textbf{1.056} & \textbf{1.053} & \textbf{1.057}\\
\addlinespace[4pt]
\multicolumn{7}{@{}l}{\emph{Calendar months, $H=31$}}\\*
Persistence & 1.695 & 1.646 & 1.888 & 3.223 & 1.863 & 1.861\\
AR & 1.208 & 1.346 & 1.466 & 2.116 & 1.429 & 1.427\\
Seasonal naive & 1.604 & 1.770 & 2.002 & 3.306 & 1.980 & 1.972\\
Holt--Winters & 1.610 & 1.850 & 1.995 & 2.735 & 1.905 & 1.892\\
Airline SARIMA & 1.442 & 1.751 & 2.024 & 2.839 & 1.910 & 1.906\\
Prophet form & 1.287 & 1.312 & 1.333 & 1.470 & 1.330 & 1.325\\
Streaming Inference KAF & 1.149 & 1.305 & 1.723 & 2.731 & 1.397 & 1.381\\
Sketch-Recompute KAF & 1.105 & 1.255 & 1.501 & 1.962 & 1.317 & 1.308\\
Naive-Recompute KAF & 1.743 & 2.023 & 2.758 & 5.368 & 2.227 & 2.194\\
RCFCaster & 1.118 & 1.260 & 1.260 & 1.262 & 1.309 & 1.300\\
IMC & 1.109 & 1.256 & 1.256 & \textbf{1.256} & 1.307 & 1.296\\
GM & \textbf{1.092} & \textbf{1.237} & \textbf{1.246} & 1.335 & 1.272 & \textbf{1.268}\\
IMC + GM & \textbf{1.089} & \textbf{1.233} & \textbf{1.238} & \textbf{1.255} & \textbf{1.268} & \textbf{1.262}\\
Local Laplace & \textbf{1.073} & \textbf{1.223} & \textbf{1.227} & 1.298 & \textbf{1.246} & \textbf{1.242}\\
Local Gaussian & \textbf{1.071} & \textbf{1.221} & \textbf{1.224} & 1.293 & \textbf{1.243} & \textbf{1.239}\\
GMD1 & \textbf{1.079} & \textbf{1.232} & \textbf{1.233} & \textbf{1.236} & \textbf{1.254} & \textbf{1.249}\\
IMC + local Laplace & \textbf{1.074} & \textbf{1.224} & \textbf{1.228} & \textbf{1.247} & \textbf{1.248} & \textbf{1.243}\\
\end{longtable}
}

On taxi, the clean next observation favors airline SARIMA and AR,
with RMSEs of $1{,}027$ and $1{,}058$. The blend of IMC and local
Laplace gives $1{,}581$. At the day-ahead lead, local Laplace has
RMSE $2{,}462$, compared with $3{,}017$ for Sketch-Recompute KAF
and roughly $4{,}470$ for seasonal naive. With recurring spikes,
local Gaussian leads at $3{,}284$ and IMC with local Laplace gives
$3{,}337$. Under Laplace observation noise the local Laplace reading
gives $2{,}780$, compared with $3{,}436$ for Sketch-Recompute KAF.
Figure~\ref{fig:jointnoise} shows where in the horizon that
difference appears.

The response median and the choice of context kernel have distinct
roles in these comparisons. GMD1 limits
the effect of contaminated responses when their total weight stays
below one half. Its guarantee does not establish correct matching
when spikes corrupt the query and reference contexts as well.

The seasonal streams show why the relevant baseline depends on the
signal. Prophet retains its advantage on the sine under either kind
of additive noise when it is given the period. Under recurring
spikes, GMD1 gives RMSE $1.071$ on the sine, $1.036$ on the fixed
period, and $1.236$ on calendar months. The last two values are close
to their respective clean errors. Table~\ref{tab:jointscalar}
reports the same readings before and after perturbation.

\subsection{Lorenz forecasts at matched elapsed leads}
\label{sec:lorenz}

We use the Lorenz systems studied by \citet{giannakis2023streaming}
under our replay protocol. Lorenz~'63 uses either $x$ alone or all
three state variables. For the two-scale Lorenz~'96 system we
observe and forecast the nine slow coordinates. The values
$F=5,6.9,10$ give the periodic, quasiperiodic, and chaotic regimes.
Observations at spacings $0.01$ and $0.05$ come from the same fine-grid
trajectory. Both runs score 897 origins per seed after 15 time
units of observed history, at elapsed leads $0.05$, $0.10$, and
$0.20$. Their shingles span $0.15$ time units using 16 and 4
observations respectively. The two runs share additive errors at
common observation times and put spikes on the common $0.05$ grid.
The comparison changes the observations available within the same
elapsed history and the number of recursive steps to reach a target.

\begin{table}[tbp]
\centering
\scriptsize
\setlength{\tabcolsep}{3.8pt}
\begin{tabular}{@{}lrrrrrrrr@{}}
\toprule
& & \multicolumn{3}{c}{Original} & \multicolumn{4}{c}{Recurring spikes}\\
\cmidrule(lr){3-5}\cmidrule(l){6-9}
System & Spacing & AR & KAF & Laplace & KAF & IMC & Laplace & Blend\\
\midrule
L63, $x$ & 0.01 & 3.104 & \textbf{0.674} & \textbf{0.895} & 5.015 & \textbf{2.121} & 3.513 & \textbf{1.948}\\
 & 0.05 & 5.987 & \textbf{0.805} & 1.289 & 9.322 & \textbf{2.504} & 7.554 & \textbf{2.811}\\
L63, $xyz$ & 0.01 & 4.910 & \textbf{1.868} & \textbf{1.271} & 8.518 & \textbf{2.050} & 3.978 & \textbf{2.099}\\
 & 0.05 & 7.483 & \textbf{1.882} & \textbf{1.536} & 34.828 & \textbf{3.470} & 9.005 & \textbf{3.796}\\
L96, $F=5$ & 0.01 & 0.137 & \textbf{0.0053} & 0.0221 & 0.876 & \textbf{0.0273} & 0.767 & 0.104\\
 & 0.05 & 0.149 & \textbf{0.0052} & 0.0351 & 6.750 & \textbf{0.126} & 1.857 & 0.386\\
L96, $F=6.9$ & 0.01 & 0.398 & \textbf{0.0932} & 0.252 & 1.323 & \textbf{0.421} & 0.673 & \textbf{0.436}\\
 & 0.05 & 0.457 & \textbf{0.0896} & 0.261 & 9.865 & \textbf{0.570} & 1.911 & \textbf{0.750}\\
L96, $F=10$ & 0.01 & \textbf{1.512} & 2.223 & 1.889 & 2.793 & \textbf{2.208} & \textbf{1.986} & \textbf{1.958}\\
 & 0.05 & \textbf{2.022} & \textbf{2.086} & \textbf{1.824} & 11.404 & \textbf{2.398} & 2.771 & \textbf{2.417}\\
\bottomrule
\end{tabular}
\caption{Mean Lorenz RMSE at elapsed lead $0.20$. KAF is
Sketch-Recompute KAF on the observed inputs, Laplace is the local
point reading, and Blend combines IMC with local Laplace through
the Corrector. On each vector-input lane the table scores all
observed coordinates. Bolding follows Table~\ref{tab:jointscalar},
comparing the displayed methods separately within each condition, system
and spacing.}
\label{tab:jointlorenz}
\end{table}

Three clean scalar delays in Lorenz~'63 can recover the state
locally away from $x=0$ for sufficiently small spacing
(Proposition~\ref{prop:lorenz63}). For two-scale Lorenz~'96,
$(X,\dot X)$ leaves the slow future undetermined, while sufficiently
fine longer slow-delay windows can recover the full state locally
under the generic rank condition
(Propositions~\ref{prop:l96closure} and~\ref{prop:l96recovery}).
These results distinguish loss of observed information from the
conditioning of its recovery.

On the original observations, KAF gives lower long-lead error on
scalar Lorenz~'63 and at $F=5$ and $6.9$. With all three Lorenz~'63
coordinates, local Laplace gives $1.271$ compared with KAF's $1.868$
at spacing $0.01$ and lead $0.20$. At $F=10$ and the same elapsed
lead, AR has the lowest error at spacing $0.01$ and local Laplace
has the lowest at $0.05$. Recurring spikes favor forest readings
over unrepaired Sketch-Recompute KAF across these runs.
Additive noise gives a more varied comparison. At spacing $0.01$
the Laplace-noise errors of KAF and local Laplace are $2.377$ and
$2.585$ for scalar Lorenz~'63, $3.466$ and $2.196$ for all three
coordinates, and $1.844$ and $1.891$ at $F=10$. At $F=5$ the local
Gaussian reading gives $0.063$ under Laplace noise, compared with
$0.130$ for KAF.

\paragraph{Repair at arrival.}
For scalar Lorenz~'63 at spacing $0.01$, giving Sketch-Recompute
KAF the forest-repaired input changes its long-lead RMSE from
$4.534$ to $0.767$ for isolated spikes and from $5.015$ to $1.774$
for recurring spikes. The blend scores $1.948$ under recurring
spikes. The forest replaced an average of 25.6 of 26.2 recurring
spike inputs as they arrived. At spacing $0.05$ it replaced 12.3 of
26.2, and repaired KAF scores $8.738$, compared with $2.811$ for the
blend. This measurement gives both the forecast error and the rate
at which the repair reached corrupted values. The rolling AR fit
can amplify changes in the initial lags and in its fitted
coefficients over successive steps. The repaired-input AR also has
very large errors in some lanes, including on the original scalar
observations at spacing $0.01$.

\subsection{How perturbations reach the forecast}

\begin{figure}[!tbp]
\centering
\includegraphics[width=\linewidth]{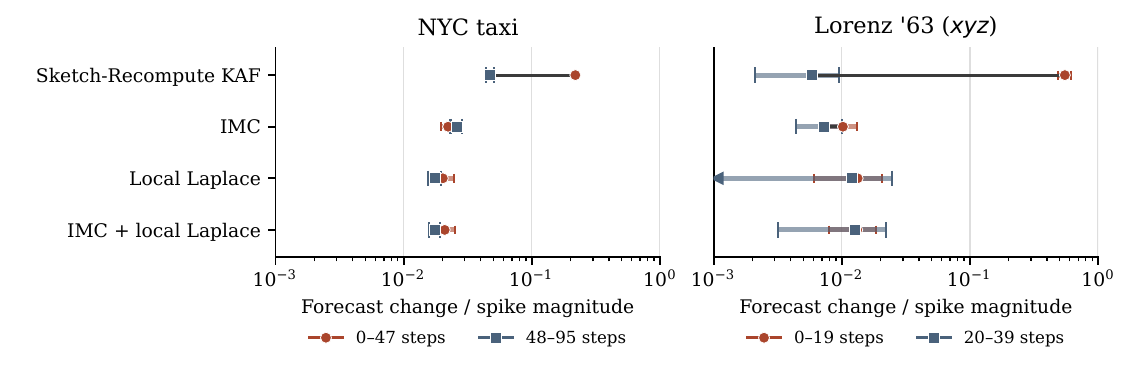}
\caption{Propagation of isolated spikes on taxi and Lorenz~'63 with
$xyz$ input at spacing $0.01$. Each point is the mean run-level RMS
difference between forecasts issued at the same origin in the
original and spiked streams, divided by spike magnitude. The
measure pools the full forecast block. The windows start at the
spike and cover consecutive blocks of 48 observations on taxi
and 20 observation intervals on Lorenz. Lorenz
forecasts are scored at the shared origins every five intervals.
Each horizontal bar shows the mean plus or minus one standard
deviation across ten seeds. The line joins the two window means for
each method. A left arrow marks an interval that reaches zero on
the logarithmic axis.}
\label{fig:jointinfluence}
\end{figure}

\begin{figure}[!tbp]
\centering
\includegraphics[width=\linewidth]{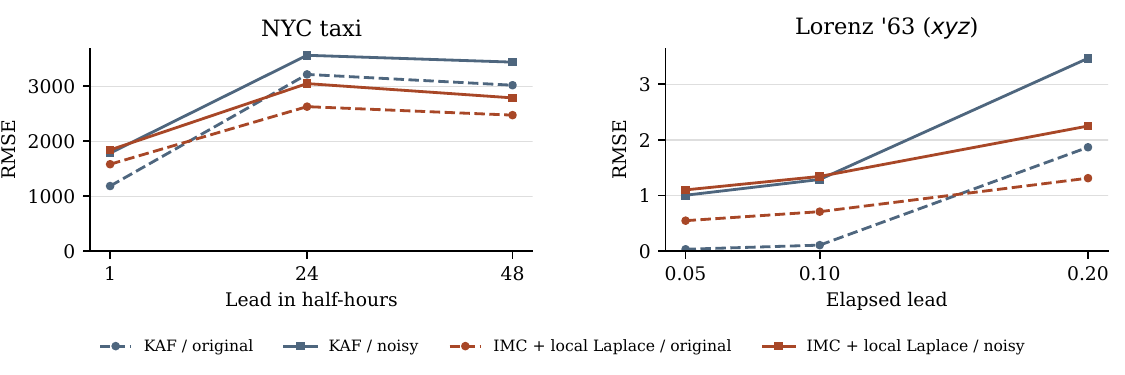}
\caption{Mean forecast RMSE by scored lead on the original observations
and under additive Laplace noise. Lorenz~'63 uses all three observed
coordinates at spacing $0.01$. KAF is Sketch-Recompute KAF.
The two panels use their respective target units and lead scales.}
\label{fig:jointnoise}
\end{figure}

In Figure~\ref{fig:jointinfluence}, the two windows' standard-deviation
intervals overlap for IMC, local Laplace, and their blend on both
streams. Sketch-Recompute KAF has separated intervals on both
streams, with a smaller forecast change in the second window.
Figure~\ref{fig:jointnoise} measures error against the original
targets under persistent observation noise. On both streams
in the figure, Sketch-Recompute KAF has lower error than the blend
at the first scored lead under Laplace noise, and the blend has
lower error at the last scored lead.

With recurring spikes, the Corrector can reduce its reliance on the
affected continuation reading as its forecast errors become observable.
At elapsed lead
$0.20$ on Lorenz~'63 with scalar input and spacing $0.01$, it assigns
IMC about $5\%$ of the weight on the original observations and
$69\%$ under recurring spikes. Local Laplace falls back to IMC on
about $0.02\%$ of origins or fewer. At spacing $0.05$ that fraction
is about $3\%$ in the same two conditions. The shift in blend
weight therefore has a separate measurement from fallback.

\section{Discussion}
\label{sec:passivetransductive}

IMC uses the observed history to reconstruct the next value.
EnergyCast associates the history with recorded responses. Reading
partial continuations exploits the time between the arrival of a
short-lead response and the maturity of the full block. At the end of
the available evidence, IMC supplies a forecast that can be issued
from the advanced shingle. Continuation flow assigns Laplace weights to paths through
recorded fragments. In the bounded affine model its error is
bounded uniformly over the leads that admit enough reference
mass on paths of bounded total mismatch. The joint evaluation measures the mature continuation readings and their
correction. A full comparison of continuation flow requires its own
evaluation.

The taxi measurements distinguish short-lead skill from day-ahead
continuation skill. AR and airline SARIMA are strong on the next
original count. Local Laplace has lower error at the daily lead.
The Lorenz comparisons depend on the observed channels, spacing,
and perturbation. Recurring spikes favor forest readings over the
unrepaired kernel forecast across the measured systems, while additive
noise gives a more varied ordering.

\clearpage
\appendix
\section{Proofs for History and Forest Geometry}
\label{app:forecastcalculations}
\label{app:mainproofs}

\subsection{Affine recurrences}

\subsubsection{Proof of Theorem~\ref{thm:shinglecontinuation}}
\label{app:continuationproof}
For block $j$, subtract the two companion recurrences iterated
$jr+h-1$ times. The affine offsets cancel, giving
\[
 x_{t+h}-x_{t'+h}
 =a^\top A^{jr+h-1}(v_{t-jr}-v_{t'-jr}).
\]
The state difference belongs to $V$ and its $\ell_1$ norm is $d_j$.
This proves \eqref{eq:blocklead}. If a block constant vanishes, the
future values agree. Otherwise divide each bound by its block constant
and sum, using $\sum_j d_j\le\|p-q\|_1$.

For an indefinitely bounded sequence, take a basis
$u_i=v_{t_i}-v_{s_i}$ of $V$. If $|x_t|\le B$, then
$\|A^k u_i\|_1=\|v_{t_i+k}-v_{s_i+k}\|_1\le 2rB$ for every
$k$. The coefficients in this fixed basis are bounded on the unit
ball of $V$, so $A^k$ is uniformly bounded on $V$ and
$L=\sup_k L_k$ is finite. Substituting $L$ for the block constants
gives \eqref{eq:averagelag}. Two observed shingles at distance $\Delta$
have clean counterparts at distance at most $\Delta+2S\sigma$,
which gives \eqref{eq:noisycontinuation}.

\paragraph{Corrupted blocks.}
\label{cor:grosserror}
Suppose in strictly more than half the block pairs every coordinate
of both shingles is observed within $\sigma$ of its clean value.
Among the $\lceil m/2\rceil$ pairs with the smallest observed
distances there is then a reliable pair. Its clean distance is at
most $d_{(\lceil m/2\rceil)}^{\rm obs}+2r\sigma$. By
\eqref{eq:blocklead} the future values differ by at most
$L(d_{(\lceil m/2\rceil)}^{\rm obs}+2r\sigma)$ at every lead.

\subsubsection{Proof of Proposition~\ref{prop:noisyrecurrence}}
\label{app:signalcalculations}
Subtracting $\mu$ gives a persistent order-$2J$ recurrence with roots
$e^{\pm i\omega_j}$. Linear independence of the corresponding
exponential sequences, together with the constant sequence, gives
affine dimension $2J$. Restoring $\mu$ translates the cloud.

Write $X_m=(x_{t-m+1},\ldots,x_t)$ and $Y_m=X_m+N_m$. Independence
of signal and noise and the white-noise covariance give
\[
 v_m-s^2=\min_{\beta,a}
 \bigl\{\E[(x_{t+1}-\beta-a\cdot X_m)^2]+s^2\|a\|_2^2\bigr\}.
\]
The objective is coercive in $(\beta,a)$ and attains its minimum.
A zero value would force $a=0$ and a constant clean target, whereas
the signal has positive variance.

The level and the sinusoidal modes together satisfy a homogeneous
recurrence with the $r+1$ distinct roots $1,e^{\pm i\omega_j}$.
Its companion matrix is diagonalizable, and its powers have uniformly
bounded norm since all roots have modulus one. Thus every block of
$r+1$ clean observations determines $x_{t+1}$ with coefficient norm
at most a constant $C$ independent of the block's age and of $\mu$.
For $m\ge r+1$, split the history into
$b=\lfloor m/(r+1)\rfloor$ disjoint blocks. Each reconstruction has
noise variance at most $s^2C^2$. Their errors are uncorrelated, so
averaging them gives excess risk at most $s^2C^2/b$.

\subsubsection{Risks of the three-state process}
\label{prop:nonlinearforecast}
The transition matrix in \eqref{eq:quadraticchain} has
positive entries and unit row and column sums. In the uniform
stationary law, $X_t$ has mean zero and second moment $2/3$. Direct
multiplication gives $P_\theta^2=\one\one^\top/3$, so lags of two
or more have zero covariance with the target. At lag one, symmetry
gives $\E[X_t\theta(X_t^2-2/3)]=0$. Affine prediction on any finite
set of lags thus has minimum risk $2/3$. The conditional mean and
its risk are
\begin{equation}
 m(s)=\theta(s^2-2/3),\qquad R_*=2/3-2\theta^2/9,
 \label{eq:quadraticchainrisk}
\end{equation}
since $\operatorname{Var}(m(X_t))=2\theta^2/9$. At all later leads
the conditional mean is zero. Under summed squared block loss,
\begin{equation}
 R_{*,H}=2H/3-2\theta^2/9,\qquad R_{{\rm AR},H}=2H/3.
 \label{eq:stochasticblockrisk}
\end{equation}

\subsection{Observation-error propagation}
\label{app:impulsecalculations}

\paragraph{Fixed seasonal models.}
\label{prop:onevalue}
If the latest observation changes by $A$, seasonal naive transmits
$A$ at multiples of the period $P$ and zero at other leads.
In additive Holt--Winters the same perturbation to the one-step error
changes the level, trend, and current seasonal state by $\alpha A$,
$\alpha\beta A$, and $\gamma A$. The lead-$h$ forecast consequently
changes by $A(\alpha+h\alpha\beta+\gamma\one_{\{P\mid h\}})$.
For the airline model
$(1-B)(1-B^P)y_t=(1+\theta B)(1+\Theta B^P)e_t$ with $P\ge2$, the
spike changes the current residual by $A$. Inverting the differences
propagates the observed change once through the next $P-1$ leads and
twice at lead $P$. The moving-average terms contribute $\theta A$ at
lead one, which persists after integration, and $\Theta A$ at lead
$P$. The resulting changes are $(1+\theta)A$ for $1\le h<P$ and
$(2+\theta+\Theta)A$ at $h=P$.

\paragraph{(a) Harmonic autoregression.}
\label{ex:impulseforecasts}
For $\omega=2\pi/P$ and $P\ge3$, a spike $M$ at the last observation
changes the initial forecast errors to $e_{-1}=0$ and $e_0=M$.
Solving $e_{h+1}=2\cos\omega\,e_h-e_{h-1}$ and summing over a
period gives
\begin{equation}
 e_h=M\frac{\sin((h+1)\omega)}{\sin\omega},\qquad
 \frac1P\sum_{h=1}^P e_h^2=\frac{M^2}{2\sin^2\omega}.
 \label{eq:harmonicspike}
\end{equation}
Damping the two roots to modulus $a<1$ adds a factor $a^h$ to
$e_h$. Newly issued forecasts recover as soon as both input lags
are clean.

\paragraph{(b) Seasonal Fourier regression.}
For $N=mP$ observations and modes $-K,\ldots,K$ with $2K<P$, each
least-squares coefficient is $N^{-1}\sum_t y_t e^{-2\pi\mathrm i kt/P}$.
Changing observation $j$ by $M$ gives
\begin{equation}
 \Delta\widehat c_k=\frac{M}{N}e^{-2\pi\mathrm i kj/P},\qquad
 \Delta\widehat x_t=\frac{M}{N}\sum_{k=-K}^K e^{2\pi\mathrm i k(t-j)/P}.
 \label{eq:fourierimpulse}
\end{equation}
Orthogonality over a complete period and summation at the matching
phase give, with $d=2K+1$,
\begin{equation}
 \left(\frac1P\sum_{h=0}^{P-1}|\Delta\widehat x_{N+h}|^2\right)^{1/2}
 =\frac{|M|\sqrt d}{N},\qquad
 \Delta\widehat x_t=\frac{Md}{N}\quad(t\equiv j\pmod P).
 \label{eq:fourierimpulserisk}
\end{equation}
The seasonal part of Prophet uses a regularized Fourier fit, so its
coefficients can also change when the fitting window contains a spike.

\paragraph{(c) Gaussian features off the clean support.}
Let $q$ lie on the clean affine support and let $n$ be perpendicular to
it. Fit $F=b+W\varphi$ using only clean feature functions, responses,
and independent fitting randomness. In the representation of
Appendix~\ref{prop:fourieraffine}, the shifted uniform phase and
projected Gaussian frequency determine the features on the support.
The perpendicular frequency is independent of both. Its contribution
to the query phase is centered Gaussian with variance
$2\gamma\|n\|_2^2$, so the characteristic function gives
\begin{equation}
 \E_{\omega_\perp}[F(q+n)-b]
 = e^{-\gamma\|n\|_2^2}(F(q)-b).
 \label{eq:fouriernoiseattenuation}
\end{equation}
This includes a Nystr\"om-compressed readout fitted on the clean
features. If the displacement is independent Gaussian noise of
variance $\sigma^2$ per coordinate, averaging the perpendicular factor
in $S-r$ directions gives $(1+2\gamma\sigma^2)^{-(S-r)/2}$.
In exact Gaussian regression the same factor multiplies every entry
of the kernel row for a fixed $n$. Normalized analog averaging
cancels the common factor when the partition is positive.

For a constant shingle $(u,\ldots,u)$, a spike $A$ shifts the projected
level by $A/S$ and contributes perpendicular squared distance
$A^2(1-1/S)$. The median still recovers $u$ if a majority of coordinates
are clean.

\subsection{Localization and masked completion}

\subsubsection{Proof of Theorem~\ref{thm:nonlinearlocalization}}
\label{app:nonlinearlocalization}
Write $L_\Sigma=\sum_j L_j$. The state diameter is at most
$\Delta/b$, so the root summed width is at most $C\Delta$.
Take a maximal $a$-separated net in the retained states, with
$a=\Delta/(16L_\Sigma)$. Disjoint balls of radius $a/2$ around
the centers fit in a ball of radius $\Delta/b+a/2$. Thus there
are at most $M=(1+32C)^d$ centers. Assign states to covering
centers. Each shingle cluster has summed widths at most
$2aL_\Sigma=\Delta/8$.

Fix two clusters that contain a pair at distance greater than
$\Delta/2$. For their original boxes, let $g_j,o_j$ denote the
lengths of the coordinate gaps and overlaps. The summed widths
of the combined box exceed $\Delta/2$. The interval hull identity
gives $\sum_j(g_j-o_j)>\Delta/4$, by subtracting the summed
widths of both cluster boxes. At any cell meeting both clusters,
a cut in a gap leaves no child meeting both. Two children meeting
both require a cut in an overlap. Under the width-proportional
law the cut density per unit coordinate width is $1/R(B_v)$.
The conditional expected number of children meeting both is thus
at most $1-\Delta/(4R(B_v))\leq1-1/(4C)$. Iterating expectations
and bounding the probability of a nonzero count by its expectation
gives at most $e^{-k/(4C)}$ after $k$ levels. A union bound over
at most $M^2$ cluster pairs proves the result.

\paragraph{The grid counterexample.}
Distinct grid points have distance $\|u-v\|_1+2/m$ and
$\|u-v\|_1\geq1/m$. The metric is therefore bi-Lipschitz equivalent
to the planar grid with constant distortion. At a node of $n$
remaining points reached solely by cuts on the added coordinates,
those coordinates have total width $n/m$ for $n\ge2$ and each such
cut excludes exactly one point from the larger child. The original
coordinates have total width at most two, so the probability of
selecting one of them is at most $2m/n$. For the first
$\lfloor m/16\rfloor$ levels along the large branch this is at
most $4/m$. With probability at least $3/4$ none of these cuts
uses an original coordinate. For large $m$, removing that many
points leaves representatives of the opposite corner squares with
coordinates in $[0,1/8]$ and $[7/8,1]$, respectively. Their distance
is greater than one, half the original diameter.

\subsubsection{Observable delay spaces and additional cut coordinates}
\begin{example}[Fully observed Lorenz delay windows]
\label{ex:lorenzlocalization}
Consider $S$ vector observations of a $d$-dimensional flow
$\Phi^t$ at past times $0,-\Delta t,\ldots,-(S-1)\Delta t$,
where $T=(S-1)\Delta t$. Assume the trajectories stay in a bounded
region on which the vector field is $L$-Lipschitz in $\ell_1$.
By Gr\"onwall's inequality, each state map $\Phi^{-j\Delta t}$
distorts distances by factors between $e^{-LT}$ and $e^{LT}$.
In Theorem~\ref{thm:nonlinearlocalization} one may therefore take
$b=S e^{-LT}$ and $\sum_j L_j\leq dS e^{LT}$, giving
$C\leq d e^{2LT}$. For fully observed Lorenz '63, $d=3$. At a
fixed physical duration $T$, the bound is uniform in the number of
delay observations. Longer durations can worsen its constants.
\end{example}

For a scalar observation, the lower bound $b$ requires quantitative
observability. For example, for the Lorenz '63 $x$-coordinate,
the derivative of $(x,\dot x,\ddot x)$ with respect to $(x,y,z)$
has determinant $-\sigma_{\rm L}^2 x$, where $\sigma_{\rm L}$ is
the coefficient in $\dot x=\sigma_{\rm L}(y-x)$. Away from $x=0$,
backward finite differences converge with their state derivatives
to these time derivatives. For sufficiently small spacing the three
delays consequently determine a locally bi-Lipschitz state chart
around each such state. The constant can depend on the chart and
the sampling interval. This argument gives a lower bound only
for comparisons within that chart.
For partially observed two-scale Lorenz '96, nine slow snapshots recover
the state only generically, and at the benchmark's spacing very poorly
conditioned (Section~\ref{sec:granger}).

At a smaller scale, a smooth delay map also admits the affine
contraction rate. Suppose the state cell lies in a convex
neighborhood with coordinate Hessian bounds $B_j$ satisfying
$|D^2\Psi_j(u)[v,v]|\leq B_j\|v\|_1^2$. Put $B=\sum_j B_j$.
A Taylor expansion around one of its states places the
shingles within coordinatewise errors of an affine model of
dimension at most $d$. Their summed error bound is
$W_{\rm curv}\leq B\Delta^2/(2b^2)$ by the lower Lipschitz bound.
For $8B\Delta\leq b^2$, the noisy-affine localization corollary
therefore gives the $O(d^2\log(1+d))$ fixed-confidence halving rate.
With observation errors one includes their coordinatewise bounds
in the error budget and measures the curvature over the underlying
clean states.

\begin{example}[Small intrinsic dimension with slow random cuts]
\label{ex:doublingcounterexample}
For an $m\times m$ grid of spacing $1/m$, append to each point
$u$ its own coordinate of magnitude $1/m$, writing the result
as $(u,m^{-1}e_u)$, with $e_u$ the unit vector indexed by $u$.
The resulting $\ell_1$ metric differs from the planar grid metric
by at most a factor of three, so the doubling dimension remains
bounded. However, the added coordinates contribute $m$ to the
summed widths. With constant probability, the first $\Omega(m)$
cuts along the large surviving branch each isolate a single point,
and the data diameter remains above half its initial value.
Appendix~\ref{app:nonlinearlocalization} verifies the lower bound.
\end{example}

\paragraph{Affine descriptors.}
\label{sec:descriptors}
\label{prop:affinedescriptors}
Appending $Bq+c$ preserves affine dimension and the conditional
law given the shingle. The map $q\mapsto(q,Bq+c)$ is affine, and
projection recovers $q$. The added coordinates can still change
which cuts are likely, since their widths enter the cut law.
A calendar phase supplied separately can add predictive information.

\subsubsection{Proof of Theorem~\ref{thm:imcrepair}}
\label{app:repairproof}
\label{lem:maskedminimum}
At centrality one, a tree selects the completion of minimum root
score among the reached leaves. To see this, fill the masked
coordinates with a candidate leaf's values. At any ancestor $v$
of the leaf, those filled coordinates lie in $B_v$, and the known
coordinates are the same for all candidates at $v$. Thus $p_v$ and
the unseen score are common to the candidates. Since
$s\mapsto p_v s_{\rm unseen}+(1-p_v)s$ is nondecreasing, taking
the minimum at each masked fork returns a root minimizer.

In a tree in the matching majority, pass from its observed
response to its clean response $f(v_T^*)$, then compare $v_T^*$ to
$u$ through the observed leaf input $v_T$ and the query $q$.
The respective error terms are $\sigma$, $\sigma\sum_i\lambda_i$,
$R(q)$, and $\sum_i\lambda_i|q_i-u_i|$. A strict majority of
responses lie in the resulting interval, so every median lies
there. For repair on an affine support, projecting away the missing
coordinate makes that coordinate an affine function of the others
if the projection preserves dimension. If the dimension drops,
the missing coordinate axis lies in the direction space and the
observed coordinates can stay fixed while that coordinate varies.

\paragraph{Rounding in a finite alphabet.}
\label{cor:imcsymbol}
For an alphabet with minimum gap $g$, suppose the last $k$ clean
symbols determine the next one and $S\ge k+1$. If the retained
values are within $\sigma<g/2$ of their clean values, the supplied
query lags are within $e$, and a strict majority of leaves match
them within $d$ in every coordinate with $d+e+\sigma<g$, those
leaves have the exact clean word. Their responses are within
$\sigma$ of the correct symbol. Rounding the median recovers it.

\subsubsection{Routing and aligned repair}
\label{sec:maskedrouting}

\noindent Proof of Theorem~\ref{thm:descent}.
\begin{proof}
Conditional on the cuts above $v$, the cut law has density $1/R_v$
per unit of coordinate width. A known-coordinate separator lies
between the two clipped coordinates. The lengths of these intervals
sum to $d_K(v;q,a)$. A masked cut occurs with probability
$W_{K^c}(v)/R_v$. In ordinary descent, sum over the disjoint events
that the first separation is at $v$. For completion, until the first
masked cut or known-coordinate separation, exactly one branch is
explored and it contains $a$. A union bound on those first failures
gives the second term of \eqref{eq:maskedlocality}. In their absence
all candidate leaves are in $V_k(a)$, so their distance to $q$ on $K$
is at most its projected diameter plus $\|(q-a)_K\|_1$.
\end{proof}

\paragraph{Routing with a corrupted or repaired query.}
\label{cor:threequeries}
Compare both queries with the clean query on the same retained tree.
For a positive spike of size $A$ in coordinate $j$, whose clean value
is $x_a$, the observed query adds
\[
 d_{\rm obs}(v)=|(\Pi_v)_j(x_a+A)-(\Pi_v)_j(x_a)|
 \le \min\{A,(M_j(v)-x_a)^+\}
\]
to the separation numerator at node $v$. Here $M_j(v)$ is the
retained maximum. Replacing the spike in its original slot changes
the numerator by at most $\rho=|\widehat x_a-x_a|$. Both statements
follow from clipping. The aligned repair tightens the bound when
$\rho<d_{\rm obs}(v)$.

The legacy RCFCaster copy can leave the spike in place and shift
older values by one slot. For an untransformed scalar shingle at
$t=a+g$, $1\le g\le S-1$, assume that the saved shingle is clean
apart from the replacement at $a$. A bound on the full separation
numerator is
\begin{equation}
 d_{\rm obs}(v)
 +\sum_{\tau=t-S+1}^{a-1}|x_{\tau+1}-x_\tau|
 +\one\{g<S-1\}\rho .
 \label{eq:offsetrouting}
\end{equation}
Each copied slot adds at most the increment between consecutive
values. The last copied slot also adds at most $\rho$ because it
receives $\widehat x_a$. The sum is empty when $g=S-1$.
For transformed inputs, use the actual clipped coordinates.

The displacement bounds hold pointwise. The probability formula in
Theorem~\ref{thm:descent} applies when the queries are independent of
the evaluated cuts conditional on the retained sample. A held-out
evaluation tree can supply this independence if its cuts are
independent of those used for repair. The formula controls
separation on a fixed tree. The ranking of completions and the
effect of updating the forest with the spike require separate
analysis.

\paragraph{Quadratic reconstruction on the same hierarchy.}
The ancestry kernel also gives a prior covariance for the response
values. Its inverse, when defined, is the precision of the response
field. Using the kernel entries as conductances instead gives the
agreement Laplacian used in Section~\ref{sec:neighborenergy}
\citep{companion2026anisotropic}.

IMC reconstructs by completing a shifted shingle and aggregating
the selected responses. The next section attaches observed future
blocks to retained shingles so that one query can compare complete
continuations.

\subsection{Kernel representations and cached computation}

\subsubsection{Kernel and feature representations}
\label{sec:fourieraffine}
\begin{definition}[Kernel and kernel matrix]
\label{def:kernel}
A real positive semidefinite kernel $k(q,q')$ is symmetric and,
for every finite collection of contexts $q_1,\ldots,q_n$, its
matrix $K=(k(q_i,q_j))_{i,j=1}^n$ satisfies
$b^\top Kb\ge0$ for every $b\in\R^n$. Such a kernel can be used as
an inner product of feature representations, or as a covariance.
A nonnegative affinity used only as a weight in a normalized
average need not satisfy this matrix condition.
\end{definition}

We use two fixed-distance controls: the Gaussian affinity
$k^{\rm RBF}(q,q')=e^{-\gamma\|q-q'\|_2^2}$ and the Laplace affinity
$e^{-\|q-q'\|_1/\eta}$, with $\gamma,\eta>0$. Both are positive
semidefinite kernels. Both give products of coordinate factors,
with Gaussian or independent Cauchy frequencies, respectively.
Their product forms permit a single-coordinate perturbation analysis. The Laplace
affinity uses absolute gaps and the Gaussian uses squared gaps.
Their effects on relative evidence under a spike are given in
Appendix~\ref{prop:relativeaffinity}. When the application calls for
angle rather than magnitude, normalizing nonzero vectors to the unit
sphere defines a different geometry: their squared Euclidean distance
is twice one minus their cosine similarity. That choice discards
scale information and can be evaluated as a change of representation.
The graph Laplacian of Section~\ref{sec:neighborenergy} represents
disagreement on a network and can use either profile as edge weights.
The response loss is a further choice. Section~\ref{sec:neighborenergy}
compares absolute and quadratic penalties on the same weights.

Ridge regularization acts on the fitted response. For a fixed scalar
center $b$, kernel matrix $K$, response vector $y$, and query row
$k_q=(k(q,q_i))_{i=1}^n$, the ridge forecast is
\begin{equation}
 F(q)=b+k_q^\top(K+\lambda I)^{-1}(y-b\one),
 \qquad \lambda>0 .
 \label{eq:kernelridge}
\end{equation}
On a training mode with eigenvalue $s$, the fitted response shrinks by
$s/(s+\lambda)$. Spectral truncation discards selected modes outright.
The equivalent query weights in \eqref{eq:kernelridge} can be signed
and their sum can vary with the query. A normalized analog average
instead uses nonnegative weights of total mass one and minimizes
local squared disagreement with the continuations. Thus with a fixed
Gaussian kernel one can compare averaging, full ridge, and rank-truncated
regression. Shared positive semidefinite affinities also support
covariance models, as the nested-tree construction in
Section~\ref{sec:treekernels} illustrates.

For the Gaussian kernel $k^{\rm RBF}$, let the $M$ random features be
\[
 \varphi_j(q)=\sqrt{2/M}\cos(\omega_j^\top q+b_j),\qquad
 \omega_j\sim\mathcal N(0,2\gamma I_S),\quad
 b_j\sim\operatorname{Uniform}[0,2\pi),
\]
with independent draws, fixed after sampling
\citep{rahimi2007random,giannakis2023streaming}. Their feature
inner product satisfies
$\E[\varphi(q)^\top\varphi(q')]=k^{\rm RBF}(q,q')$.
These are frequencies
in the observed state space, rather than calendar frequencies.

\paragraph{Restriction to an affine support.}
\label{prop:fourieraffine}
Write a clean shingle as $q=c+Vu$ with $V^\top V=I_r$.
The Gaussian kernel restricted to these shingles is
$e^{-\gamma\|u-u'\|_2^2}$. The random features on the support are
\[
 \varphi_j(c+Vu)=\sqrt{2/M}
 \cos\bigl((V^\top\omega_j)^\top u+(b_j+\omega_j^\top c)\bigr).
\]
The projected frequency has law $\mathcal N(0,2\gamma I_r)$.
The phase remains uniform modulo $2\pi$ conditional on the
frequency. These are therefore Gaussian random features in $r$
coordinates, even though evaluating the original feature map
requires dot products in $S$ coordinates.

\subsubsection{Nested Geometry and Tree Kernels}
\label{sec:treekernels}

\begin{definition}[LCA range distance]
\label{def:lcadistance}
For two retained points $x,y$ in tree $T$, write
$\operatorname{lca}_T(x,y)$ for their lowest common ancestor.
The range distance of \citet{guha2016rrcf} is
\[
 d_T^{\rm lca}(x,y)=R(B_{\operatorname{lca}_T(x,y)}).
\]
\end{definition}

Ancestor boxes contain their descendant boxes. In particular,
$d_T^{\rm lca}(x,y)\ge\|x-y\|_1$.
Theorem 1 of \citet{guha2016rrcf} controls the expected stretch
of this embedding; Theorem 3 of \citet{companion2026anisotropic}
refines the dimension dependence to the affine geometry.
The distance is zero for coincident records. Unlike a fixed
pairwise norm, it depends on the other observations in the tree.

\begin{definition}[Nested-tree kernel]
\label{def:nestedtreekernel}
On a fixed hierarchy with fixed context placements, choose
nonnegative node affinities $\phi_v$ that are nondecreasing
along each root-to-leaf path. The ancestry kernel and its
matrix on the references are
\[
 k_T^\phi(x,y)=\phi_{\operatorname{lca}_T(x,y)},\qquad
 (K_T^\phi)_{ij}=k_T^\phi(x_i,x_j).
\]
The exponential range kernel used here is
\begin{equation}
 \phi_v=e^{-R(B_v)/\eta},\qquad
 k_T^{\rm lca}(x,y)=e^{-d_T^{\rm lca}(x,y)/\eta},
 \qquad\eta>0.
 \label{eq:ancestrykernel}
\end{equation}
\end{definition}

The exponential affinity of \citet{companion2026anisotropic}
thus applies a linear penalty in the original RCF range distance.
The use of a linear penalty is shared with the fixed-metric
Laplace affinity. Here the tree builds the geometry from the
references. This is the specific
choice denoted by $K_T^{\rm lca}$; $K$ alone denotes a generic
kernel matrix as in Definition~\ref{def:kernel}. If
$\mathbf1_v$ indicates the reference records below $v$, then
\[
 K_T^\phi=\phi_{\rm root}\mathbf1_{\rm root}\mathbf1_{\rm root}^{\top}
    +\sum_{v\ne{\rm root}}(\phi_v-\phi_{\operatorname{par}(v)})
                                \mathbf1_v\mathbf1_v^\top .
\]
This follows by summing the increments along the shared ancestor
path, and proves positive semidefiniteness. Other monotone node
affinities give different kernels on the same geometry. The
covariance and the agreement Laplacian can use the same kernel
matrix without being the same operator. On a common reference set,
an ensemble matrix $\overline K=\sum_T\alpha_T K_T$, with
$\alpha_T\ge0$ and $\sum_T\alpha_T=1$, is also positive
semidefinite, by the defining quadratic-form inequality.

\paragraph{Query attachment, mass and passage.}
The original insertion rule \citep{guha2016rrcf} separates a
query $q$ from a box $B_v$ with probability
\[
 p_v(q)=1-\frac{R(B_v)}{R(\bbox(B_v\cup\{q\}))}
\]
when the enlarged range is positive; otherwise take $p_v(q)=0$.
If no separation occurs, follow the existing cut. This describes
virtual insertion, which need not modify the stored tree. The
resulting distribution of attachment vertices describes where
the query joins the retained geometry.
The companion paper uses this law together with the record
mass below each vertex to choose passage and calibration boxes
\citep{companion2026anisotropic}. The former combines an attachment
quantile with a mass restriction; the latter uses a declared
reference mass to choose a comparison scale. We use these
constructions when selecting evidence for a forecast.
For ordinary passive routing the query simply follows the
retained cuts. In either case, its affinity row will be written
$k_T^{\rm pass}(q,i)$ in Section~\ref{sec:energycastconstruction}.
An independently specified query row need not define a symmetric
positive semidefinite kernel on all possible queries.

\paragraph{Record holdout.}
A stored-query implementation can exclude a matched leaf. The
finite-sample result in Theorem~\ref{thm:nonlinearpassive} keeps older
eligible duplicates of the query's state.

\subsubsection{Cached response curves on a fixed path}
Fix a snapshot, bandwidth and reference policy. For a fixed routed leaf, partition the
references into its leaf group and the sibling groups along the path
to the root. Write these groups as $G_0,\ldots,G_d$, with parting
ranges $0=r_0\leq r_1\leq\cdots\leq r_d$. Let
$\mathbf m_j\in\R^\ell$ contain their reference moments. For scalar
forecasts a common reference set uses $\ell=1+2H$ entries. Separate
sets at each horizon use $\ell=3H$. Categorical marks use class-mass
vectors.

For a realized capped passive attachment at $u$ on this path, let $b$ index
the topmost group that parts at or below $u$, so that
$G_0,\ldots,G_b$ hold the references below $u$, and put $\rho=\rho_u$.
The row formula \eqref{eq:energycastrow} gives
\begin{equation}
 \mathbf F_b(\rho)
    =e^{-\rho/\eta}\sum_{j\leq b}\mathbf m_j
                     +\sum_{j>b}e^{-r_j/\eta}\mathbf m_j.
 \label{eq:sharedresponse}
\end{equation}

\begin{theorem}[A cached response curve on one path]
\label{thm:sharedqueries}
Define prefix and weighted-suffix moments
\[
 \mathbf P_b=\sum_{j\leq b}\mathbf m_j,\qquad
 \mathbf S_b=\sum_{j>b}e^{-r_j/\eta}\mathbf m_j.
\]
For an attachment of index $b$ and range $\rho$,
\begin{equation}
 \mathbf F_b(\rho)=e^{-\rho/\eta}\mathbf P_b+\mathbf S_b.
 \label{eq:responsecurve}
\end{equation}
The arrays cost $O((d+1)\ell)$ to build and store. Given the path
and one attachment index and range per query, $B$ query responses cost
$O((d+1)\ell+B\ell)$ in total. For queries attached at one index,
the matrix of unnormalized moment responses has rank at most two.
For a distribution of placements on this path, average the moment
vectors over the placements before normalizing the reading.
\end{theorem}
\begin{proof}
Equation~\eqref{eq:responsecurve} is \eqref{eq:sharedresponse} with
its two sums named. Two scans construct the arrays, and the walk that
finds the attachment supplies $b$. At a fixed $b$, every response is a
scalar multiple of $\mathbf P_b$ plus $\mathbf S_b$, proving the rank
bound and the evaluation cost.
\end{proof}

\subsubsection{Proof of Theorem~\ref{thm:nonlinearpassive}}
\label{app:finiteenergycast}
Since $P_\theta^2$ is uniform, a context two transitions after the
end of a preceding pair is independent of that pair and its past.
The retained pairs are consequently iid, and the test pair is
independent of them. Given the contexts, response marks are
independent, with means $m(s)$ and variances at most $2/3$; the cuts
depend only on those contexts and independent construction randomness.

Let $N_s$ count context $s$. A binomial lower-tail bound and union
bound give
$\Prob(\min_sN_s<n/6)\leq3e^{-n/24}$.
On the complementary event, each query state has matching affinity
one to its $N_s$ records. Any box joining two distinct scalar states
has range at least one, so each other-state affinity is at most
$r=e^{-1/\eta}$, for every realization of the cuts. The total
normalized other-state weight is at most
$r(n-N_s)/N_s\leq5r$. Conditional means differ by at most
$\theta$, so the squared bias is at most $25\theta^2r^2$.
Each individual normalized weight is at most $1/N_s$, and their
sum is one. The mark-noise variance is therefore at most
$(2/3)/N_s\leq4/n$. These statements also hold for the pooled row.
On the exceptional event both the forecast and its target conditional
mean lie in $[-1,1]$, bounding squared estimation error by four.
Adding the Bayes risk proves \eqref{eq:nonlinearpassiverisk}.
For the stated constants, the three excess terms are respectively
at most $\theta^2/27$, $\theta^2/36$, and $\theta^2/27$;
their sum is less than $\theta^2/9$.
\subsection{Locality and regression calculations}

\subsubsection{Accuracy of the Continuation Reading}
\label{sec:accuracyenergycast}

Section~\ref{sec:caster} bounds IMC by the matching error of its
selected leaves. The corresponding quantity for GML2 is the weighted
distance to the retained contexts. Here the energy also provides a
certificate for this distance.

\paragraph{Sensitivity of affinity weights.}
\label{prop:relativeaffinity}
Hold the retained contexts, reference reliabilities, and bandwidth fixed.
Write $\ell_{ij}(q)=\log(w_i(q)/w_j(q))$ for the log weight ratio.
The partition and reliabilities cancel from its change. For the
Gaussian affinity, expanding the two squared distances gives
$\ell_{ij}(q+n)-\ell_{ij}(q)=2\gamma n^\top(x_i-x_j)$.
For the Laplace affinity the triangle inequality, applied first
across queries and then across references, bounds the absolute
change by $2\min(\|n\|_1,\|x_i-x_j\|_1)/\eta$. An outward move along
one coordinate beyond the retained box face adds the same absolute
distance to every reference. The normalized Laplace weights then
stay fixed. A query-dependent temperature can itself change as the
query moves.

For the ridge reading, the absolute size of the query row also
matters. On any finite cloud, put $d(q)=\min_i\|q-x_i\|_2$.
The exact Gaussian regression \eqref{eq:kernelridge} obeys
\[
 |F(q)-b|\leq e^{-\gamma d(q)^2}\|\alpha\|_1,\qquad
 \alpha=(K+\lambda I)^{-1}(y-b\one).
\]
The bound follows by applying the largest query affinity to the
absolute coefficient sum. It extends the far-field attenuation in
Appendix~\ref{app:impulsecalculations}(c) to nonlinear clouds. For a
finite feature readout in the span of the training features, apply
the same argument to its dual coefficients with a bound
$e^{-\gamma d(q)^2}+\max_i|\widetilde k(q,x_i)-k(q,x_i)|$ on the
approximate affinities. This second term accounts for the finite
Fourier approximation, which can oscillate far from the data.
Normalized averaging cancels any common factor. EnergyCast also
retains the partition mass so that attenuation can inform a support
decision.

\paragraph{Box distance in Theorem~\ref{thm:readingcertificate}.}
For a reference parting at $w$, let
$E_j=R(\bbox(B_w\cup\{q\}))$. Both points lie in this box.
For descendants of the placement vertex $u$, $E_j=A_u$.
At a strict ancestor $w$ the exterior gap from $q$ to $B_w$ is
at most the exterior gap to $B_u$, so
$E_j\le R(B_w)+A_u-R(B_u)\le D_{Ti}(q)+A_u$.
In the capped row $A_u=\rho_u+g_j\le D_{Ti}(q)+g_j$.
In the uncapped row $A_u$ and $R(B_w)$ are each at most $D_{Ti}(q)$.
Thus $E_j\le2D_{Ti}(q)+g_j$ in both cases. Weighting and applying
the entropy bound proves \eqref{eq:energycastlocality}. If
the enlarged boxes are available, the intermediate certificate
$\sum_j\pi_j E_j$ is also computable. A reference at $a>0$ when
$q=-a$ attaches at the leaf $0$ of the box $[0,a]$ illustrates
why the factor two can be needed. It has affinity distance $a$ and
zero deficit, but its distance to $q$ is $2a$.

When all references share a single Lipschitz continuation, the
matching step alone gives
\begin{equation}
 \|\boldsymbol\mu(q)-f_H(q^*)\|\le
 L_H\left[D(q)+\|q-q^*\|_1+\sum_j\pi_j\|s_j-s_j^*\|_1\right]
 +\sum_j\pi_j\|\epsilon_j\|.
 \label{eq:energycastmatching}
\end{equation}

\paragraph{Histories shared by different branches.}
A low-dimensional state can give rise to a delay map with crossings.
If two states give the same clean history and different future blocks,
there is no single-valued continuation of that history. The local
chart bound in Section~\ref{sec:rcfgeometry} can still give a
Lipschitz continuation on the query's branch. The next bound uses
this within-branch regularity and charges for the analogs the reading
uses from other branches.

\begin{proposition}[EnergyCast error with references from other branches]
\label{prop:energycastbranch}
Let $u_0$ be the query's clean state, $u_i$ the clean reference
states, and $\Psi$ the history map, with $q^*=\Psi(u_0)$ and
$s_i^*=\Psi(u_i)$. Let $F_H(u)$ denote the clean continuation
of state $u$, and write the marks as
$\mathbf y_i=F_H(u_i)+\epsilon_i$. Let $I$ consist of the reference
indices in a branch containing $u_0$. Assume
\[
 \|F_H(u_i)-F_H(u_0)\|\le L_H\|s_i^*-q^*\|_1
 \qquad(i\in I).
\]
For the pooled weights $w_i$ let
$\gamma(q)=\sum_{i\notin I}w_i$ and
$\Delta_H(q)=\sum_{i\notin I}w_i\|F_H(u_i)-F_H(u_0)\|$.
The direct GML2 block satisfies
\begin{equation}
 \begin{split}
 \|\boldsymbol\mu(q)-F_H(u_0)\|
 \le{}& L_H\Bigl[
      \sum_{i\in I}w_i\|s_i-q\|_1
      +(1-\gamma(q))\|q-q^*\|_1
      +\sum_{i\in I}w_i\|s_i-s_i^*\|_1\Bigr]\\
 &+\Delta_H(q)+\sum_iw_i\|\epsilon_i\|.
 \end{split}
 \label{eq:energycastbranchbound}
\end{equation}
If all off-branch continuation differences are at most $B_H$,
then $\Delta_H(q)\le B_H\gamma(q)$. For the passive box
affinities, the first sum in the bracket is at most
$2\eta\log(M/Z)+G(q)$.
\end{proposition}
\begin{proof}
Subtract $F_H(u_0)$ from the weighted mean and use $\sum_iw_i=1$.
The triangle inequality splits the bound into mark error and
the weighted clean continuation differences. The differences for
$i\notin I$ give $\Delta_H(q)$. For $i\in I$, apply the
branch Lipschitz bound and use
$\|s_i^*-q^*\|_1\le
\|s_i^*-s_i\|_1+\|s_i-q\|_1+\|q-q^*\|_1$.
The weights on $I$ sum to $1-\gamma(q)$. Dropping the restriction
to $I$ in the sum of observed distances only increases it, so
\eqref{eq:energycastlocality} gives the final claim.
\end{proof}

For example, suppose all clean and stored histories coincide and
the one-step futures on the two branches are $a$ and $-a$,
with $a>0$. With exact marks and zero score energies, the matching
distance vanishes and $Z=M$. If the realized future is $a$ and
the reading puts weight $\gamma(q)$ on the other branch, it
returns $(1-2\gamma(q))a$, with error $2a\gamma(q)$. Thus even
perfect locality leaves an off-branch error. The branch assignment
depends on the underlying state. To distinguish these two futures
at the query requires information that distinguishes the states,
such as an older lag or another observed coordinate.

\paragraph{Affine specializations of the locality certificate.}
\label{cor:gmcertificate}
\label{prop:pointlocality}
\label{cor:laplacecertificate}
Theorem~\ref{thm:readingcertificate} gives the point-energy inequality
and both affine continuation certificates in one statement. In the
original box notation its error bound is
\begin{equation}
 \|\boldsymbol\mu(q)-f_H(q^*)\|_\infty
 \le\frac{L}{\lfloor S/r\rfloor}
       [2\eta\log(M/Z)+G(q)+2S\sigma]+\sigma_y.
 \label{eq:gmcertificate}
\end{equation}
The local Laplace case replaces the first two terms by
$\eta(q)\log(M/Z)$. Both follow by substituting the continuation
constant $L/\lfloor S/r\rfloor$ into the preceding matching bound.

A large partition fraction is useful only with a controlled cap
deficit: capping can hide the distance outside a narrow box. The
theorem is deterministic, including when score weights respond to
the errors. For an arbitrary neighbor rule, the same reconstruction
bound uses its actual weighted matching distance in place of
\eqref{eq:energycastlocality}. An exact-match example below gives
a finite-sample guarantee rather than assuming that a large partition
is sufficient for every stream.

For a conditional-mean target $m_h(q^*)$, condition on the query,
the reference contexts and the chosen weights. If the residuals
$\epsilon_{i,h}=y_{i,h}-m_h(s_i^*)$ have mean zero under this
conditioning, then the conditional mean squared error against
$m_h(q^*)$ is
\[
 \left(\sum_i w_i m_h(s_i^*)-m_h(q^*)\right)^2
 + w^\top\Sigma_h w ,
\]
where $\Sigma_h$ is the residuals' conditional covariance.
The bias term is fixed under the conditioning, so its cross term
with the weighted residuals has mean zero.
Conditionally independent mark noise of common variance $\sigma^2$ contributes
$\sigma^2/n_{\rm eff}$. Score-dependent weights require checking
this centering assumption, and overlapping marks need not be
independent. The deterministic theorem requires neither assumption.
At fixed weights a spike of size $A$ in one response timestamp
changes the direct mean at that lead by $Aw_i$, with all copies
of that timestamp combined in $w_i$. Arrival-score weighting can
reduce its influence; Section~\ref{sec:gmddefinitions} gives a
bounded-force correction for errors that survive this discount.

\subsubsection{Forecasting with increment marks}
\label{lem:incrementmarks}
Let $\Phi^t$ be a flow with an $L$-Lipschitz vector field in $\ell_1$
on the relevant trajectories, and let $P$ select the target
coordinates. Write $g_\tau(u)=P(\Phi^\tau(u)-u)$. By Gr\"onwall's
inequality the projected velocities on two trajectories differ at
time $t$ by at most $Le^{Lt}\|u-v\|_1$. Integrating gives
$\|g_\tau(u)-g_\tau(v)\|_1\le(e^{L\tau}-1)\|u-v\|_1$.
If the clean histories $q=\Psi(u)$ and $s_i=\Psi(u_i)$ satisfy
$\|s_i-q\|_1\ge b\|u_i-u\|_1$ for $b>0$, a normalized
nonnegative weighted average of the increments gives
\begin{equation}
 \left\|Pu+\sum_iw_i g_\tau(u_i)-P\Phi^\tau(u)\right\|_1
 \le \frac{e^{L\tau}-1}{b}\sum_iw_i\|s_i-q\|_1.
 \label{eq:incrementmarkerror}
\end{equation}
Averaging levels gives the same estimate with $e^{L\tau}$ in place
of $e^{L\tau}-1$. Both statements use clean marks, and the increment
forecast also needs the exact current level $Pu$.

\subsubsection{Duplicate contexts and affine responses}
\label{prop:nonlinearpassivedetails}

Keeping duplicates is essential. Whole-leaf holdout removes all
zero-state responses at query $0$, leaving only means $\theta/3$
instead of $-2\theta/3$. The squared bias conditional on that query
is $\theta^2$, contributing $\theta^2/3$ to population risk under
the uniform query law. The resulting risk is at least
$2/3+\theta^2/9$, even asymptotically. Record-level holdout instead
preserves older eligible duplicates.

For an affine mean $m(s)=b+\beta^\top s$, the exact bias on noiseless
references is
\begin{equation}
 \sum_iw_i m(s_i)-m(q)=\beta^\top\left(\sum_iw_i s_i-q\right).
 \label{eq:affinereproduction}
\end{equation}
Normalization reproduces constants; reproduction of all affine
responses additionally requires the weighted context barycenter
to equal $q$ \citep{friedberg2021locallinear}.

\begin{proposition}[When leaf means recover an affine forecast]
\label{prop:leaf-ar}
Let $X$ be the observed shingle, $Y$ the response at a fixed lead,
and $m(X)=\E[Y\mid X]$. Use squared Euclidean loss and write
$R(f)=\E\|Y-f(X)\|^2$ and $R_*=R(m)$. Let $a(X)=b+AX$ be an
affine forecast on those same lags, and let $\Pi(X)$ be a fixed tree's
leaf. The population leaf mean $g(X)=\E[Y\mid\Pi(X)]$ satisfies
\begin{equation}
 R(g)-R_*
 \le \left(\sqrt{R(a)-R_*}+\sqrt{D_\Pi(a)}\right)^2,
 \qquad
 D_\Pi(a)=\E\|a(X)-\E[a(X)\mid\Pi(X)]\|^2.
 \label{eq:leaf-ar}
\end{equation}
In particular $D_\Pi(a)\le
\tfrac12\|A\|_{\mathrm{op}}^2\E[\operatorname{diam}(\Pi(X))^2]$,
where the diameter is taken over the support of $X$ in its leaf.
For a fitted leaf-constant estimate $\widehat g$ evaluated on an
independent test draw, condition on the training data. Its risk is
$R(g)+V$, with $V=\E\|\widehat g(X)-g(X)\|^2$.
Thus $D_\Pi(a)\le\epsilon^2 R(a)$ and $V\le\eta R(a)$ imply
$R(\widehat g)\le ((1+\epsilon)^2+\eta) R(a)$.
\end{proposition}

\begin{proof}
Write $P$ for conditional expectation onto the leaves. The risk
identity gives $R(g)-R_*=\|(I-P)m\|_{L^2}^2$. Since $I-P$ is an
orthogonal projection, the triangle inequality applied to
$(I-P)(m-a)+(I-P)a$ gives \eqref{eq:leaf-ar}. Given a leaf, the
variance of $a(X)$ is half the expected squared difference between two
independent draws from that leaf. Their squared forecast difference
is bounded by $\|A\|_{\mathrm{op}}^2$ times the squared diameter.
The risk identity for the leaf mean gives the additional term $V$.
For the factor bound, use $R_*\ge0$ to bound the cross term
$2\sqrt{(R(a)-R_*)D_\Pi(a)}$ by $2\epsilon R(a)$.
\end{proof}

If the conditional mean is affine, the within-leaf variation is the
approximation loss of the population tree. For example, a finite
partition incurs positive approximation loss when $Y=X$ and $X$
is uniform on an interval. Affine leaves can represent the global
fit by using its coefficients in each leaf. The factor bound applies
to direct regression and depends on both leaf resolution and
estimation error. Iterated completion also incurs error from using
earlier predictions as inputs.

\subsection{Proof of Theorem~\ref{thm:recentmass}}
\label{app:recentmass}
\label{lem:recentreturns}
Assign each of the $H$ most recent shingles to one covering set.
The largest set contains at least $\lceil H/K\rceil$ origins.
Pair its latest origin $v$ with each earlier origin $u$ in the set,
and advance both by $t-v$. The new pair consists of the query and
an origin of age $v-u$. Inherited coordinates contribute at most
$\rho$ to their distance. Theorem~\ref{thm:shinglecontinuation}(ii)
bounds the discrepancy of each new coordinate by $(L/m)\rho$, giving
distance at most $(1+SL/m)\rho=d$. The ages are distinct, and at
most $a-1$ fall below $a$. At least $g$ origins therefore qualify.
Sampling without replacement gives a miss probability at most
$(1-g/(H-1))^M$.

For one shingle, the absolute Laplace errors have exponential mean
$b$ and their sum has exponential moment $2^S$ at $1/(2b)$.
Markov's inequality and a union bound over the query and the $M$
sampled donors bound all these sums by $u$ with probability
$1-\delta$. This union bound allows overlapping shingles.
Every qualifying match then has observed cost at most $d+2u$.
A step following a donor that runs out of observations returns to
the current shingle and consumes at least $a$ leads. The qualifying
edges carry at least $(G/M)e^{-(d+2u)/\eta}$ of the incoming mass
at each such step. Completed paths keep their mass. All qualifying
paths reach a terminal within $J$ steps, proving the mass bound.
The telescoping estimate in the proof of
Theorem~\ref{thm:continuationflow} bounds their clean terminal error
by $(L/m)Jd$.

The stated cover size follows from a maximal $\rho/2$-separated
subset in the clean affine space. Its open balls of radius $\rho/4$
are disjoint and lie within a ball of radius $R+\rho/4$, giving
at most $(1+4R/\rho)^q$ centers. Each covering ball has diameter
at most $\rho$.

For a certificate based on observed distances, add $2u$ to each
observed match cost on the same event. The mass bound then uses
$d+4u$ in the exponent. A union bound over the last $H$ observation
errors bounds the terminal noise by $b\log(H/\delta')$ with
probability at least $1-\delta'$.

\subsection{History length and representation limits}

\subsubsection{History Length and Forecast Resolution}
\label{sec:forecastresolution}

History length determines the information available at the origin.
The response representation determines how much of that information
a forecast can use at each lead. Equation~\eqref{eq:lagbayesgain}
quantifies the first effect under squared loss.

\paragraph{Predictive value of a lag.}
\label{prop:lagvalue}
For a stationary finite-alphabet stream with target $Y=x_{t+1}$ and
last-$m$ history $X_m$, the optimal log loss is
$L_m=H(Y\mid X_m)$. The entropy chain rule gives
$L_m-L_{m+1}=I(Y;x_{t-m}\mid X_m)$
\citep{cover2006elements}. The loss stops decreasing after lag $k$
if the last $k$ values determine the full-past conditional law.
Conversely, if all subsequent gains vanish, every longer finite
history gives the same conditional probabilities as $X_k$, and
conditional probability convergence gives the full-past result.
For a mean-zero covariance-stationary real process with nonsingular
lag covariances, the Durbin--Levinson recursion gives
$v_{m-1}-v_m=v_{m-1}\alpha(m)^2$ for affine squared prediction risk
$v_m$ and partial autocorrelation $\alpha(m)$ \citep{brockwell1991time}.

\paragraph{History length under observation noise.}
The sinusoidal process of Proposition~\ref{prop:noisyrecurrence} also
provides an example of further predictive information after the clean
recurrence threshold. With independent Gaussian observation noise,
every finite noisy history leaves positive posterior density for the
phase vector everywhere on its torus. The next clean value varies over
that torus, so its conditional variance remains positive. The Bayes
risk for predicting $y_{t+1}$ exceeds $s^2$ for every finite history
and tends to $s^2$, since it is bounded above by the affine risk $v_m$.
Thus some longer history improves on each finite one. This explains
why the clean reconstruction threshold and the useful history length
under noise can differ.

\begin{proof}[Proof of Theorem~\ref{thm:categoricalthreshold}]
The column sum for a window $(u,b)$, over its predecessors $(a,u)$,
is $(1-\alpha)+\alpha\sum_a\one_{\{b=F(a,u)\}}=1$. Hence the
uniform law is stationary. Every next category has positive
probability, so every window reaches every other in $k$ steps,
giving irreducibility and uniqueness; the positive self-transition
also gives aperiodicity.
Under the uniform window law, the oldest coordinate is independent
and uniform given the tail. The permutation property makes $F(W_t)$
uniform when that coordinate is not observed, even if the entire
tail is observed. Averaging over any unobserved part of the tail
preserves uniformity. This proves the $1/K_{\rm alph}$ statement. With the
whole window known, \eqref{eq:categoricalchain} gives a unique modal
category of probability $1/K_{\rm alph}+\varepsilon$; the Markov property
makes older history redundant for this conditional law. The minimum
expected log loss is the entropy of the conditional distribution,
which gives the two displayed values. Under squared loss on one-hot
encodings the optimal forecast is the conditional probability vector
$p$. For $m<k$ it is uniform, with risk $1-1/K_{\rm alph}$. For $m\ge k$ its risk
is $1-\|p\|_2^2=1-\alpha^2-(1-\alpha^2)/K_{\rm alph}=(1-1/K_{\rm alph})(1-\alpha^2)$.
\end{proof}

\begin{example}[A useful lag hidden by spectral truncation]
\label{ex:paritykaf}
Take the binary specialization of
Theorem~\ref{thm:categoricalthreshold} on $\{-1,+1\}$, with $k\geq2$,
\[
 x_{t+1}=\xi_{t+1}\prod_{j=0}^{k-1}x_{t-j},
 \qquad \E\xi_t=\theta\in(0,1).
\]
The $\xi_t$ are independent signs, with mean $\theta$, independent of
earlier states. Its $k$-word history is uniform in stationarity. The conditional
mean at $k$ lags is $\theta\prod_{j=0}^{k-1}x_{t-j}$, with Bayes
risk $1-\theta^2$; at fewer than $k$ lags the Bayes risk is one.
An affine AR forecast at $k$ lags also has risk one by orthogonality
of the product to the individual signs. The next older lag supplies
linear predictive power: multiplying the two successive product
recurrences gives $x_{t+1}=\xi_{t+1}\xi_t x_{t-k}$, so a prediction
$\theta^2 x_{t-k}$ has risk $1-\theta^4$. This gain reduces the
representation error in \eqref{eq:lagriskdecomposition}, while the
Bayes risk remains $1-\theta^2$.

Consider the exact Gaussian kernel on the $k$ observed signs.
Put $a=e^{-4\gamma}$. The kernel matrix is the tensor product of $k$
copies of $\left(\begin{smallmatrix}1&a\\a&1\end{smallmatrix}\right)$.
Dividing by $2^k$ for the uniform probability measure, its eigenvectors
are the products of subsets of signs, with eigenvalue
\[
 \lambda_j=\left(\frac{1+a}{2}\right)^{k-j}
             \left(\frac{1-a}{2}\right)^j
\]
for a product of $j$ signs. These values decrease strictly with $j$.
The only predictive mode is the product of all $k$ signs, the mode
with the smallest eigenvalue. Retaining fewer than $2^k$ of the
leading population kernel modes thus yields squared risk one,
whereas the unregularized full-rank regression attains $1-\theta^2$.
This is a limitation of variance-ordered Gaussian kernel truncation,
the population counterpart of the compression used by streaming KAF.
Finite random features need not preserve these exact eigenvectors.
Trees can represent the product by partitioning the words, but still
need enough representative samples to estimate their responses.
\end{example}

Longer shingles change both the information available to streaming
KAF and the kernel whose modes it retains. For RCF they change the
geometry used to find a match. In Lorenz~'63 the complete noiseless
state already has zero Bayes risk. In the partially observed
Lorenz~'96 system, earlier measurements can supply information about
hidden coordinates (Section~\ref{sec:granger}).

\paragraph{Response bases for the three-state chain.}
For the chain in \eqref{eq:quadraticchain}, connect the ordered states
$-1,0,1$ by unit edges. Its Laplacian and three orthogonal modes are
\[
 L=\begin{pmatrix}1&-1&0\\-1&2&-1\\0&-1&1\end{pmatrix},\qquad
 \begin{array}{c|ccc}
 \text{mode}&(1,1,1)&(-1,0,1)&(1,-2,1)\\
 \text{eigenvalue}&0&1&3.
 \end{array}
\]
The conditional mean is $\theta(1,-2,1)/3$. Keeping only the constant
and the smoothest nonconstant mode loses it completely: their best
uniform-law squared-loss forecast is zero, with risk $2/3$. Including
the even mode recovers the Bayes risk
$2/3-2\theta^2/9$. In this finite path, truncation by eigenvalue
removes the predictive mode.

Let $g(s)=s^2-2/3$. The actual temporal operator satisfies
$P_\theta s=\theta g$ and $P_\theta g=0$. The geometric Laplacian's
smooth modes do not themselves describe this evolution. A temporal
operator learned in a complete three-mode basis can reproduce it.
A positive-definite Gaussian kernel on the three states or a
rank-three random-feature matrix can represent the mean. A Gaussian
process using that kernel can also recover it with increasingly
representative data. A calendar-only fit with fixed design and least-squares or
ridge coefficients is affine in the observations and has the AR
lower bound. The risk gap is $2\theta^2/9$.

\paragraph{Resolution at longer leads.}
One observation determines the entire future in this example.
The uniform accuracy of a match still deteriorates with lead.
This separates forecast resolution from uncertainty about the
underlying state.

\begin{example}[Matching resolution at long leads]
\label{ex:chebyshevblocks}
Let $U$ be uniform on $[0,1]$ and, for $t\ge0$, set
\[
 X_t=\cos(2\pi 2^t U),\qquad F(x)=2x^2-1.
\]
The uniform phase under angle doubling makes the process stationary,
and the double-angle identity gives $X_{t+1}=F(X_t)$.
This is the second Chebyshev map. Its invariant distribution and
correlation properties are classical
\citep{boyarsky2001chebyshev,yan2020chebyshev}.
For the Chebyshev polynomials $T_n(\cos\phi)=\cos(n\phi)$,
\begin{equation}
 X_{t+\ell}=F^\ell(X_t)=T_{2^\ell}(X_t),\qquad \ell\ge1.
 \label{eq:chebyshevblock}
\end{equation}
The cosine frequencies are orthogonal, so the process has mean zero,
variance $1/2$, and zero covariance at every nonzero lag. The best
affine AR predictor therefore has total squared risk $H/2$ at
horizon $H$. The exact nonlinear block response
\[
 \mathbf F_H(x)=(T_2(x),T_4(x),\ldots,T_{2^H}(x))
\]
has risk zero.

For a local analog reading, suppose the normalized nonnegative weights
$w_j(x)$ are supported on stored contexts with
$|X_j-x|\le\delta$. Read their observed $H$-step continuations as
one response block. Since $|F'(x)|\le4$ on $[-1,1]$, composition gives
$|F^\ell(v)-F^\ell(x)|\le4^\ell|v-x|$. Therefore
\begin{equation}
 \left\|\sum_jw_j(x)\mathbf F_H(X_j)-\mathbf F_H(x)\right\|_2^2
 \le \delta^2\sum_{\ell=1}^H16^\ell.
 \label{eq:chebyshevblockbound}
\end{equation}
At a fixed horizon, the bound decreases to zero as the radius
decreases. The bound certifies squared error at most $\epsilon^2$
when $\delta\le\epsilon/(\sum_{\ell=1}^H16^\ell)^{1/2}$. The
single-lead Lipschitz constant $4^\ell$ is sharp on $[-1,1]$:
$x=1$ is a fixed point of $F$ with $F'(1)=4$, so the derivative of
$F^\ell$ at $1$ is $4^\ell$. If weight $\rho$ lies outside the
radius, the per-lead error is at most
$4^\ell\delta+2\rho$, since every mark lies in $[-1,1]$.
This local bound uses exact states and recorded responses. It allows
dependent references and trees. A temporal penalty must preserve the
true response or vanish for this limit to apply to its minimizer.

\emph{Fixed response spaces.}
For $x=\cos\phi$ with $\phi\in[0,\pi]$, the reflecting angular
diffusion has modes $T_k(x)=\cos(k\phi)$ and eigenvalues $k^2$.
Under the invariant arcsine law, the lead-$h$ response is orthogonal
to the modes $0,\ldots,K$ for $K<2^h$. Their best prediction has
risk $1/2$. Keeping all frequencies through $2^H$ uses
exponentially many modes. The selected modes
$T_1,T_2,T_4,\ldots,T_{2^H}$ suffice to propagate this observable
through lead $H$.

A common response space of dimension $\ell$ incurs total squared
risk at least $(H-\ell)_+/2$. The $H$ normalized targets
$\sqrt2 T_{2^h}$ are orthonormal in the invariant law, so Bessel's
inequality bounds the sum of their squared projections onto the
common space by $\ell$. For a fixed finite-dimensional
space, its best lead-wise risk tends to $1/2$ as $h$ increases.
This covers a shared finite KAF feature space and a fixed finite
tree response basis. The state has affine dimension one, while the
number of orthogonal lead responses grows with $H$.

\end{example}

\subsubsection{Phase and frequency mismatch}
\label{sec:perioduncertainty}
\label{prop:periodanalogues}
For a sinusoidal target $f_{0,h}=B\cos(\phi_0+h\omega_0)$, let the
corresponding retained marks be
$y_{i,h}=B\cos(\phi_i+h\omega_i)+\epsilon_{i,h}$.
Write $d_i$ for the circular distance between $\phi_i$ and $\phi_0$
and $\delta_i=|\omega_i-\omega_0|$. The clean discrepancy is at most
$|B|(d_i+h\delta_i)$ because cosine is one-Lipschitz. Suppose the
mark errors have mean zero and covariance $\Sigma_h$ conditional
on the phases, frequencies, and normalized nonnegative weights
$w_i$. Jensen's inequality on the clean discrepancies and the
conditional variance of the weighted noise give
\begin{equation}
 \E\left[\left(\sum_iw_iy_{i,h}-f_{0,h}\right)^2
                     \mathrel{\big|}w,\phi,\omega\right]
 \le B^2\sum_iw_i(d_i+h\delta_i)^2+w^\top\Sigma_hw.
 \label{eq:periodanaloguerisk}
\end{equation}
Independent centered target noise adds its variance. For a median,
a strict majority of proposals with $d_i+h\delta_i\le a_h$ and
$|\epsilon_{i,h}|\le e_h$ gives absolute error at most $|B|a_h+e_h$.

If the unwrapped phase differences at both ends of an $S$-value
window are bounded by $d$, the frequency discrepancy is at most
$2d/(S-1)$. With $S>1$ the bound on the phase discrepancy at lead
$h$ is then $d(1+2h/(S-1))$. For a fixed clean target and one
frequency offset $\delta$, averaging over a common uniform
initial phase gives squared error $B^2(1-\cos(h\delta))$.

\section{Correction Calculations}
\label{app:correctorcalculations}
\subsection{Finite-budget correction on the star}

Fix a lead and a positive scale $s$, and write $u=(z-a)/s$ and
$u_i=(y_i-a)/s$. GMD1 and GMD2 apply the steps
\eqref{eq:starproximal} to $u$ from $u^0=0$ and return $a+su^K$.
With no eligible evidence or $K=0$ they keep the anchor. The budget
$\tau=K\Delta\tau$ is distinct from stream time and from the forecast
horizon, and the weights, scales and step are held fixed during each
solve. Write $E_p(u)=p^{-1}\sum_ic_i|u-u_i|^p$, the star energy
\eqref{eq:neighborstarenergy} at one lead.

\begin{proposition}[Well-defined finite-budget readings]
\label{prop:gmdsteps}
Each step of \eqref{eq:starproximal} has a unique minimizer and does
not increase $E_p$. The GMD2 step is $u^{k+1}=ru^k+(1-r)\bar u$ with
$r=(1+\Delta\tau Z)^{-1}$ and $\bar u=\sum_ic_iu_i/Z$, which gives
\eqref{eq:gmd2star}. At fixed $\Delta\tau$, as $K\to\infty$, the GMD2
iterates converge to the weighted mean (GML2) and the GMD1 iterates
converge to a weighted median, a minimizer of the GML1 objective. A
nonunique median is selected by the initialization and the update rule.
\end{proposition}

\subsubsection{Proof of Proposition~\ref{prop:gmdsteps} and the diffusion clock}
\label{app:gmdsteps}
The step objective is continuous and strictly convex, with a coercive
quadratic term, so it has a unique minimizer. Using $u^k$ as a
competitor gives
\[
 E_p(u^{k+1})+\frac{(u^{k+1}-u^k)^2}{2\Delta\tau}\leq E_p(u^k).
\]
For $p=2$, differentiation gives
$(1/\Delta\tau+Z)u^{k+1}=u^k/\Delta\tau+Z\bar u$, the stated update,
whose iterates converge geometrically to $\bar u$. For $p=1$, let
$u^\star$ minimize $E_1$. The optimality condition
$u^k-u^{k+1}\in\Delta\tau\,\partial E_1(u^{k+1})$ and monotonicity of
the subgradient give
$(u^{k+1}-u^\star)^2\leq(u^k-u^\star)^2-(u^{k+1}-u^k)^2$. The iterates
are therefore bounded and their increments vanish. By the closed graph
of the subgradient every cluster point minimizes $E_1$, and the
inequality with that cluster point as $u^\star$ forces convergence to
it. The minimizers of $E_1$ are the weighted medians of the $u_i$.

The quadratic correction has a diffusion reading. Start a walk at the
query; after an exponential time of rate $Z$ it jumps to response $i$
with probability $c_i/Z$ and stops there. Retaining the anchor until
the jump, its expected value at a deterministic time $\tau$ is
$e^{-Z\tau}a+(1-e^{-Z\tau})\mu_P$, the clamped heat flow on the star.
For an exponential time $S$ of mean $\Delta\tau$,
$\E e^{-ZS}=(1+\Delta\tau Z)^{-1}=r$. Each implicit GMD2 step thus
averages the heat flow over an independent exponential time, and $K$
steps average it over their sum. That sum has mean $K\Delta\tau=\tau$
and variance $K\Delta\tau^2$, which tends to zero as $\Delta\tau\to0$
at fixed $\tau$, and then $r^K\to e^{-Z\tau}$. The nonlinear GMD1 step
has no such linear reading.

\subsection{Robustness to response contamination}

\subsubsection{Proof of Theorem~\ref{thm:spikecorrection}}
\label{app:spikerisk}
For the absolute step, optimality gives
$z_1^k-z_1^{k+1}\in\Delta\tau\,\partial\mathcal E_1(z_1^{k+1})$, and
every subgradient of $\sum_ic_i|z-y_i|$ has magnitude at most $Z$.
Each step therefore moves at most $\Delta\tau Z$, uniformly in the mark
values, which is \eqref{eq:absoluteinferencecorrection}. Summing over
the $K$ steps gives $|z_1^K-m|\leq|a-m|+\tau Z=C$. The future
disturbance has conditional mean zero given everything that determines
$z_1^K$, so $R_1(A)=v+\E(z_1^K-m)^2\leq v+C^2$. For the quadratic step,
\eqref{eq:gmd2star} gives $z_2^K=r^Ka+(1-r^K)\sum_ic_iy_i/Z$. After
combining the copies of each timestamp, the perturbation of the
quadratic answer is exactly $A\sum_i\beta_iB_i\xi_i$ with
$\beta_i=(1-r^K)w_i$. It has mean zero and variance
$\pi A^2\sum_i\beta_i^2$, which gives \eqref{eq:spikel2risk}. Without
the signs its mean is $\pi Ag$ and its variance
$\pi(1-\pi)A^2\sum_i\beta_i^2$, which gives \eqref{eq:positivespikerisk}.
The quadratic terms grow with $A^2$, whereas \eqref{eq:spikel1bound}
does not.

\noindent Calculation for Example~\ref{ex:arspikerate}.
\begin{proof}
For $0<z-m<A$, the absolute star energy has slope $Z(1-2W)$.
Starting at $m$, its proximal steps stay there if $W\leq1/2$;
otherwise each moves by $\Delta\tau Z(2W-1)$ until reaching $m+A$.
This proves the second formula in \eqref{eq:arspikeanswers};
\eqref{eq:gmd2star} proves the first. The moments of $W$ give
\eqref{eq:arspikequadratic}. The absolute answer can move only if
$W>1/2$, whose weighted Bernoulli tail is at most
$\exp\{-2(1/2-\pi)^2/\sum_iw_i^2\}$. Also
$(2W-1)_+\leq W$, proving the configuration-wise comparison.
For equal weights, a movement requires at least
$\lfloor n/2\rfloor+1$ spikes. The first such term in the binomial
sum has positive coefficient and gives \eqref{eq:arspikeratelaw}.
\end{proof}

For noisy AR continuations, suppose all clean marks and the anchor
lie within $b$ of $m$. On the star, $W\leq1/2$ keeps every absolute
proximal iterate in $[m-b,m+b]$: outside that interval the clean
weight opposes movement at least as strongly as the bad weight.
The unconditional movement bound is $|z_1-m|\leq b+\theta$, giving
\[
 R_1\leq v+b^2+(2b\theta+\theta^2)\Prob(W>1/2).
\]
Thus the small-rate term above this noise-and-matching bound still
has order $\pi^{\lfloor n/2\rfloor+1}$ for equal weights. For a
finite-horizon AR response, bounded innovations and close contexts
give such a $b$ by the affine response's Lipschitz bound.

\subsubsection{Contamination-rate separation on an AR signal}
\begin{example}[The spike-rate law on an AR signal]
\label{ex:arspikerate}
Take the harmonic AR(2) signal of Appendix~\ref{app:impulsecalculations}(a) with
$\omega=2\pi/P$, $P\geq3$. Equal-phase contexts have the same clean
continuation $m$ at a chosen lead. On the pooled neighbor star, let
these $n$ distinct timestamps have weights $c_i>0$, with
$Z=\sum_i c_i$, $w_i=c_i/Z$, and
$n_{\rm eff}=1/\sum_iw_i^2$. Set the anchor to $m$ and inject positive
spikes $AB_i$ at rate $0<\pi<1/2$. Define
$W=\sum_iw_iB_i$, $\theta=K\Delta\tau Z$, and
$\alpha=1-(1+\Delta\tau Z)^{-K}$. The two answers are exactly
\begin{equation}
 z_2-m=\alpha A W,\qquad
 z_1-m=\min\{A,\theta(2W-1)_+\}.
 \label{eq:arspikeanswers}
\end{equation}
Consequently,
\begin{align}
 R_2^+(A)&=\alpha^2 A^2
          \left(\pi^2+\frac{\pi(1-\pi)}{n_{\rm eff}}\right),
          \label{eq:arspikequadratic}\\
 R_1^+(A)&\leq\theta^2
       \exp\{-2n_{\rm eff}(1/2-\pi)^2\}.
          \label{eq:arspikeabsolute}
\end{align}
If $A\geq\theta/\alpha$, the absolute answer has no greater squared
error for \emph{every} spike configuration. With equal weights and
$A\geq\theta$, as $\pi\downarrow0$,
\begin{equation}
 R_1^+(A)=\Theta\!\left(\theta^2
                    \pi^{\lfloor n/2\rfloor+1}\right),\qquad
 R_2^+(A)=\frac{\alpha^2 A^2}{n}\pi+O(\pi^2).
 \label{eq:arspikeratelaw}
\end{equation}
\end{example}
See Appendix~\ref{app:spikerisk} for the calculation.

With clean marks and anchor within
a fixed noise-and-matching radius of $m$, the majority-tail bound
still controls the additional contamination term
(Appendix~\ref{app:spikerisk}). For a block, sum its lead-wise
risks; independence between leads is unnecessary. At each lead,
count unique response timestamps, not their appearances across trees.
Contamination of the anchor can reverse the comparison: with all star
marks equal to $m$ and anchor $m+A$, the remaining errors are
$(A-\theta)_+$ for GMD1 and $(1-\alpha)A$ for GMD2. Quadratic
correction is better for sufficiently large $A$. Bounded force
protects against bad evidence; it also limits repair of a bad anchor.

\subsection{Response overlap and calibration}

\subsubsection{Overlap and Calibration}
\label{sec:forecastcalibration}
\label{sec:issuedevaluation}

\paragraph{Shared observations and uncertainty.}
We distinguish the dispersion of the continuations, the uncertainty
in an estimated response, and the error of an issued forecast. For
each tree with $a_T>0$, let $\sigma_T^2=v_T/a_T-\mu_T^2$ and
$\gamma_T=\alpha_Ta_T/Z$. The cached spread of the pooled marks is
\begin{equation}
 \sum_T\gamma_T\sigma_T^2+\sum_T\gamma_T(\mu_T-\mu_P)^2.
 \label{eq:probespreadparts}
\end{equation}
This is the within- and between-tree decomposition of the variance
of a mixture, not the variance of the estimated mean.

For a fixed lead, let $w_{Ti}$ be the normalized response weight
of record $i$ in tree $T$, zero outside its reference set (for GML2,
$w_{Ti}=k_T^{\rm pass}(q,i)e^{-U_i}/a_T$ on eligible records).
Combine all appearances of the same response timestamp. Define the
overlap matrix $O$ on the active trees by
\begin{equation}
 O_{TT'}=\sum_i w_{Ti}w_{T'i}.
 \label{eq:sampleoverlap}
\end{equation}
Condition on the clean responses $f_i$ and the weights. If
$y_i=f_i+\epsilon_i$, with independent centered errors of variance
$\sigma^2$ under this conditioning, expanding the weighted
noise sums gives
$\operatorname{Cov}_\epsilon(\mu_T,\mu_{T'})=\sigma^2O_{TT'}$.
The noise variance of the ensemble mean with fixed averaging weights
$\gamma$ is $\sigma^2\gamma^\top O\gamma$; for the partition weights
this is $\sigma^2/n_{\rm eff}$ of Definition~\ref{def:pooledevidence}.
For a uniform mean of $N>1$ active trees, let $\bar O$ and
$\bar O_{\rm d}$ be the average of all entries and the average of
the diagonal entries, respectively. Then
\begin{equation}
 \operatorname{Var}_\epsilon(\bar\mu)=\sigma^2\bar O,
 \qquad
 \left.\E_\epsilon S_{\rm trees}^2\right|_{\rm noise}
     =\frac{\sigma^2N}{N-1}(\bar O_{\rm d}-\bar O),
 \label{eq:overlapanddisagreement}
\end{equation}
where $S_{\rm trees}^2=(N-1)^{-1}\sum_T(\mu_T-\bar\mu)^2$ and the
second expression is its noise contribution. Thus, if the $N$ trees
share the same weighted records, they have no noise-induced
disagreement but their estimates still contain observation noise.
With only $n$ distinct response timestamps, $\bar O\geq1/n$ by
Cauchy--Schwarz. More trees alone cannot remove this fixed-data noise
floor. For correlated mark errors, replace $\sigma^2O_{TT'}$ by
$w_T^\top\Sigma w_{T'}$ for their conditional covariance $\Sigma$.

Any tree-based reading exposing the record identities and its linear
response weights can supply this overlap calculation, including other
tree-kernel averages and linear error calibrators. For a nonlinear
reading such as the IMC median, shared selected records are still
diagnostic of dependence, but the covariance identity does not apply
to the median. The identity-aware weights are not recoverable from
marginal cached moments alone. One can accumulate them by sequence
index at a forecast origin. The two quantities
$\gamma^\top O\gamma=\sum_i(\sum_T\gamma_Tw_{Ti})^2$ and
$\sum_T\gamma_T^2 O_{TT}$ give the total and diagonal contributions;
they require only one scan of weighted record occurrences and
per-index accumulators, not the full overlap matrix. Their cost
and usefulness as calibration descriptors must
be assessed separately from the cached forecast computation. Nor
does any such diagnostic by itself determine coverage: response
dependence, score-based selection, model bias, and the disturbance
in the future target matter.

\paragraph{Calibration with issued errors.}
The interface evaluates the raw point that was actually produced,
including correction, after inverse transformations. At each lead
store the component forecasts, raw point $\widehat y_{t,h}$,
issued interval and origin-time descriptors. For comparisons use
common forecast origins and the loss
\[
 L_{t,H}=\sum_{h=1}^H(\widehat y_{t,h}-y_{t+h})^2.
\]
Clean-target and observed-target errors answer different questions
in contamination experiments. Only matured errors train subsequent
policies. An optional calibration wrapper uses the signed residual
$r_{t,h}=(y_{t+h}-\widehat y_{t,h})/s_{t,h}$ with a positive scale
$s_{t,h}$ fixed at issuance. If $\psi_{t,h}$ is its stored descriptor
and $\widehat q_u(\psi)$ the fitted residual quantile, the interval is
\begin{equation}
 I_{t,h}=\widehat y_{t,h}+s_{t,h}
   [\widehat q_{\alpha/2}(\psi_{t,h}),
    \widehat q_{1-\alpha/2}(\psi_{t,h})].
 \label{eq:conditionalcalibration}
\end{equation}
Train on those stored descriptors when the outcomes mature.
The descriptor may contain the EnergyCast support or spread, but
internal field variances do not replace calibration against realized
errors. Adaptive conformal and conditional residual predictions give
precedents \citep{gibbs2021adaptive,xu2023sequential};
coverage depends on their respective assumptions and feedback rules.
For joint coverage, block residuals mature at $t+H$
\citep{xu2024ellipsoidal}.

The measured RCFCaster error handler discounts positive and negative
raw errors, optionally uses a separate error forest, and adjusts
range widths using hit rate \citep{rcfcode}. The raw-error comparisons
keep each strategy's issued predictions and its own error estimator;
the quantile handler keeps recent raw errors per lead and coordinate,
optionally normalized by a stored scale or omitting flagged actuals
from fitting. A published location shift does not feed back into
the raw errors. The conditional wrapper is a general interface, not an
added forecasting stage in those measurements.

\section{Several Series and Granger Causality}
\label{sec:granger}

A joint shingle can carry future marks of any target series. Comparing
joint and source-withheld contexts suggests a Granger reading, but
minimum-score imputation selects a source history rather than averaging
over its conditional law. A masked probe must implement the latter.
The following results delimit this prospective use.

With $d$ series, a shingle contains blocks of lags, and the shift
acts blockwise. A source $x$ Granger-causes a target $y$, relative
to other observed series $z$, when its past improves prediction
beyond the pasts of $y$ and $z$ \citep{granger1969investigating}.
In log loss the improvement is conditional transfer entropy
$I(y_{t+1};X_m\mid Y_m,Z_m)$ \citep{schreiber2000measuring}.
For linear prediction it is measured by
$\log(v_{\rm restricted}/v_{\rm full})$ \citep{geweke1982measurement},
which for jointly Gaussian series is twice transfer entropy in nats
\citep{barnett2009granger}. Joint categorical causes and deterministic
reconstruction show two limits of pairwise or linear comparisons.

\subsection{Joint Categorical Causes}
Let $q\geq2$ source series $u^{(1)},\ldots,u^{(q)}$ be independent,
with independent uniform values in $\mathcal A=\{0,\ldots,L-1\}$,
$L\geq2$. Choose a finite set $T$ of source--lag pairs $(i,\ell)$,
using every source, and coefficients $a_{i\ell}$ invertible modulo
$L$. Put
\[
 F_t=\sum_{(i,\ell)\in T}a_{i\ell}u^{(i)}_{t-\ell}\pmod L,
 \qquad
 \Prob(y_{t+1}=b\mid\hbox{source pasts})
      =\frac{1-\alpha}{L}+\alpha\one_{\{b=F_t\}},
 \quad 0<\alpha<1,
\]
with fresh conditional randomness at each time.

\begin{theorem}[Joint causes hide from pairwise and linear tests]
\label{thm:jointcause}
Given all source pasts, the best categorical prediction is $F_t$,
with accuracy $(1+(L-1)\alpha)/L$. Every predictor using the target's
entire past and all sources except any one has accuracy exactly
$1/L$. Moreover, the best affine vector predictor from the one-hot
encodings of any finite set of individual past values is the uniform
probability vector. Its Brier risk is $1-1/L$, whereas the full
conditional probability vector has risk
$(1-1/L)(1-\alpha^2)$.
\end{theorem}
\begin{proof}
The first assertion follows from the conditional law. For an omitted
source $i$, let $\ell_i$ be its least lag in $T$. Its value at
$t-\ell_i$ is independent and uniform, and no $y_s$ with $s\leq t$
has used it. Its coefficient is invertible, so averaging over this
value makes $F_t$, and hence $y_{t+1}$, uniform even after conditioning
on all other available information. This proves the missing-source
claim. It also makes the centered indicator of $y_{t+1}$ orthogonal
to each individual past source indicator: another source remains
unseen. Target-past indicators are likewise orthogonal. Therefore
every linear combination of those indicators has zero covariance
with the centered response vector, and the constant uniform vector
minimizes squared loss in that class. Finally the conditional vector
differs from uniform by $\alpha(e_{F_t}-\one/L)$, whose squared norm
is $\alpha^2(1-1/L)$. Conditional-mean orthogonality gives the risks.
\end{proof}

Each source matters jointly but is invisible to a pairwise test.
A tree must still resolve the relevant combinations and estimate
their class masses.

\subsection{Deterministic Causes}
Granger's notion assumes that a cause carries information the effect's
own past lacks. In a deterministic system the effect's past can encode
its cause, and then the notion is empty \citep{sugihara2012detecting}.
The Lorenz systems of the streaming KAF benchmark
\citep{giannakis2023streaming} show the two sides. One coordinate of
Lorenz '63 completes the state from three of its values; the slow
coordinates of two-scale Lorenz '96 do not close on themselves, and
recover the full state from nine snapshots only generically.

Lorenz '63 is $\dot x=\sigma_{\rm L}(y-x)$,
$\dot y=x(\rho_{\rm L}-z)-y$, $\dot z=xy-\beta_{\rm L}z$; the shifted
coordinates of the benchmark replace $z$ by $z-\rho_{\rm L}$, which removes
$\rho_{\rm L}$ from the second identity below.

\begin{proposition}[One coordinate completes Lorenz '63]
\label{prop:lorenz63}
Along every solution,
\[
 y=x+\frac{\dot x}{\sigma_{\rm L}},\qquad
 z=\rho_{\rm L}-\frac{x+(1+\sigma_{\rm L}^{-1})\dot x+\sigma_{\rm L}^{-1}\ddot x}{x}
 \quad(x\neq0).
\]
Let $K$ be a compact set of states on which $|x|\geq x_0>0$. There is
$\delta_0>0$ such that for $0<\delta\leq\delta_0$ every state of $K$ has
a neighbourhood on which the map from the state at time $t$ to the
samples $x(t),x(t-\delta),x(t-2\delta)$ is a diffeomorphism onto its
image. On such a neighbourhood the clean future of every coordinate is
a function of those three samples, so the pasts of $y$ and $z$ change
no forecast of $x$ made from them.
\end{proposition}
\begin{proof}
The first identity is the $x$ equation. Differentiating it,
$\ddot x=\sigma_{\rm L}(\dot y-\dot x)$, so
$\dot y=\dot x+\ddot x/\sigma_{\rm L}$, and the $y$ equation gives
$x(\rho_{\rm L}-z)=\dot y+y=x+(1+\sigma_{\rm L}^{-1})\dot x
+\sigma_{\rm L}^{-1}\ddot x$. The derivative of $(x,\dot x,\ddot x)$
with respect to $(x,y,z)$ has determinant $-\sigma_{\rm L}^2x$, bounded
away from zero on $K$. The vector field is polynomial, so the scaled
backward differences $x(t)$, $(x(t)-x(t-\delta))/\delta$ and
$(x(t)-2x(t-\delta)+x(t-2\delta))/\delta^2$ converge to
$(x,\dot x,\ddot x)$ as $\delta\to0$ together with their derivatives in
the state, uniformly on $K$. For small $\delta$ their Jacobian is
therefore invertible on $K$, and the inverse function theorem gives the
local diffeomorphism; the samples are an invertible linear transform of
the scaled differences. The future of the flow is a function of its
state, hence of the samples on the neighbourhood.
\end{proof}

The proposition gives local recovery. Under the hypotheses of
generic delay-embedding results, more than twice the attractor's
box-counting dimension is a sufficient number of delays
\citep{takens1981detecting,sauer1991embedology}. The fixed $x$ observation
and sampling interval here require a separate argument for global
injectivity.

The benchmark's two-scale Lorenz '96 has $K=9$ slow variables $X_k$,
$k=0,\ldots,K-1$, and $J=8$ fast variables $Z_{j,k}$, $j=0,\ldots,J-1$,
for each, with $k$ cyclic and the fast variables on one ring,
$Z_{j+J,k}=Z_{j,k+1}$:
\[
 \begin{aligned}
 \dot X_k&=-X_{k-1}(X_{k-2}-X_{k+1})-X_k+F+\frac{h_x}{J}\sum_{j}Z_{j,k},\\
 \dot Z_{j,k}&=\frac{1}{\varepsilon}\bigl(-Z_{j+1,k}(Z_{j+2,k}-Z_{j-1,k})-Z_{j,k}+h_yX_k\bigr).
 \end{aligned}
\]
with $\varepsilon=1/128$, $h_x=-0.8$ and $h_y=1$.

\begin{proposition}[The slow coordinates do not close]
\label{prop:l96closure}
Let one state have $Z=0$, and another the same $X$ with $Z_{1,k}=a$,
$Z_{2,k}=-a$ in one block $k$, $a\neq0$, and every other fast value
zero. The two states have the same $X$ and $\dot X$, and $\ddot X_k$
differs between them by $h_xa^2/(J\varepsilon)=-12.8\,a^2$. No function
of $(X,\dot X)$ therefore determines the slow future.
\end{proposition}
\begin{proof}
The block sums of $Z$ agree, so $\dot X$ agree. In
$\ddot X_k=\sum_i(\partial\dot X_k/\partial X_i)\dot X_i
+(h_x/J)\sum_j\dot Z_{j,k}$ the first term agrees. In $\sum_j\dot Z_{j,k}$
the linear terms agree, and of the quadratic terms
$-Z_{j+1,k}(Z_{j+2,k}-Z_{j-1,k})$ only $j=0$ is nonzero, equal to
$-a(-a-0)=a^2$. The two slow trajectories agree to first order and
differ at second, so they differ for all small positive times.
\end{proof}

This concerns the equations: whether an attractor's invariant measure
puts such states together at the same observed history is a separate
question.

\begin{proposition}[Nine slow snapshots recover the state generically]
\label{prop:l96recovery}
Define the map $\mathcal J$ into $\R^{81}$ by
\[
 \mathcal J(s)=(X,\dot X,\ldots,X^{(8)}/8!)(s).
\]
It gives the slow coordinates and their first eight time derivatives
at the state $s$, with the $n$th derivative divided by $n!$. For $F=5$, $6.9$ and $10$, $\det D\mathcal J$ is
a nonzero polynomial in $s$, so $D\mathcal J$ is invertible off a
proper algebraic subset of $\R^{81}$. At every state $s_0$ off it there
is $\delta_0>0$ such that for $0<\delta\leq\delta_0$ the map
$s\mapsto(X(\Phi^{-j\delta}s))_{j=0}^{8}$ is a diffeomorphism from a
neighbourhood of $s_0$ onto its image.
\end{proposition}
\begin{proof}
The vector field is polynomial, so each $X^{(n)}$ is a polynomial in
$s$, and so is $\det D\mathcal J$. Its value at an integer point is
computed exactly modulo a prime not dividing the denominators of $F$,
$h_x/J$ and $1/\varepsilon$; a nonzero residue shows that the polynomial
is not zero. With $X_k$ and $Z_{j,k}$ at places $k$ and $9+9j+k$, counted from
$0$, at
$s=(1,2,\ldots,81)$ the residues modulo $1009$ are $197$, $409$ and
$665$ for $F=5$, $6.9$ and $10$. By Taylor's theorem
$X(\Phi^{-j\delta}s)=\sum_{n=0}^{8}(-j\delta)^nX^{(n)}(s)/n!+R_j(s,\delta)$
with $R_j$ and its derivative in $s$ of order $\delta^9$ near $s_0$.
The samples are therefore $(V\otimes I_9)D_\delta\mathcal J(s)+R(s,\delta)$,
with $V_{jn}=(-j)^n$ an invertible Vandermonde matrix and
$D_\delta=\operatorname{diag}(\delta^n)\otimes I_9$. Multiplied by
$D_\delta^{-1}(V\otimes I_9)^{-1}$ they are $\mathcal J(s)+O(\delta)$
together with the derivative, which is invertible near $s_0$ for small
$\delta$; the inverse function theorem applies.
\end{proof}

Recovery in exact arithmetic says nothing about its conditioning. At
one state on each attractor we computed the singular values of the
derivative of the sampled map at the benchmark's spacing $0.01$. For
Lorenz '63 from $3$, $5$ and $8$ samples of $x$, at $x=13.8$, the
largest is $290$, $78$ and $27$ times the smallest. For two-scale
Lorenz '96 from nine slow snapshots the ratio is about $10^{10}$ at each
forcing. These pointwise ratios describe the relative sensitivity
of state reconstruction in the chosen coordinates. The absolute
Euclidean sensitivity of the local inverse is the reciprocal of the
smallest singular value. The sensitivity of a forecast also depends
on which coordinates and lead it predicts. Equation~\eqref{eq:shortleadquadratic}
gives a short-lead error bound directly in the observed coordinate.

For a forest this is completion with the source's block missing. Where
the delay map of the observed block is bi-Lipschitz, its shingles lie
in a manifold of the state's dimension, and the nonlinear localization
theorem applies with the chart's constants
(Example~\ref{ex:lorenzlocalization}): extra coordinates of the same
state add no dimension, while an unrelated random series with a
continuous law adds $S$. With observation noise, any extra predictive
information must be assessed under the observed conditional law; the
clean reconstruction argument alone does not determine it.
Section~\ref{sec:lorenz} measures the forecasters on these systems.

\bibliography{anisotropic_full}

\begin{thebibliography}{62}
\providecommand{\natexlab}[1]{#1}
\providecommand{\url}[1]{\texttt{#1}}
\expandafter\ifx\csname urlstyle\endcsname\relax
  \providecommand{\doi}[1]{doi: #1}\else
  \providecommand{\doi}{doi: \begingroup \urlstyle{rm}\Url}\fi

\bibitem[Alain and Bengio(2014)]{alain2014regularized}
Guillaume Alain and Yoshua Bengio.
\newblock What regularized auto-encoders learn from the data-generating
  distribution.
\newblock \emph{Journal of Machine Learning Research}, 15\penalty0
  (110):\penalty0 3743--3773, 2014.
\newblock URL \url{https://jmlr.org/papers/v15/alain14a.html}.

\bibitem[Alexander and Giannakis(2020)]{alexander2020operator}
Romeo Alexander and Dimitrios Giannakis.
\newblock Operator-theoretic framework for forecasting nonlinear time series
  with kernel analog techniques.
\newblock \emph{Physica D: Nonlinear Phenomena}, 409:\penalty0 132520, 2020.
\newblock URL \url{https://arxiv.org/abs/1906.00464}.

\bibitem[{Amazon Web Services}()]{awsrcfcode}
{Amazon Web Services}.
\newblock Random cut forest by {AWS}.
\newblock \url{https://github.com/aws/random-cut-forest-by-aws}.
\newblock Software repository; accessed November 24, 2026.

\bibitem[Baek et~al.(2025)Baek, Park, Park, Oh, and Kim]{baek2025stitching}
Seungho Baek, Taegeon Park, Jongchan Park, Seungjun Oh, and Yusung Kim.
\newblock Graph-assisted stitching for offline hierarchical reinforcement
  learning.
\newblock In \emph{Proceedings of the 42nd International Conference on Machine
  Learning}, volume 267 of \emph{Proceedings of Machine Learning Research},
  pages 2391--2408, 2025.

\bibitem[Bao et~al.(2017)Bao, Yue, and Rao]{bao2017deep}
Wei Bao, Jun Yue, and Yulei Rao.
\newblock A deep learning framework for financial time series using stacked
  autoencoders and long-short term memory.
\newblock \emph{PLOS ONE}, 12\penalty0 (7):\penalty0 e0180944, 2017.
\newblock \doi{10.1371/journal.pone.0180944}.
\newblock URL
  \url{https://journals.plos.org/plosone/article?id=10.1371/journal.pone.0180944}.

\bibitem[Barnett et~al.(2009)Barnett, Barrett, and Seth]{barnett2009granger}
Lionel Barnett, Adam~B. Barrett, and Anil~K. Seth.
\newblock Granger causality and transfer entropy are equivalent for {G}aussian
  variables.
\newblock \emph{Physical Review Letters}, 103\penalty0 (23):\penalty0 238701,
  2009.

\bibitem[Bates and Granger(1969)]{bates1969combination}
J.~M. Bates and C.~W.~J. Granger.
\newblock The combination of forecasts.
\newblock \emph{Operational Research Quarterly}, 20\penalty0 (4):\penalty0
  451--468, 1969.
\newblock \doi{10.1057/jors.1969.103}.

\bibitem[Berry et~al.(2015)Berry, Giannakis, and
  Harlim]{berry2015nonparametric}
Tyrus Berry, Dimitrios Giannakis, and John Harlim.
\newblock Nonparametric forecasting of low-dimensional dynamical systems.
\newblock \emph{Physical Review E}, 91\penalty0 (3):\penalty0 032915, 2015.
\newblock \doi{10.1103/PhysRevE.91.032915}.

\bibitem[Box et~al.(2015)Box, Jenkins, Reinsel, and Ljung]{box2015time}
George E.~P. Box, Gwilym~M. Jenkins, Gregory~C. Reinsel, and Greta~M. Ljung.
\newblock \emph{Time Series Analysis: Forecasting and Control}.
\newblock Wiley, Hoboken, NJ, 5th edition, 2015.

\bibitem[Boyarsky and G{\'o}ra(2001)]{boyarsky2001chebyshev}
Abraham Boyarsky and Pawe{\l} G{\'o}ra.
\newblock Invariant measures for {Chebyshev} maps.
\newblock \emph{Journal of Applied Mathematics and Stochastic Analysis},
  14\penalty0 (3):\penalty0 257--264, 2001.
\newblock \doi{10.1155/S1048953301000211}.

\bibitem[Brier(1950)]{brier1950verification}
Glenn~W. Brier.
\newblock Verification of forecasts expressed in terms of probability.
\newblock \emph{Monthly Weather Review}, 78\penalty0 (1):\penalty0 1--3, 1950.
\newblock \doi{10.1175/1520-0493(1950)078<0001:VOFEIT>2.0.CO;2}.

\bibitem[Brockwell and Davis(1991)]{brockwell1991time}
Peter~J. Brockwell and Richard~A. Davis.
\newblock \emph{Time Series: Theory and Methods}.
\newblock Springer, 2nd edition, 1991.

\bibitem[Brusokas et~al.(2025)Brusokas, Tirupathi, Zhang, and
  Pedersen]{brusokas2025timeenergy}
Jonas Brusokas, Seshu Tirupathi, Dalin Zhang, and Torben~Bach Pedersen.
\newblock The time-energy model: Selective time-series forecasting using
  energy-based models.
\newblock \emph{Transactions on Machine Learning Research}, 2025.
\newblock URL \url{https://openreview.net/forum?id=iHYCdTAOqF}.

\bibitem[Chevillon(2007)]{chevillon2007direct}
Guillaume Chevillon.
\newblock Direct multi-step estimation and forecasting.
\newblock \emph{Journal of Economic Surveys}, 21\penalty0 (4):\penalty0
  746--785, 2007.
\newblock \doi{10.1111/j.1467-6419.2007.00518.x}.

\bibitem[Cover and Thomas(2006)]{cover2006elements}
Thomas~M. Cover and Joy~A. Thomas.
\newblock \emph{Elements of Information Theory}.
\newblock Wiley, 2nd edition, 2006.

\bibitem[Dai and Du(2026)]{dai2026energy}
Bo~Dai and Yilun Du.
\newblock An energy-based perspective on machine learning.
\newblock \emph{arXiv preprint arXiv:2611.14383}, 2026.
\newblock URL \url{https://arxiv.org/abs/2611.14383}.

\bibitem[Dasgupta and Freund(2008)]{dasgupta2008random}
Sanjoy Dasgupta and Yoav Freund.
\newblock Random projection trees and low dimensional manifolds.
\newblock In \emph{Proceedings of the 40th Annual ACM Symposium on Theory of
  Computing}, pages 537--546, 2008.
\newblock \doi{10.1145/1374376.1374452}.
\newblock URL \url{https://cseweb.ucsd.edu/~yfreund/papers/rptree-tr.pdf}.

\bibitem[Doyle and Snell(1984)]{doyle1984random}
Peter~G. Doyle and J.~Laurie Snell.
\newblock \emph{Random Walks and Electric Networks}, volume~22 of \emph{Carus
  Mathematical Monographs}.
\newblock Mathematical Association of America, 1984.
\newblock URL \url{https://arxiv.org/abs/math/0001057}.

\bibitem[Friedberg et~al.(2021)Friedberg, Tibshirani, Athey, and
  Wager]{friedberg2021locallinear}
Rina Friedberg, Julie Tibshirani, Susan Athey, and Stefan Wager.
\newblock Local linear forests.
\newblock \emph{Journal of Computational and Graphical Statistics}, 30\penalty0
  (2):\penalty0 503--517, 2021.
\newblock \doi{10.1080/10618600.2020.1831930}.

\bibitem[Geweke(1982)]{geweke1982measurement}
John Geweke.
\newblock Measurement of linear dependence and feedback between multiple time
  series.
\newblock \emph{Journal of the American Statistical Association}, 77\penalty0
  (378):\penalty0 304--313, 1982.

\bibitem[Giannakis et~al.(2023)Giannakis, Henriksen, Tropp, and
  Ward]{giannakis2023streaming}
Dimitrios Giannakis, Amelia Henriksen, Joel~A. Tropp, and Rachel Ward.
\newblock Learning to forecast dynamical systems from streaming data.
\newblock \emph{SIAM Journal on Applied Dynamical Systems}, 22\penalty0
  (2):\penalty0 527--558, 2023.
\newblock \doi{10.1137/21M144983X}.

\bibitem[Gibbs and Cand{\`e}s(2021)]{gibbs2021adaptive}
Isaac Gibbs and Emmanuel Cand{\`e}s.
\newblock Adaptive conformal inference under distribution shift.
\newblock In \emph{Advances in Neural Information Processing Systems},
  volume~34, 2021.
\newblock URL
  \url{https://proceedings.neurips.cc/paper/2021/hash/0d441de75945e5acbc865406fc9a2559-Abstract.html}.

\bibitem[Gneiting and Raftery(2007)]{gneiting2007strictly}
Tilmann Gneiting and Adrian~E. Raftery.
\newblock Strictly proper scoring rules, prediction, and estimation.
\newblock \emph{Journal of the American Statistical Association}, 102\penalty0
  (477):\penalty0 359--378, 2007.
\newblock \doi{10.1198/016214506000001437}.
\newblock URL
  \url{https://sites.stat.washington.edu/raftery/Research/PDF/Gneiting2007jasa.pdf}.

\bibitem[Granger(1969)]{granger1969investigating}
C.~W.~J. Granger.
\newblock Investigating causal relations by econometric models and
  cross-spectral methods.
\newblock \emph{Econometrica}, 37\penalty0 (3):\penalty0 424--438, 1969.

\bibitem[Guha(2026)]{companion2026anisotropic}
Sudipto Guha.
\newblock Random cut forests, games and diffusion over approximately nested
  anisotropic local geometry.
\newblock arXiv:2611.19548, 2026.
\newblock URL \url{https://arxiv.org/abs/2611.19548}.

\bibitem[Guha and Tokle(2019)]{guha2019rcfblog}
Sudipto Guha and Joshua Tokle.
\newblock Random cut forests.
\newblock OpenSearch Blog; first posted on the Open Distro for Elasticsearch
  blog, 26 November 2019.
  \url{https://opensearch.org/blog/random-cut-forests/}, 2019.

\bibitem[Guha et~al.(2016)Guha, Mishra, Roy, and Schrijvers]{guha2016rrcf}
Sudipto Guha, Nina Mishra, Gourav Roy, and Okke Schrijvers.
\newblock Robust random cut forest based anomaly detection on streams.
\newblock In \emph{Proceedings of the 33rd International Conference on Machine
  Learning}, volume~48 of \emph{Proceedings of Machine Learning Research},
  pages 2712--2721, 2016.
\newblock URL \url{https://proceedings.mlr.press/v48/guha16.html}.

\bibitem[Hyndman et~al.(2008)Hyndman, Koehler, Ord, and
  Snyder]{hyndman2008forecasting}
Rob~J. Hyndman, Anne~B. Koehler, J.~Keith Ord, and Ralph~D. Snyder.
\newblock \emph{Forecasting with Exponential Smoothing: The State Space
  Approach}.
\newblock Springer Series in Statistics. Springer, Berlin, 2008.
\newblock \doi{10.1007/978-3-540-71918-2}.

\bibitem[Jung and Vesselinova(2019)]{jung2019network}
Alexander Jung and Natalia Vesselinova.
\newblock Analysis of network lasso for semi-supervised regression.
\newblock In \emph{Proceedings of the 22nd International Conference on
  Artificial Intelligence and Statistics}, volume~89 of \emph{Proceedings of
  Machine Learning Research}, pages 380--387, 2019.

\bibitem[Kim and Scott(2012)]{kim2012robust}
JooSeuk Kim and Clayton~D. Scott.
\newblock Robust kernel density estimation.
\newblock \emph{Journal of Machine Learning Research}, 13\penalty0
  (82):\penalty0 2529--2565, 2012.

\bibitem[Koenker and Bassett(1978)]{koenker1978regression}
Roger Koenker and Gilbert Bassett, Jr.
\newblock Regression quantiles.
\newblock \emph{Econometrica}, 46\penalty0 (1):\penalty0 33--50, 1978.
\newblock \doi{10.2307/1913643}.

\bibitem[LeCun et~al.(2007)LeCun, Chopra, Hadsell, Ranzato, and
  Huang]{lecun2006tutorial}
Yann LeCun, Sumit Chopra, Raia Hadsell, Marc'Aurelio Ranzato, and Fu~Jie Huang.
\newblock A tutorial on energy-based learning.
\newblock In G{\"o}khan Bak{\i}r, Thomas Hofmann, Bernhard Sch{\"o}lkopf,
  Alexander~J. Smola, Ben Taskar, and S.~V.~N. Vishwanathan, editors,
  \emph{Predicting Structured Data}. MIT Press, 2007.

\bibitem[Li and Blomberg(2025)]{li2025missing}
Kaituo Li and Patrik Blomberg.
\newblock A customer impact journey: When no data is still important data.
\newblock OpenSearch Blog, December 2025.
\newblock URL
  \url{https://opensearch.org/blog/a-customer-impact-journey-when-no-data-is-still-important-data/}.

\bibitem[Li et~al.(2018)Li, Yu, Shahabi, and Liu]{li2018diffusion}
Yaguang Li, Rose Yu, Cyrus Shahabi, and Yan Liu.
\newblock Diffusion convolutional recurrent neural network: Data-driven traffic
  forecasting.
\newblock In \emph{International Conference on Learning Representations}, 2018.
\newblock URL \url{https://arxiv.org/abs/1707.01926}.

\bibitem[Lorenz(1969)]{lorenz1969atmospheric}
Edward~N. Lorenz.
\newblock Atmospheric predictability as revealed by naturally occurring
  analogues.
\newblock \emph{Journal of the Atmospheric Sciences}, 26\penalty0 (4):\penalty0
  636--646, 1969.

\bibitem[Marcellino et~al.(2006)Marcellino, Stock, and
  Watson]{marcellino2006comparison}
Massimiliano Marcellino, James~H. Stock, and Mark~W. Watson.
\newblock A comparison of direct and iterated multistep {AR} methods for
  forecasting macroeconomic time series.
\newblock \emph{Journal of Econometrics}, 135\penalty0 (1--2):\penalty0
  499--526, 2006.
\newblock \doi{10.1016/j.jeconom.2005.07.020}.

\bibitem[{OpenSearch Project}(2026)]{opensearchforecast}
{OpenSearch Project}.
\newblock {OpenSearch} documentation: Forecasting.
\newblock
  \url{https://docs.opensearch.org/latest/observing-your-data/forecast/index/},
  2026.

\bibitem[Parikh and Boyd(2014)]{parikh2014proximal}
Neal Parikh and Stephen Boyd.
\newblock Proximal algorithms.
\newblock \emph{Foundations and Trends in Optimization}, 1\penalty0
  (3):\penalty0 127--239, 2014.
\newblock \doi{10.1561/2400000003}.

\bibitem[Platzer et~al.(2021)Platzer, Yiou, Naveau, Tandeo, Zhen, Ailliot, and
  Filipot]{platzer2021analog}
Pascal Platzer, Pascal Yiou, Philippe Naveau, Pierre Tandeo, Yi~Zhen, Pierre
  Ailliot, and Jean-Fran{\c c}ois Filipot.
\newblock Using local dynamics to explain analog forecasting of chaotic
  systems.
\newblock \emph{Journal of the Atmospheric Sciences}, 78\penalty0 (7):\penalty0
  2117--2133, 2021.
\newblock \doi{10.1175/JAS-D-20-0204.1}.

\bibitem[Rahimi and Recht(2007)]{rahimi2007random}
Ali Rahimi and Benjamin Recht.
\newblock Random features for large-scale kernel machines.
\newblock In \emph{Advances in Neural Information Processing Systems},
  volume~20, 2007.
\newblock URL
  \url{https://proceedings.neurips.cc/paper_files/paper/2007/file/013a006f03dbc5392effeb8f18fda755-Paper.pdf}.

\bibitem[Rasmussen and Williams(2006)]{rasmussen2006gaussian}
Carl~Edward Rasmussen and Christopher K.~I. Williams.
\newblock \emph{Gaussian Processes for Machine Learning}.
\newblock MIT Press, Cambridge, MA, 2006.
\newblock \doi{10.7551/mitpress/3206.001.0001}.
\newblock URL \url{https://gaussianprocess.org/gpml/}.

\bibitem[Rasul et~al.(2021)Rasul, Seward, Schuster, and
  Vollgraf]{rasul2021timegrad}
Kashif Rasul, Calvin Seward, Ingmar Schuster, and Roland Vollgraf.
\newblock Autoregressive denoising diffusion models for multivariate
  probabilistic time series forecasting.
\newblock In \emph{Proceedings of the 38th International Conference on Machine
  Learning}, volume 139 of \emph{Proceedings of Machine Learning Research},
  pages 8857--8868, 2021.
\newblock URL \url{https://proceedings.mlr.press/v139/rasul21a.html}.

\bibitem[Rue and Held(2005)]{rue2005gaussian}
H{\aa}vard Rue and Leonhard Held.
\newblock \emph{Gaussian Markov Random Fields: Theory and Applications}, volume
  104 of \emph{Monographs on Statistics and Applied Probability}.
\newblock Chapman \& Hall/CRC, Boca Raton, 2005.
\newblock \doi{10.1201/9780203492024}.

\bibitem[Rue et~al.(2009)Rue, Martino, and Chopin]{rue2009approximate}
H{\aa}vard Rue, Sara Martino, and Nicolas Chopin.
\newblock Approximate {B}ayesian inference for latent {G}aussian models by
  using integrated nested {L}aplace approximations.
\newblock \emph{Journal of the Royal Statistical Society: Series B},
  71\penalty0 (2):\penalty0 319--392, 2009.
\newblock \doi{10.1111/j.1467-9868.2008.00700.x}.

\bibitem[Sauer et~al.(1991)Sauer, Yorke, and Casdagli]{sauer1991embedology}
Tim Sauer, James~A. Yorke, and Martin Casdagli.
\newblock Embedology.
\newblock \emph{Journal of Statistical Physics}, 65\penalty0 (3--4):\penalty0
  579--616, 1991.

\bibitem[Schreiber(2000)]{schreiber2000measuring}
Thomas Schreiber.
\newblock Measuring information transfer.
\newblock \emph{Physical Review Letters}, 85\penalty0 (2):\penalty0 461--464,
  2000.

\bibitem[{Streaming Algorithms}(2026)]{rcfcode}
{Streaming Algorithms}.
\newblock Random cut forest: {Java} implementation.
\newblock \url{https://github.com/streamingalgorithms/randomcutforest}, 2026.

\bibitem[Sugihara et~al.(2012)Sugihara, May, Ye, Hsieh, Deyle, Fogarty, and
  Munch]{sugihara2012detecting}
George Sugihara, Robert May, Hao Ye, Chih-hao Hsieh, Ethan Deyle, Michael
  Fogarty, and Stephan Munch.
\newblock Detecting causality in complex ecosystems.
\newblock \emph{Science}, 338\penalty0 (6106):\penalty0 496--500, 2012.

\bibitem[Takens(1981)]{takens1981detecting}
Floris Takens.
\newblock Detecting strange attractors in turbulence.
\newblock In \emph{Dynamical Systems and Turbulence, Warwick 1980}, volume 898
  of \emph{Lecture Notes in Mathematics}, pages 366--381. Springer, 1981.

\bibitem[Tashiro et~al.(2021)Tashiro, Song, Song, and Ermon]{tashiro2021csdi}
Yusuke Tashiro, Jiaming Song, Yang Song, and Stefano Ermon.
\newblock {CSDI}: Conditional score-based diffusion models for probabilistic
  time series imputation.
\newblock In \emph{Advances in Neural Information Processing Systems},
  volume~34, 2021.
\newblock URL
  \url{https://papers.neurips.cc/paper/2021/hash/cfe8504bda37b575c70ee1a8276f3486-Abstract.html}.

\bibitem[Taylor and Letham(2018)]{taylor2018forecasting}
Sean~J. Taylor and Benjamin Letham.
\newblock Forecasting at scale.
\newblock \emph{The American Statistician}, 72\penalty0 (1):\penalty0 37--45,
  2018.
\newblock \doi{10.1080/00031305.2017.1380080}.
\newblock URL
  \url{https://facebook.github.io/prophet/static/prophet_paper_20170113.pdf}.

\bibitem[Terrell and Scott(1992)]{terrell1992variable}
George~R. Terrell and David~W. Scott.
\newblock Variable kernel density estimation.
\newblock \emph{The Annals of Statistics}, 20\penalty0 (3):\penalty0
  1236--1265, 1992.
\newblock \doi{10.1214/aos/1176348768}.
\newblock URL \url{https://doi.org/10.1214/aos/1176348768}.

\bibitem[Verma et~al.(2009)Verma, Kpotufe, and Dasgupta]{verma2009spatial}
Nakul Verma, Samory Kpotufe, and Sanjoy Dasgupta.
\newblock Which spatial partition trees are adaptive to intrinsic dimension?
\newblock In \emph{Proceedings of the 25th Conference on Uncertainty in
  Artificial Intelligence}, pages 565--574, 2009.

\bibitem[Wagner et~al.(2018)Wagner, Guha, Kasiviswanathan, and
  Mishra]{wagner2018temporal}
Tal Wagner, Sudipto Guha, Shiva Kasiviswanathan, and Nina Mishra.
\newblock Semi-supervised learning on data streams via temporal label
  propagation.
\newblock In \emph{Proceedings of the 35th International Conference on Machine
  Learning}, volume~80 of \emph{Proceedings of Machine Learning Research},
  pages 5095--5104. PMLR, 2018.
\newblock URL \url{https://proceedings.mlr.press/v80/wagner18a.html}.

\bibitem[Winters(1960)]{winters1960forecasting}
Peter~R. Winters.
\newblock Forecasting sales by exponentially weighted moving averages.
\newblock \emph{Management Science}, 6\penalty0 (3):\penalty0 324--342, 1960.
\newblock \doi{10.1287/mnsc.6.3.324}.

\bibitem[Xu and Xie(2023)]{xu2023sequential}
Chen Xu and Yao Xie.
\newblock Sequential predictive conformal inference for time series.
\newblock In \emph{Proceedings of the 40th International Conference on Machine
  Learning}, volume 202 of \emph{Proceedings of Machine Learning Research},
  pages 38707--38727. PMLR, 2023.
\newblock URL \url{https://proceedings.mlr.press/v202/xu23r.html}.

\bibitem[Xu et~al.(2024)Xu, Jiang, and Xie]{xu2024ellipsoidal}
Chen Xu, Hanyang Jiang, and Yao Xie.
\newblock Conformal prediction for multi-dimensional time series by ellipsoidal
  sets.
\newblock In \emph{Proceedings of the 41st International Conference on Machine
  Learning}, volume 235 of \emph{Proceedings of Machine Learning Research},
  pages 55076--55099. PMLR, 2024.
\newblock URL \url{https://proceedings.mlr.press/v235/xu24m.html}.

\bibitem[Yakowitz(1987)]{yakowitz1987nearest}
Sidney Yakowitz.
\newblock Nearest-neighbour methods for time series analysis.
\newblock \emph{Journal of Time Series Analysis}, 8\penalty0 (2):\penalty0
  235--247, 1987.
\newblock \doi{10.1111/j.1467-9892.1987.tb00435.x}.

\bibitem[Yan and Beck(2020)]{yan2020chebyshev}
Jin Yan and Christian Beck.
\newblock Distinguished correlation properties of {Chebyshev} dynamical systems
  and their generalisations, 2020.

\bibitem[Zelnik-Manor and Perona(2005)]{zelnikmanor2004self}
Lihi Zelnik-Manor and Pietro Perona.
\newblock Self-tuning spectral clustering.
\newblock In \emph{Advances in Neural Information Processing Systems 17}, pages
  1601--1608, 2005.

\bibitem[Zhao and Giannakis(2016)]{zhao2016analog}
Zhizhen Zhao and Dimitrios Giannakis.
\newblock Analog forecasting with dynamics-adapted kernels.
\newblock \emph{Nonlinearity}, 29\penalty0 (9):\penalty0 2888, 2016.

\bibitem[Zhu et~al.(2003)Zhu, Ghahramani, and Lafferty]{zhu2003semisupervised}
Xiaojin Zhu, Zoubin Ghahramani, and John Lafferty.
\newblock Semi-supervised learning using {Gaussian} fields and harmonic
  functions.
\newblock In \emph{Proceedings of the Twentieth International Conference on
  Machine Learning}, pages 912--919, 2003.
\newblock URL \url{https://pages.cs.wisc.edu/~jerryzhu/pub/zgl.pdf}.

\end{thebibliography}

\end{document}